\documentclass[10pt,twocolumn,letterpaper]{article}
\usepackage{iftex}
\ifXeTeX
  \usepackage[T1]{fontenc}
\fi

\usepackage[pagenumbers]{cvpr} 

\usepackage{booktabs}
\usepackage{xcolor}
\usepackage{colortbl}
\usepackage{multirow}

\usepackage{amssymb}
\usepackage{pifont}

\newcommand{\cmark}{\ding{51}}
\newcommand{\xmark}{\ding{55}}

\usepackage{microtype}

\definecolor{cvprblue}{rgb}{0.21,0.49,0.74}
\usepackage[pagebackref,breaklinks,colorlinks,allcolors=cvprblue]{hyperref}

\def\confName{CVPR}
\def\confYear{2027}
\newcommand{\method}{RayWrist\xspace}
\title{\method: Geometry-Guided Wrist-Token Completion \\ for Frozen Vision-Language-Action Models}
\author{
Seunghun Baek\thanks{\footnotesize{Equal contribution. 
\href{https://seunghub.github.io/RayWrist-page}{[Project page]}}}, \,
Minjae Lee\footnotemark[1], \,
Won Hwa Kim\\
Pohang University of Science and Technology (POSTECH), Pohang, South Korea\\
{\small \{habaek4,lalswo010,wonhwa\}@postech.ac.kr} \\
\vspace{-30pt}
}

\makeatletter
\g@addto@macro\@maketitle{\noindent\begin{minipage}{\textwidth}
\centering
\includegraphics[width=\linewidth]{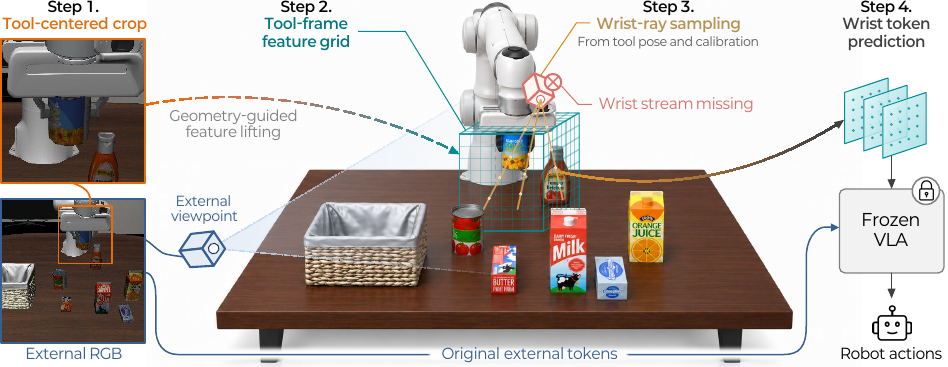}
\vspace{-7mm}
\captionof{figure}{
\textbf{Adapting a frozen VLA to missing wrist views.}
Robot-camera geometry selects a tool-centered crop from
the external image and organizes its features in a tool-frame grid.
A learned readout aggregates grid evidence along nominal
wrist-camera rays to predict the policy's native wrist tokens.
These replace the missing wrist view features, 
while retained views follow original path into the frozen VLA.
}
\label{fig:overview}
\end{minipage}\par

\vspace{2mm}
}
\makeatother

\begin{document}
\maketitle

\begin{abstract}
Pretrained vision-language-action models (VLAs) heavily rely on wrist views
that may be unavailable at deployment.
We introduce \method, a learned adapter that completes missing wrist
features while keeping the pretrained visual encoder and policy frozen.
Robot-camera geometry selects a tool-centered crop to expose local
interaction cues and organizes its features in a tool-frame grid.
A learned readout aggregates spatial evidence along wrist-camera rays
to complete the policy's native wrist tokens.
Deployment uses retained RGB observations, robot state, and camera
calibration, without depth sensing or additional cameras.
Since pretrained weights stay unchanged, the same policy can handle both full-view and missing-wrist settings by enabling adapters only as needed.
With full-view conditioning alignment during adapter training, 
\method exceeds native fine-tuning on LIBERO without wrist RGB by $7.7$pp and $5.15$pp for $\pi_{0.5}$ and GR00T N1.7, respectively.
Experiments on RoboTwin~2.0 and a bimanual real robot further
demonstrate effective adaptation to wrist-view loss.
Beyond adaptation, 
jointly training \method with the policy also improves head-camera-only learning on RoboCasa.
\end{abstract}    
\vspace{-20pt}
\section{Introduction}
\label{sec:intro}

Vision-language-action models (VLAs) generate robot actions from camera observations, language instructions, and robot state~\cite{kim2024openvla,intelligence2025pi_05,bjorck2025gr00t}.
Their pretrained visual and action representations provide a basis for reusing learned manipulation behavior across tasks.
Many systems combine an external camera with one or more wrist cameras to capture complementary evidence.
The external view provides the workspace layout, target objects, and surrounding context, while the wrist view follows the hand and reveals local gripper-object interactions.
VLAs for robotic manipulation are commonly trained with external and wrist observations.



In practice, wrist observations may be unavailable at deployment.
Hardware constraints may limit wrist-camera installation~\cite{ding2025imagination}.
Collisions and cable strain during robot motion can also damage wrist cameras or disrupt their connections~\cite{skand2024simple,jiang2026visualinterruptions}.
This necessitates adapting pretrained policies to operate when wrist observations are initially unavailable.

\begin{figure}[t]
  \centering
  \includegraphics[width=0.99\columnwidth]{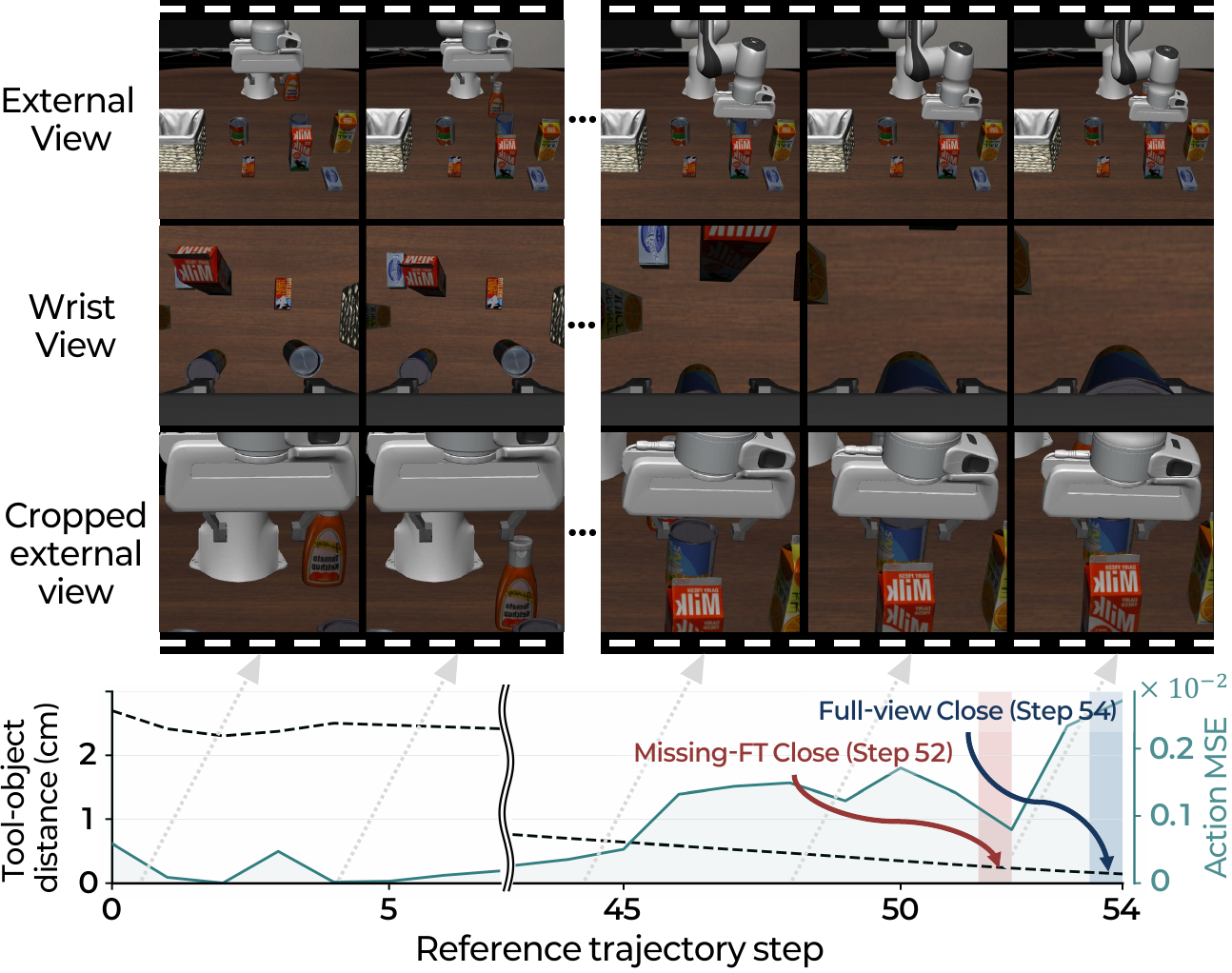}
  \vspace{-2mm}
    \caption{
    \textbf{Action disagreement under wrist-view loss.}
    At shared states along a full-view rollout, the policy
    fine-tuned without wrist inputs diverges from the full-view
    policy near the object, predicting closure at a larger
    tool--object distance.
    Wrist and cropped external views reveal finer interaction
    details than the full external view.
    }
\vspace{-6mm}
   \label{fig:crop_concept}
   
\end{figure}

To examine what wrist observations contribute to control, we fully fine-tune the policy without wrist inputs and compare it with the full-view policy at shared states along a full-view reference rollout (\cref{fig:crop_concept}).
Their action predictions remain similar during approach but diverge near the object.
This suggests that wrist views provide local cues for gripper--object alignment and proximity.
The external view may retain relevant evidence, but the interaction region occupies only a small part of the image. 
A local crop allocates more encoder resolution to this region while retaining the external viewpoint. 
Completion must therefore both select relevant evidence and relate it to missing wrist-token positions.

Our insight is to use the {\em same robot-camera geometry for
evidence selection and feature completion}.
Using the tool pose and external-camera calibration,
we center the crop of the current external observation at the projected tool origin.
We encode the crop with the frozen visual encoder and lift its features into a tool-frame 3D grid.
Wrist-camera geometry defines a fixed viewing ray in the tool frame for each wrist-token position.
We read out lifted crop features along each ray to predict the corresponding spatially grounded wrist token.
This yields usable wrist features from visible evidence without costly reconstruction of the missing wrist images.

We introduce \method, a lightweight adapter that learns this geometry-guided wrist-feature completion (\cref{fig:overview}).
The pretrained visual encoder and policy remain frozen, while the
full external image retains its original path to provide global context.
Only the adapter is optimized using the backbone's action objective.
When paired wrist images are available during training,
we additionally align the policy's conditioning with a full-view reference.
Deployment requires only retained RGB observations, robot state,
and camera calibration, without depth sensing or additional cameras.

Overall, our {\bf contributions} are summarized as threefold:

\noindent\textbf{i) Flexible deployment of VLAs.}
We introduce \method, which uses external RGB and
robot-camera geometry to complete missing wrist tokens
from local interaction cues.
The pretrained visual encoder and policy remain frozen.

\noindent\textbf{ii) Adaptation efficiency.}
Our adapters substantially reduce training memory
with modest inference overhead.
Modules trained with both wrist views missing can
be reused across configurations, avoiding
retraining for each combination.

\noindent\textbf{iii) Rigorous validation.}
Extensive experiments and ablation studies with $\pi_{0.5}$ and GR00T N1.7 cover LIBERO,
bimanual RoboTwin~2.0, and bimanual real-robot manipulation.
Head-camera-only learning on RoboCasa further demonstrates
applicability beyond adaptation to camera loss.

\vspace{-2mm}
\section{Related Work}
\label{sec:related}
\vspace{-1mm}

\noindent\textbf{Vision-language-action models.}
Vision-language-action models (VLAs) generate robot actions conditioned on visual observations and language instructions.
RT-2~\cite{rt2} and OpenVLA~\cite{kim2024openvla} build on pretrained vision-language models to learn policies for robotic manipulation.
Diffusion Policy~\cite{chi2024diffusionpolicy} generates action sequences conditioned on visual observations through a denoising diffusion process.
Recent VLAs, including $\pi_0$~\cite{black2024pi_0}, $\pi_{0.5}$~\cite{intelligence2025pi_05}, the GR00T models N1~\cite{bjorck2025gr00t} and N1.7~\cite{nvidia2026isaacgroot}, combine vision-language representations with generative action models.
Many VLA systems combine external views for global workspace context with wrist views for fine-grained interaction details.
Hand-centric observations have also been shown to improve training efficiency and generalization in visuomotor policies~\cite{hsu2022vision}.
However, wrist-camera observations available during training may be unavailable at deployment due to hardware constraints.

\begin{figure*}[t]
\centering
\includegraphics[width=\textwidth]{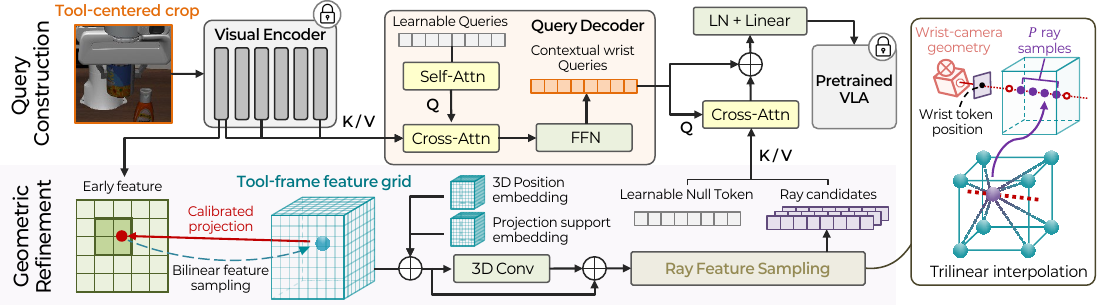}
  \vspace{-7.5mm}
\caption{\textbf{Overview of \method.}
The tool pose and camera calibration locate the tool
origin in the external image and define a tool-centered crop.
Selected crop features form contextual wrist queries,
while an early feature raster supplies a tool-frame feature grid.
Each query reads $P$ spatial candidates along its wrist ray and a learned null token to complete native wrist features.
Only the adapter is optimized through the frozen policy, optionally with full-view supervision during training.
Retained views follow their original policy paths.
}
\vspace{-5mm}
\label{fig:framework}
\end{figure*}

\noindent\textbf{Robustness to camera changes.}
Viewpoint adaptation methods~\cite{tian2024view,chen2024rovi,li2026vlageneralizable,lee2026warp}
handle changes in camera observations, assuming the corresponding inputs remain available.
Missing streams instead require learning to act without them or completing their inputs.
For policy learning under camera loss,
multi-view-to-single-view distillation (MVD)~\cite{acar2023visual}
trains a single-view policy with supervision from a multi-view teacher.
Sensor masking~\cite{skand2024simple} trains policies with randomly dropped modalities,
while multi-view representation learning~\cite{dunion2024multi,almuzairee2025mad,vanjani2025disdp}
jointly optimizes policies and cross-view representations. 
For VLAs, MINT~\cite{jiang2026visualinterruptions} combines missing-view fine-tuning with selective visual prediction, using past wrist frames for wrist-view extrapolation.
With full and cropped external observations, FoveaVLA~\cite{chen2026foveavla} jointly post-trains action 
and interaction-region prediction using RoboInter~\cite{li2026robointer} box supervision.
Another direction supplies replacement visual inputs.
While Imagination at Inference~\cite{ding2025imagination} synthesizes wrist images from external RGB and relative
camera poses, its separate diffusion model incurs computational cost and latency through iterative sampling.
WristWorld~\cite{qian2025wristworld} synthesizes wrist-view
videos from anchor views using a 4D world model.
RL4IL~\cite{ismkhan2026rl4il} uses stored demonstrations to impute missing embeddings
and retrieve action sequences for open-loop replay.
RayWrist uses a lightweight adapter to complete native wrist features from current external RGB and robot-camera geometry, enabling closed-loop control without depth input, separate diffusion models, wrist-view history, or updates to the pretrained VLA.

\noindent\textbf{Geometry-guided feature lifting.}
Lift-Splat-Shoot~\cite{lss} lifts image features using predicted depth distributions, 
while OFT~\cite{oft} pools features over projected voxel regions without explicit depth prediction.
Both aggregate features into bird's-eye-view maps, compressing the explicit height axis.
In manipulation, Act3D~\cite{act3d} maintains a 3D feature field using sensed depth. 
Epipolar Transformers~\cite{epipolar} perform geometry-constrained readout through feature matching along epipolar lines between observed views.
Without depth input or multiple observed views, \method keeps 3D candidates accessible in a tool-frame grid for contextual wrist-ray readout.

\vspace{-2mm}
\section{Method}
\label{sec:method}
\vspace{-1mm}


\method predicts missing wrist features from local crops and robot-camera geometry while keeping the pretrained VLA frozen.
For each missing token, we sample external-view features along a viewing ray from the wrist-camera center through the corresponding image location (\cref{fig:framework}).
The VLA receives imputed features at missing wrist-token positions and processes available observations as usual.

\vspace{-1mm}
\subsection{Preliminaries}
\label{sec:prelim}
\vspace{-1mm}

\noindent\textbf{Notation and setup.}
For camera-view set $\mathcal V$, a pretrained VLA $\pi_\theta$ predicts action chunk $\mathbf a_t$ from images $(I_{v,t})_{v\in\mathcal V}$ in native order, language instruction $\ell$, and robot state $s_t$ as
\begin{equation}
\mathbf a_t\sim\pi_\theta\bigl(\cdot\mid (I_{v,t})_{v\in\mathcal V},\ell,s_t\bigr).
\end{equation}
Since we consider a single timestep, we omit $t$ hereafter for brevity. The pretrained visual encoder $E_\theta$ yields native per-view features $Z_v$ and their ordered collection $Z$ as
\begin{equation}
Z_v=E_\theta(I_v),\qquad
Z=(Z_v)_{v\in\mathcal V}.
\end{equation}
In our setting, the external or head-camera view remains available, while wrist views $\mathcal M\subset\mathcal V$ are unavailable throughout each rollout.
RayWrist imputes missing wrist features at the visual encoder output, preserving the pretrained VLA.

\noindent\textbf{Backbone-specific conditioning.}
For the VLA $\pi_\theta$, the conditioning function $\Psi_\theta$ 
aggregates $Z$, $\ell$, and $s$ into conditioning $C$.
We further denote the action-generation process by \(\mathcal{G}_\theta\), with conditioning \(C\) and initial noise \(\epsilon\sim\mathcal N(0,I)\) as 
\begin{equation}
\label{eq:conditioning}
C=\Psi_\theta(Z,\ell,s),\qquad
\mathbf a=\mathcal{G}_\theta(C,\epsilon).
\end{equation}
In $\pi_{0.5}$~\cite{intelligence2025pi_05}, $C$ comprises layerwise prefix keys and values.
In GR00T N1.7~\cite{nvidia2026isaacgroot}, $C$ comprises vision-language features after the action head's self-attention and encoded robot state.

\noindent\textbf{Robot-camera geometry.}
For wrist view $m$, we obtain the associated arm's
joint configuration $q_m$ from robot state $s$.
Let $B$ denote the robot base frame and $H_m$ a tool
frame fixed to the arm's end effector.
The origin of $H_m$ defines the tool reference point.
We write $\mathbf T_{A\leftarrow B}$ for a rigid transform
that maps coordinates from frame $B$ to frame $A$.
Forward kinematics $\mathcal F_m$~\cite{FK} combines
the joint-dependent transforms with the fixed tool
offset to obtain the tool pose as
\begin{equation}
\label{eq:frame_transform}
\mathbf T_{B\leftarrow H_m}=\mathcal F_m(q_m).
\end{equation}
If robot state $s$ directly provides $\mathbf T_{B\leftarrow H_m}$, we use it instead.

Camera calibration~\cite{calibration} relates this
geometry to image 
$I_v$.
The extrinsic transform $\mathbf T_{v\leftarrow B}$,
with rotation $\mathbf R_{v\leftarrow B}$ and translation $\mathbf t_{v\leftarrow B}$, 
maps base-frame points into the coordinate frame
of camera $v$.
The intrinsic matrix $K_v$ specifies focal lengths
and the principal point.
To project a base-frame point $\mathbf x_B$ to pixel
$u$, we rotate and translate it into camera coordinates,
then multiply by $K_v$.
With homogeneous pixel coordinates $\bar u$$\mspace{1mu}=\mspace{1mu}$$[u^\top,1]^\top$,
the projection is
\begin{equation}
\label{eq:ray_proejction}
\bar u \propto K_v
\bigl(\mathbf R_{v\leftarrow B}\mathbf x_B
+\mathbf t_{v\leftarrow B}\bigr).
\end{equation}
Back-projecting a pixel with $K_v^{-1}$ gives a ray.
The camera pose specifies its origin and direction
in base or tool frame.

\vspace{-1mm}
\subsection{Contextual Wrist Query Construction}
\label{sec:crop}
\begin{figure}[t]
  \centering
  \includegraphics[width=0.9\columnwidth]{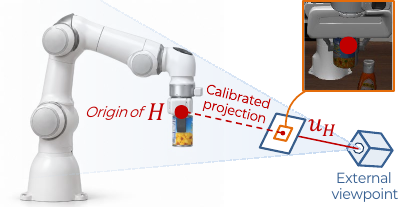}
  \vspace{-2mm}
   \caption{\textbf{Tool-centered crop.}
    The origin of tool frame $H$ projects to $u_H$ in the
    external image using the tool pose and camera calibration.
    A fixed-size crop centered at $u_H$ highlights local interaction.}
\vspace{-6mm}
   \label{fig:crop_method}
\end{figure}

\vspace{-1mm}
We apply this construction to each missing wrist
view $m$$\mspace{1mu}\in\mspace{1mu}$$\mathcal M$.
We omit $m$ from intermediate quantities, with $H$$\mspace{1mu}=\mspace{1mu}$$H_m$.
\noindent\textbf{Tool-centered crop.}
To emphasize local interaction cues, we extract a crop of fixed
source-image size $(w_c,h_c)$ centered at the projected tool
origin $u_H$ (\cref{fig:crop_method}) and resize it to the
encoder input resolution.
We preserve the center and pad regions outside the image.
To compensate for missing wrist-view information, 
we encode the crop with the frozen visual encoder
and use its features to construct contextual wrist
queries and a tool-frame feature grid.

\noindent\textbf{Contextual wrist queries.}
To replace the missing wrist tokens, we introduce
$N$ learnable queries of width $d$, forming
$Q^0$$\mspace{1mu}\in\mspace{1mu}$$\mathbb R^{N\times d}$, one per target token position.
Let $F^{(1)},\ldots,F^{(L)}$ denote crop features from $L$ selected encoder outputs.
We combine these features to capture local detail
and semantic context.
We normalize each $F^{(l)}$ and project it to width $d$. 
We add fixed 2D position encodings and learned source
embeddings indicating their encoder stages, then concatenate the features into memory $M$.
A learnable decoder $D$ updates $Q^0$ using this memory.
Each block applies self-attention, cross-attention with
$M$ as keys and values, and feed-forward updates.
The output $Q=D(Q^0,M)$ forms the contextual wrist queries.
\vspace{-1mm}
\subsection{Geometry-Guided Wrist Query Refinement}
\label{sec:rays}
\vspace{-1mm}
The queries $Q$ capture crop context but do not explicitly
encode its correspondence to the target wrist view.
Since the wrist camera moves with the tool, this correspondence
depends on the tool pose relative to the external camera.
We therefore use the known tool pose
(Eq.~\eqref{eq:frame_transform}) and camera calibration
(Eq.~\eqref{eq:ray_proejction}) to organize crop evidence
in 3D tool-frame grid, providing spatial guidance for refining $Q$.

\noindent\textbf{Tool-frame feature grid.}
Let $\mathcal B$ be a fixed axis-aligned box in tool frame $H$, with lower and upper bounds
$\mathbf b^-,\mathbf b^+\in\mathbb R^3$.
The box moves and rotates with the tool frame.
We discretize $\mathcal B$ into a regular
$n_x$$\mspace{1mu}\times\mspace{1mu}$$n_y$$\mspace{1mu}\times\mspace{1mu}$$n_z$ grid,
with anchors at cell centers.
Let $\mathbf x_i$$\mspace{1mu}\in\mspace{1mu}$$\mathbb R^3$ denote the position of
the $i$-th anchor.
Each anchor stores a feature of width $d_g$.

To assign local crop evidence to each anchor, we first
locate its corresponding position in the crop image.
We transform $\mathbf x_i$ to the base frame
(Eq.~\eqref{eq:frame_transform}) and project it into
the external image (Eq.~\eqref{eq:ray_proejction}),
denoting the resulting pixel coordinates by $p(\mathbf x_i)$.
The affine transform $A^c$ maps calibrated external-image
coordinates to the crop-image coordinates used by the encoder.
It accounts for cropping, resizing, and geometric preprocessing.
Let $u_c(\mathbf x_i)$ denote the corresponding crop location. 
In homogeneous coordinates, we have
\vspace{-2mm}
\begin{equation}
\overline{u_c(\mathbf x_i)}
=A^c\,\overline{p(\mathbf x_i)}.
\end{equation}

\begin{figure}[t]
  \centering
  \includegraphics[width=0.70\columnwidth]{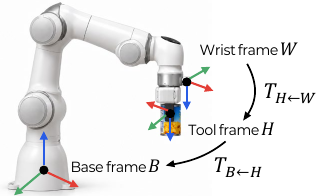}
  \vspace{-2mm}
   \caption{\textbf{Robot coordinate frames.}
    The fixed transform $\mathbf T_{H\leftarrow W}$ maps
    coordinates from the wrist optical frame $W$ to
    the tool frame $H$.
    The tool pose $\mathbf T_{B\leftarrow H}$ maps them
    to the robot base frame $B$.}
\vspace{-6mm}
   \label{fig:frame_transform}
\end{figure}

We separately normalize early crop features and project
them to width $d_g$, yielding the grid input $G$.
Let $\mathcal S_{\mathrm{2D}}$ convert crop coordinates
to the feature-raster coordinates of $G$ and apply
bilinear interpolation.
The learned position embedding $e_{\mathrm{pos}}(\mathbf x_i)$
encodes the anchor's 3D location, normalized within $\mathcal B$.
It distinguishes anchors that share the same image projection.
We set $c_i$$\,=\,$$1$ when $u_c(\mathbf x_i)$ falls within
unpadded crop content and the anchor lies in front of
the external camera, $c_i$$=$$0$ otherwise.
We use $c_i$ to mask unsupported feature samples.
The learned support embedding $e_{\mathrm{sup}}(c_i)$
encodes this availability.
We combine the sampled crop evidence and embeddings
into the initial feature $V_i^0$ at anchor $\mathbf x_i$.
These features form the initial grid $V^0=(V_i^0)_i$.
A 3D convolution module $R_{\mathrm{3D}}$ updates
$V^0$ to obtain the refined grid $V$ as
\begin{equation}
\begin{aligned}
V_i^0={}&c_i\,\mathcal S_{\mathrm{2D}}
\!\left(G,u_c(\mathbf x_i)\right)
+e_{\mathrm{pos}}(\mathbf x_i)+e_{\mathrm{sup}}(c_i),\\
V={}&V^0+R_{\mathrm{3D}}(V^0).
\end{aligned}
\label{eq:volume}
\end{equation}
The grid associates crop evidence with candidate 3D
locations, enabling feature retrieval along each wrist ray.

\noindent\textbf{Wrist-ray sampling.}
For each wrist-token position $u=1,\ldots,N$, the known
layout specifies homogeneous center coordinates $\bar v_u$
in the wrist encoder's nominal input pixel grid.
Let $W$ denote the camera-centered wrist optical frame,
with intrinsics $K_W$.
The affine $A^w$ maps the pixel coordinate system used
by $K_W$ to this input grid.
Undoing $A^w$ and back-projecting through $K_W$ gives
the unit viewing direction in $W$ as
$\mathbf d_u^W=\operatorname{normalize}
(K_W^{-1}(A^w)^{-1}\bar v_u)$.
The fixed pose $\mathbf T_{H\leftarrow W}$ gives
the ray origin $\mathbf t_{H\leftarrow W}$ and direction
$\mathbf R_{H\leftarrow W}\mathbf d_u^W$ in $H$.
For each ray intersecting $\mathcal B$, we divide its
in-box segment into $P$ equal bins and sample their centers.
For each sample $p=1,\ldots,P$ on ray $u$, let
$\rho_{u,p}$ denote its distance from the camera center.
Its position in $H$ is
\begin{equation}
\mathbf r_{u,p}=\mathbf t_{H\leftarrow W}
+\rho_{u,p}\mathbf R_{H\leftarrow W}\mathbf d_u^W.    
\end{equation}

Let $\mathcal S_{\mathrm{3D}}$ map tool-frame positions
to grid coordinates and retrieve features from $V$
by trilinear interpolation (\cref{fig:framework}).
At $\mathbf r_{u,p}$, the same interpolation weights
combine neighboring $c_i$ values into local crop
support $\bar c_{u,p}\in[0,1]$.
To guide ray attention with spatial information,
a learned geometry embedding $e_{\mathrm{geom}}$
encodes normalized 3D positions, ray distances,
and interpolated crop support.
Adding it to the sampled grid feature gives
the candidate feature $h_{u,p}$ as
\begin{equation}
h_{u,p}
=\mathcal S_{\mathrm{3D}}(V,\mathbf r_{u,p})
+e_{\mathrm{geom}}
(\mathbf r_{u,p},\rho_{u,p},\bar c_{u,p}).
\label{eq:rays}
\end{equation}
Sampling multiple locations allows the model to learn
which spatial evidence to use for wrist-token construction
without requiring surface depth in advance.

\noindent\textbf{Query refinement and output.}
We use the ray candidates $\{h_{u,p}\}_{p=1}^P$ to refine contextual query $Q_u$ (\cref{sec:crop}) with spatial evidence for each wrist-token position.
A learned null token $h_{u,\varnothing}$ provides a
fallback when the sampled evidence is uninformative.
To select evidence for the current wrist view,
we separately project $Q_u$, the tool pose
$\mathbf T_{B\leftarrow H}$, and the wrist-ray geometry
defined by $\mathbf T_{H\leftarrow W}$ and $\mathbf d_u^W$
to a common attention width.
We sum these and apply layer normalization $\operatorname{LN}$ to obtain the attention query
$\widetilde Q_u$.

We introduce a binary gate $b_u$ to disable geometric
updates for token positions in image padding or rays
that miss $\mathcal B$.
It is $0$ in these cases and $1$ otherwise.
The attention candidates are indexed by
$\mathcal K_u$$=$$\{1,\ldots,P,\varnothing\}$ for $b_u$$=$$1$,
including the null token at index $\varnothing$.
Otherwise, only the null token remains.
The readout $\operatorname{Attn}$ aggregates ray candidates
using $\widetilde Q_u$ as the query and normalized
candidate features as keys and values.
It includes multihead cross-attention, a feed-forward
block, and a projection to query width $d$,
producing the geometric update $\Delta_u$ as
\begin{equation}
\Delta_u=b_u\,\operatorname{Attn}\!\left(
\widetilde Q_u,
\{\operatorname{LN}(h_{u,p})\}_{p\in\mathcal K_u}
\right).
\label{eq:rayattention}
\end{equation}
We add the updates $\Delta$$\,=\,$$(\Delta_u)_{u=1}^N$
to $Q$, then apply layer normalization and a backbone-specific output map $f_{\mathrm{out}}$ to produce replacement wrist features \(\widehat Z_m\) in native format as
\begin{equation}
\widehat Z_m
=f_{\mathrm{out}}\!\left(\operatorname{LN}(Q+\Delta)\right).
\label{eq:writer}
\end{equation}
The completed features $\widehat Z_m$ fill the original
wrist-token slots and are treated as available by the policy.

\subsection{Learning and Deployment}
\label{sec:training}
\vspace{-1mm}
For missing-view adaptation, let $\phi_m$ denote
the adapter parameters for wrist view $m$.
We optimize only $\phi$$=$$\{\phi_m\}_{m\in\mathcal M}$, 
keeping $\theta$ frozen.
We construct $\widehat Z$ in the policy's original view order by replacing 
$Z_m$ with $\widehat Z_m$ for $m$$\,\in\,$$\mathcal M$ and preserving
$Z_v$ for retained views $v\in\mathcal V$$\,\setminus\,$$\mathcal M$.
As in Eq.~\eqref{eq:conditioning}, we compute the adapted conditioning
$\widehat C$$\,=\,$$\Psi_\theta(\widehat Z,\ell,s)$.
We train the adapters with the backbone's native action
objective $\mathcal L_{\mathrm{act}}(\mathbf a, \widehat {\mathbf a})$,
where $\mathbf a$ is the ground truth action chunk and $\widehat {\mathbf a}$ is predicted by the same frozen policy conditioned on $\widehat C$.



To further approximate full-view behavior,
we construct full-view reference features $Z_{\mathrm{full}}$ and conditioning $C_{\mathrm{full}}$ as 
\begin{equation}
Z_{\mathrm{full}}=\big(E_\theta(I_v)\big)_{v\in\mathcal V},
\qquad
C_{\mathrm{full}}=\Psi_\theta(Z_{\mathrm{full}},\ell,s).
\label{eq:contextualinterface}
\end{equation}
We align $\widehat C$ with $C_{\mathrm{full}}$ using
$\mathcal L_{\mathrm{align}}=\operatorname{MSE}(\widehat C,C_{\mathrm{full}})$,
averaged over non-padded token positions.
The objective is
\begin{equation}
\mathcal L=\mathcal L_{\mathrm{act}}+\mathcal L_{\mathrm{align}}.
\label{eq:total}
\end{equation}

At deployment, the adapter for each missing wrist view
$m\in\mathcal M$ predicts $\widehat Z_m$ from the external
image, robot state $s$, and camera calibration.
Retained views follow their original paths into the frozen policy.
Modules trained with both wrist views missing can operate individually without retraining.

\begin{table*}[t]
\centering
\caption{\textbf{LIBERO success rates (\%).}
Full-view ref. uses all cameras, while other rows use only the external view.
VLA update marks changes to any recipient parameters.
Learnable parameters are counted in millions.
Bold indicates the best result without wrist observations.}
  \vspace{-3mm}
\label{tab:libero_results}
\footnotesize
\setlength{\tabcolsep}{2pt}
\renewcommand{\arraystretch}{1.04}
\begin{tabular*}{\textwidth}{@{\extracolsep{\fill}}lc*{12}{r}@{}}
\toprule
\multirow{2}{*}{Method} & VLA & Learnable
& \multicolumn{5}{c}{$\pi_{0.5}$}
& Learnable & \multicolumn{5}{c}{GR00T N1.7} \\[-2pt]
\cmidrule(lr){4-8}\cmidrule(l){10-14}
\noalign{\vskip-\belowrulesep}
& update & Parameters & Spatial & Object & Goal & Long & Avg.
& Parameters & Spatial & Object & Goal & Long & Avg. \\
\midrule
\rowcolor{black!3}
\textit{Full-view ref.} & -
& - & 98.2 & 99.2 & 97.2 & 94.2 & 97.20
& 0 & 97.0 & 98.6 & 97.6 & 90.6 & 95.95 \\
\midrule
Unadapted & \xmark
& 0 & 2.4 & 4.2 & 5.2 & 0.4 & 3.05
& 0 & 19.2 & 1.2 & 15.8 & 5.0 & 10.30 \\
VSP & \xmark
& 0.03M & 41.4 & 59.2 & 47.8 & 21.0 & 42.35
& 0.03M & 69.6 & 83.4 & 72.4 & 34.0 & 64.85 \\
MVD & \cmark
& 3353.43M & 94.0 & 95.4 & 95.2 & 81.6 & 91.55
& 1620.52M & 89.0 & 94.8 & 91.4 & 65.6 & 85.20 \\
FT & \cmark
& 3353.43M & 88.4 & 90.6 & 87.6 & 74.0 & 85.15
& 1620.52M & 95.6 & 95.0 & 92.8 & 67.8 & 87.80 \\
\midrule
\method (w/o $\mathcal L_{\mathrm{align}}$) & \xmark
& 13.75M & 88.4 & 92.0 & 91.0 & 76.0 & 86.85
& 15.01M & 95.0 & 98.0 & 94.0 & 77.6 & 91.15 \\
\rowcolor{blue!5}
\textbf{\method} & \xmark
& 13.75M & \textbf{96.0} & \textbf{95.8} & \textbf{95.4}
& \textbf{84.2} & \textbf{92.85}
& 15.01M & \textbf{96.6} & \textbf{98.6} & \textbf{95.0}
& \textbf{81.6} & \textbf{92.95} \\
\bottomrule
\end{tabular*}
\vspace{-3mm}
\end{table*}

\begin{table*}[t]
\centering
\small
\setlength{\tabcolsep}{1.5pt}
\renewcommand{\arraystretch}{1.04}

\begin{minipage}[b]{0.485\textwidth}
\caption{\textbf{RoboTwin 2.0 success rates.}
Full-view ref. uses all cameras, while other rows omit
the indicated wrist views.}
\label{tab:robotwin_results}
\vspace{-3mm}
\centering
\footnotesize
\begin{tabular*}{\linewidth}{@{\extracolsep{\fill}}lcrrrr@{}}
\toprule
\multirow{2}{*}{Method}
& VLA & Learnable & \multicolumn{3}{c}{Missing wrists} \\[-2pt]
\cmidrule(l){4-6}
\noalign{\vskip-\belowrulesep}
& update & Parameters & Both & Left & Right \\
\midrule
\rowcolor{black!3}
\textit{Full-view ref.} & - & -
& \multicolumn{3}{c}{72.92} \\
\midrule
Unadapted & \xmark & 0 & 13.20 & 28.64 & 25.60 \\
VSP & \xmark & 0.03M & 45.96 & 38.96 & 52.48 \\
MVD & \cmark & 3353.43M & 66.72 & - & - \\
FT & \cmark & 3353.43M
& 68.36 & 67.60 & 68.60 \\
\midrule
\method (w/o $\mathcal L_{\mathrm{align}}$)
& \xmark & 13.75M/wrist & 65.44 & 65.32 & 67.72 \\
\rowcolor{blue!5}
\textbf{\method} & \xmark & 13.75M/wrist
& \textbf{68.52} & \textbf{68.48} & \textbf{69.80} \\
\bottomrule
\end{tabular*}
\par\vspace{0pt}
\end{minipage}\hfill
\begin{minipage}[b]{0.485\textwidth}
\caption{\textbf{Performance after restoring all views.}
The reference row reports SR (\%), while other rows
report $\Delta$SR (\%p) after adaptation.
RoboTwin columns specify wrist views omitted in
$\pi_{0.5}$ adaptation.}
\label{tab:full_view_retention}
\vspace{-3mm}
\centering
\footnotesize
\begin{tabular*}{\linewidth}{@{\extracolsep{\fill}}lrrrrr@{}}
\toprule
\multirow{2}{*}{Method}
& \multicolumn{2}{c}{LIBERO / Backbone}
& \multicolumn{3}{c}{RoboTwin / Missing wrists} \\[-2pt]
\cmidrule(lr){2-3}\cmidrule(l){4-6}
\noalign{\vskip-\belowrulesep}
& $\pi_{0.5}$ & GR00T & Both & Left & Right \\
\midrule
\rowcolor{black!3}
\textit{Full-view ref.} & 97.20 & 95.95
& \multicolumn{3}{c}{72.92} \\
\midrule
Unadapted & 0 & 0 & 0 & 0 & 0 \\
VSP & 0 & 0 & 0 & 0 & 0 \\
MVD & $-1.25$ & $-2.80$ & $-15.60$ & - & - \\
FT & $-9.15$ & $-0.90$
& $-11.72$ & $-1.48$ & $-1.52$ \\
\midrule
\rowcolor{blue!5}
\textbf{\method} & 0 & 0 & 0 & 0 & 0 \\
\bottomrule
\end{tabular*}
\par\vspace{0pt}
\end{minipage}
\vspace{-5mm}
\end{table*}
\vspace{-2mm}
\section{Experiments}
\label{sec:experiments}
\vspace{-1mm}

\noindent\textbf{Benchmarks and observations.}
We evaluate missing-wrist adaptation on
LIBERO~\cite{liu2023libero}, covering Spatial, Object,
Goal, and Long with ten tasks each, and the
50-task Easy setting of RoboTwin~2.0~\cite{chen2025robotwin2}.
We withhold the wrist view on LIBERO and the left, right,
or both wrist views on RoboTwin throughout each episode.
All other views, language, and robot state remain available.
We additionally study downstream policy learning on the 24-task
RoboCasa GR1 Tabletop setting~\cite{robocasa}, 
which provides only head-camera RGB.

\noindent\textbf{Backbones and training.}
On LIBERO, we use the official $\pi_{0.5}$ checkpoint
covering all four suites and the official suite-specific
GR00T N1.7 checkpoints.
On RoboTwin, we use the official $\pi_{0.5}$ checkpoint.
For these missing-wrist adaptation experiments, we freeze
the recipient and train only the adapters for 10K steps.
On RoboCasa, we fine-tune the GR00T N1.7 base checkpoint
for 30K updates with native action supervision only,
enabling \method from the first update.
We use four NVIDIA RTX PRO 6000 GPUs for training.
Code and details are provided in the supplement.

\noindent\textbf{Implementation details.}
We use source-image crops of $96$$\times$$96$ pixels
on LIBERO and RoboCasa, $120$$\times$$120$ on RoboTwin,
and $480$$\times$$480$ on SO-101, followed by the backbone's
native image preprocessing.
RoboCasa cropping uses the provided $256$$\times$$256$
head-camera images.
Each wrist adapter uses $N$$=$$256$ queries for $\pi_{0.5}$
or $N$$=$$64$ for GR00T, with width $d$$=$$512$
and a two-block decoder.
The grid has $8$$\times$$8$$\times$$8$ cells with $d_g$$=$$128$ channels,
and each ray uses $P$$=$$16$ bin-center samples.
Details are in the appendix.

\noindent\textbf{Real robot setup.}
We evaluate GR00T~N1.7 on a bimanual SO-101 setup
with one external and two wrist cameras.
The three tasks are \emph{Pick and Place},
\emph{Hand Over and Place}, and \emph{Open the Lid}.
We collect 50 demonstration episodes per task and
evaluate the same wrist-view loss conditions as on RoboTwin.
The recipient is fine-tuned with all three views
and then frozen for missing-view adaptation.
Data collection, calibration, and robot geometry
are detailed in the appendix.

\noindent\textbf{Baselines.}
To our knowledge, no prior work directly adapts a frozen
full-view VLA to wrist views unavailable throughout execution.
We therefore compare the unadapted recipient, native
fine-tuning (FT), and baselines adapted from related ideas
under the same camera conditions.
FT follows each backbone's native fine-tuning scope.
For these baselines, GR00T omits unavailable views,
while $\pi_{0.5}$ zero-fills their camera slots and masks
the corresponding tokens from attention.
We also implement a visual soft-prompt baseline (VSP),
which learns visual prompt tokens while freezing all
recipient parameters.
Our VLA-adapted multi-view-to-single-view distillation
baseline (MVD)~\cite{acar2023visual} trains a
missing-view student using a full-view teacher.
On RoboCasa, we compare native head-camera-only
fine-tuning with and without \method.
On the real robot, we compare \method with the
unadapted recipient and native fine-tuning.

\noindent\textbf{Evaluation.}
In simulation, we report task-averaged success rates
over 50 episodes per task.
This gives 500 episodes per LIBERO suite, 2,500 per
RoboTwin camera condition, and 1,200 on RoboCasa.
Comparisons use matched initial cases and policy-sampling
seeds, with native control and sampling settings preserved
for each backbone and benchmark.
On the real robot, we conduct 20 trials per task,
using predefined object placements to keep initial
conditions comparable across methods.
Real robot policies run on an NVIDIA DGX Spark.
\vspace{-6mm}
\section{Results and Analyses}
\label{sec:results}
\vspace{-1mm}

\subsection{Adaptation to Missing Wrist Views}
\vspace{-1mm}

In \cref{tab:libero_results}, removing the wrist view
reduces unadapted success on LIBERO to 3.05\% for
$\pi_{0.5}$ and 10.30\% for GR00T N1.7.
By completing the missing wrist features, \method recovers
92.85\% and 92.95\% using only 13.75M and 15.01M learnable
parameters, respectively, while keeping both VLAs frozen.
These results exceed FT by 7.70 and 5.15 pp
and MVD by 1.30 and 7.75 pp, showing the effectiveness
of feature completion with a fixed recipient.

\begin{figure}[!b]
\vspace{-4mm}
  \centering
  \includegraphics[width=0.99\columnwidth]{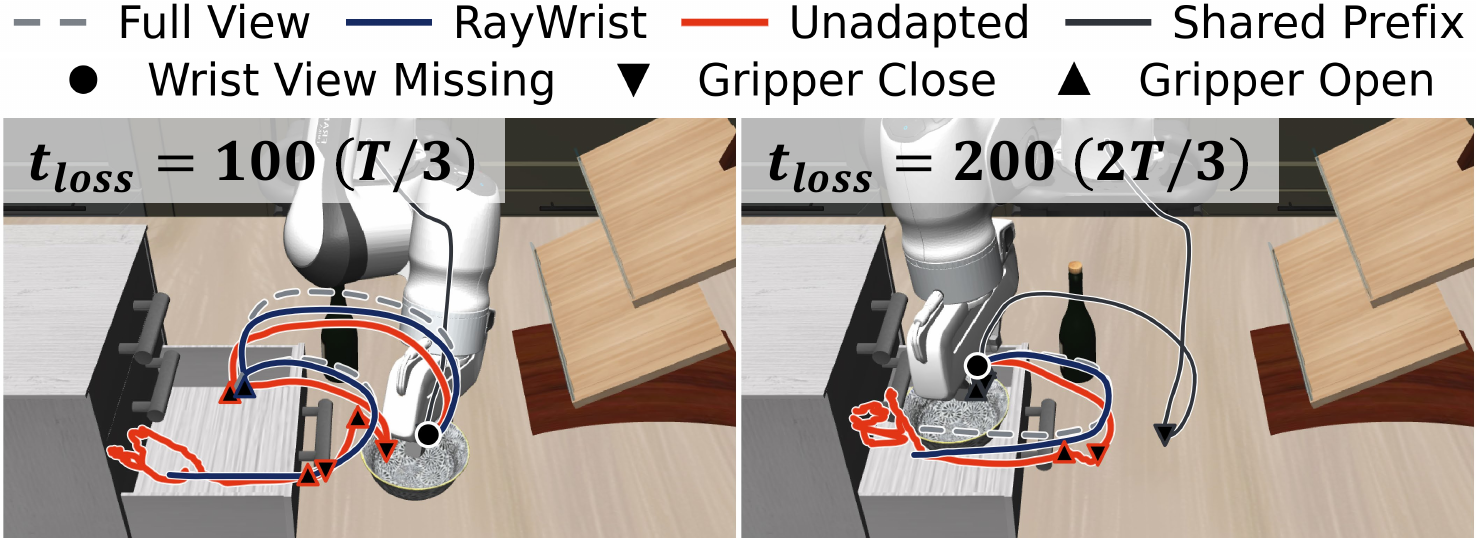}
  \vspace{-2mm}
   \caption{\textbf{Mid-episode wrist-view loss on LIBERO-Long
(reference $T$$=$$300$ frames).}
\method (navy) succeeds in both cases
when activated mid-episode, while the unadapted policy (red) fails.}
\vspace{-3mm}
   \label{fig:intermediate_missing}
\end{figure}

On RoboTwin's bimanual tasks (\cref{tab:robotwin_results}), \method still achieves performance comparable to full fine-tuning across all settings, despite training only 13.75M parameters per wrist while keeping the pretrained VLA frozen.
We attribute the smaller gains compared to those on LIBERO to limited source-crop coverage, as further discussed in \cref{sec:limitation}. 

To assess whether adaptation preserves the recipient's
original performance, we restore all views in \cref{tab:full_view_retention}.
\method and VSP use the original visual paths when
wrist images return, retaining the original full-view performance.
FT reduces full-view success by up to 9.15 pp
on LIBERO and 11.72 pp on RoboTwin, while MVD also
degrades the performance.
These show that \method recovers
missing-view performance while preserving full-view capability.

We further examine wrist-view loss during execution
in \cref{fig:intermediate_missing}.
The rollouts share full-view prefixes until the wrist
view is removed at frame 100 or 200 of a 300-frame
reference trajectory.
Activating the existing completion module allows
\method to complete the task in both cases, while
the unadapted policy fails.
These examples illustrate that the same trained module can also handle mid-episode view loss without further training or changing the frozen recipient.

\begin{table}[!t]
\centering
\caption{\textbf{Real robot success rates with GR00T N1.7 (\%).}
Full-view ref. uses all cameras.
Other rows retain the external view and omit the indicated wrists.
Learnable parameters are in millions.}
\vspace{-2mm}
\label{tab:real_world_results}
\footnotesize
\setlength{\tabcolsep}{1.5pt}
\renewcommand{\arraystretch}{1.04}
\begin{tabular*}{\linewidth}{@{\extracolsep{\fill}}lcrrrr@{}}
\toprule
\multirow{2}{*}{Method}
& VLA & Learnable & \multicolumn{3}{c}{Missing wrists} \\[-2pt]
\cmidrule(l){4-6}
\noalign{\vskip-\belowrulesep}
& update & Parameters & Both & Left & Right \\
\midrule
\rowcolor{black!3}
\textit{Full-view ref.} & - & -
& \multicolumn{3}{c}{83.33} \\
\midrule
Unadapted & \xmark & 0
& 0 & 0 & 5.00 \\
FT & \cmark & $1620.52$M
& 23.33 & 53.33 & 40.00 \\
\midrule
\rowcolor{blue!5}
\textbf{\method} & \xmark & $15.01$M per wrist
& 30.00 & 70.00 & 56.66 \\
\bottomrule
\end{tabular*}
\vspace{-2mm}
\end{table}

\vspace{-1mm}
\subsection{Real Robot Evaluation}
\vspace{-1mm}
To test whether geometry-guided completion remains effective
beyond simulation, we evaluate GR00T N1.7 on the bimanual
SO-101 setup (\cref{tab:real_world_results}).
Wrist-view loss reduces unadapted success to at most 5.00\%,
highlighting the importance of wrist observations for
these physical interactions.
\method outperforms FT across all three camera conditions
by up to 16.67 pp, including simultaneous
loss of both wrist views.
\method achieves these gains with only 15.01M learnable
parameters per wrist, while the pretrained VLA remains frozen.
This supports feature completion for adapting pretrained
policies to wrist-camera loss on physical robots.

\begin{table}[!t]
\vspace{-1mm}
\centering
\caption{\textbf{RoboCasa after 30K updates.}
Both methods fine-tune the same base checkpoint using only head-camera RGB.
Learnable parameters count all optimized weights, in millions.}
\vspace{-2mm}
\label{tab:robocasa_results}
\footnotesize
\setlength{\tabcolsep}{3pt}
\renewcommand{\arraystretch}{1.0}
\begin{tabular*}{\linewidth}{@{\extracolsep{\fill}}lrr@{}}
\toprule
Method & Learnable Parameters & SR (\%) \\
\midrule
Native FT & 1620.52M & 32.83 \\
\rowcolor{blue!5}
Native FT + \textbf{\method}
& 1650.53M & 37.75 \\
\bottomrule
\end{tabular*}
\vspace{-6mm}
\end{table}

\vspace{-1mm}
\subsection{Learning with a Single Camera}
\label{sec:single_camera}
\vspace{-1mm}

In \cref{tab:robocasa_results}, we test whether \method
can support policy learning when wrist views are absent
from the outset, extending its use beyond adaptation
to camera loss.
On RoboCasa, only head-camera RGB is available.
Without wrist-camera calibration, we define virtual
wrist cameras with fixed poses in their tool frames
and use the head-camera intrinsics for ray construction.
We compare native fine-tuning with and without \method
from the same GR00T N1.7 base checkpoint for 30K updates.
For the bimanual GR1 humanoid, we jointly train a
\method module for each wrist from the first update,
without wrist-image supervision.
\method improves success from 32.83\% to 37.75\%
with only a 1.85\% increase in trainable parameters.

\begin{figure*}[t]
\centering
\includegraphics[width=\textwidth, height = 5.cm]{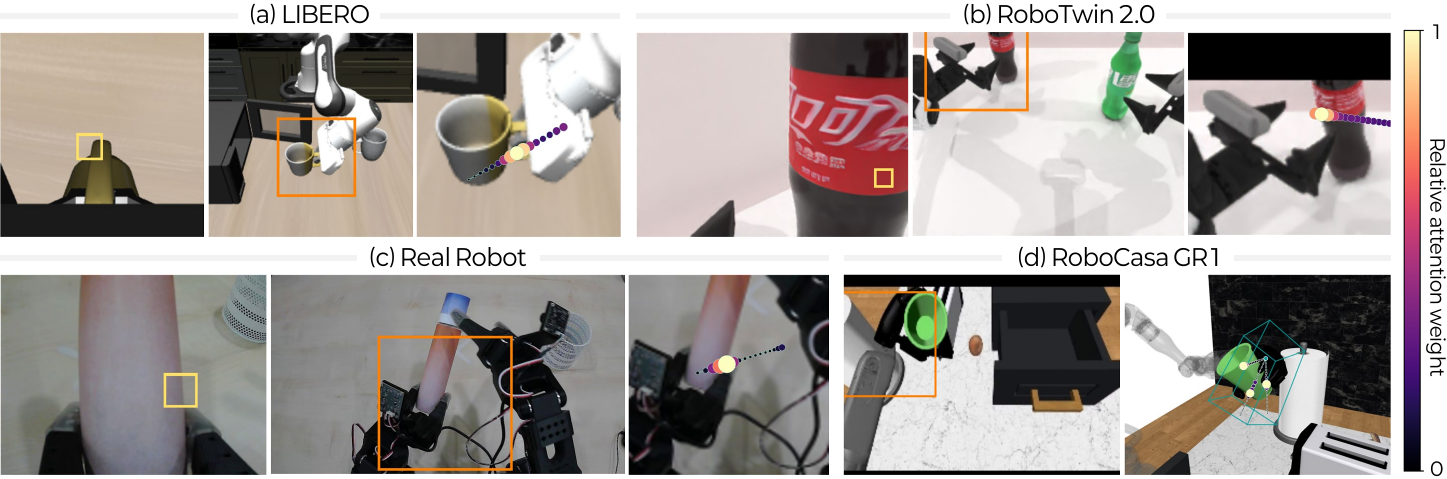}
  \vspace{-7mm}
\caption{\textbf{Visualizing geometry-guided wrist-token completion.}
In (a)-(c), each example shows a reference wrist image
with a selected token region (yellow), the external view with
a tool-centered crop (orange), and the crop with projected
wrist-ray samples.
Colors and marker sizes indicate relative attention weights.
In (d), head-camera RGB (left) is paired with a simulator
rendering from another viewpoint (right), showing the tool-frame box (cyan) and attention weights.
Wrist view images and the additional simulator view are for visualization only.}
\vspace{-6mm}
\label{fig:visualization}
\end{figure*}

\begin{table}[t]
\centering
\caption{\textbf{Ablation on LIBERO-Long with GR00T N1.7.}
Success rates (\%). All variants retain contextual wrist queries.}
\vspace{-2mm}
\label{tab:ablation}
\footnotesize
\setlength{\tabcolsep}{3pt}
\renewcommand{\arraystretch}{.95}
\begin{tabular*}{\linewidth}{@{\extracolsep{\fill}}lccccr@{}}
\toprule
ID & Crop & 3D grid & Readout & $\mathcal L_{align}$ & SR (\%) \\
\midrule
(a) & $\checkmark$ &  &  &  & 73.0 \\
(b) & $\checkmark$ &  &  & $\checkmark$ & 78.0 \\
(c) & $\checkmark$ & & 2D attention
& $\checkmark$ & 78.2 \\
\midrule
(d) & $\checkmark$ & $\checkmark$ & Ray attention &  & 77.6 \\
(e) &  & $\checkmark$ & Ray attention & $\checkmark$ & 76.4 \\
(f) & $\checkmark$ & $\checkmark$ & Ray mean & $\checkmark$ & 78.8 \\
\midrule
\rowcolor{blue!5}
(g) & $\checkmark$ & $\checkmark$ & Ray attention & $\checkmark$ & \textbf{81.6} \\
\bottomrule
\end{tabular*}
\vspace{-2mm}
\end{table}

\begin{table}[t]
\centering
\vspace{-1mm}
\caption{\textbf{Transferability across camera configurations (SR, \%).}
Checks indicate missing wrists at evaluation.
Ref. is \method trained for that configuration.
Reused requires no further training.}
\vspace{-2mm}
\label{tab:transferability}
\footnotesize
\setlength{\tabcolsep}{1.5pt}
\renewcommand{\arraystretch}{1}
\begin{tabular*}{\linewidth}{@{\extracolsep{\fill}}lcc*{4}{r}@{}}
\toprule
\multirow{2}{*}{Transfer}
& \multicolumn{2}{c}{Missing wrists}
& \multicolumn{2}{c}{RoboTwin}
& \multicolumn{2}{c}{Real-World} \\[-2pt]
\cmidrule(lr){2-3}\cmidrule(lr){4-5}\cmidrule(l){6-7}
\noalign{\vskip-\belowrulesep}
& Left & Right & Ref. & Reused & Ref. & Reused \\
\midrule
\multirow{2}{*}{Top-down}
& $\checkmark$ &
& 68.48 & 69.80
& 70.00 & 63.33 \\
& & $\checkmark$
& 69.80 & 66.92
& 56.66 & 48.33 \\
\midrule
Bottom-up & $\checkmark$ & $\checkmark$
& 68.52 & 64.64
& 30.00 & 43.33 \\
\bottomrule
\end{tabular*}
\vspace{-6mm}
\end{table}

\vspace{-1mm}
\subsection{Ablation Study}
\vspace{-1mm}

In \cref{tab:ablation}, we examine local cropping, geometry-guided refinement, and conditioning alignment on LIBERO-Long, the most challenging suite for GR00T N1.7, to reduce ceiling effects.
Contextual wrist queries alone (a) achieve 73.0\%.
Adding conditioning alignment (b) raises success to 78.0\%,
while adding the 3D grid and ray attention without
alignment (d) achieves 77.6\%.
Combining both (g) reaches 81.6\%, showing that spatial
refinement and downstream conditioning alignment
provide complementary benefits.

Switching from 3D refinement to 2D cross-attention
over early crop features (c) yields 78.2\%.
Under the same cropping, queries, and alignment supervision with comparable trainable parameters,
the full method (g) gains 3.4 pp, 
supporting the benefit of tool-frame organization and wrist-ray readout.
Replacing the tool-centered crop with the full external
image (e) reduces success to 76.4\%, highlighting the
value of resolving local interaction details.
Uniformly averaging ray candidates (f) yields 78.8\%,
2.8 pp below query attention.
This supports selecting spatial evidence according
to each wrist query, rather than treating candidates equally.

\vspace{-1mm}
\subsection{Further Analysis}
\vspace{-1mm}

\noindent\textbf{Transferability.}
We evaluate module reuse across camera configurations
with the same frozen VLA (\cref{tab:transferability}).
Top-down transfer activates individual modules trained
with both wrist views missing.
Bottom-up transfer combines modules trained for
individual missing wrists.
Neither requires further training for the target configuration.
On RoboTwin, reused modules remain within 3.88 pp
of configuration-specific training.
On the real robot, top-down reuse reduces success by
6.67 and 8.33 pp, while bottom-up reuse improves it
by 13.33 pp.
Reused modules still outperform FT in all real robot
conditions (\cref{tab:real_world_results}).
Module reuse therefore provides a practical alternative
to training for each camera configuration, although
performance varies across transfer settings.

\begin{table}[t]
\centering
\caption{\textbf{Inference latency on LIBERO.}
Batch size 1 with matched missing-view settings.
Overhead is relative to the unadapted base.
}
\vspace{-2mm}
\label{tab:latency}
\footnotesize
\setlength{\tabcolsep}{3pt}
\renewcommand{\arraystretch}{1.0}
\begin{tabular*}{\linewidth}{@{\extracolsep{\fill}}lrrr@{}}
\toprule
Backbone & Base & \cellcolor{blue!5}+\method & Overhead \\
\midrule
$\pi_{0.5}$ & $58.86$ms
& \cellcolor{blue!5}$63.37$ms & $+4.52$ms (7.67\%)\\
GR00T N1.7 & $89.20$ms
& \cellcolor{blue!5}$97.83$ms & $+8.64$ms (9.68\%)\\
\bottomrule
\end{tabular*}
\vspace{-7mm}
\end{table}

\noindent\textbf{Computational cost.}
In \cref{tab:latency}, \method adds 7.67\% latency
for $\pi_{0.5}$ and 9.68\% for GR00T N1.7
relative to the same external-only recipient without completion.
We report median latency on LIBERO Long using one GPU
per model and batch size 1, including crop encoding
and geometric refinement.
We profile $\pi_{0.5}$ training on LIBERO with the wrist
view withheld from policy inputs (\cref{tab:training_cost}).
All training variants use four RTX PRO 6000 GPUs with global batch size 256.
Even with conditioning alignment, \method uses 33.7\%
less peak memory per GPU than FT, with only 6.6\% longer updates.
\method adds modest inference latency over the unadapted base.
Relative to FT, it reduces peak training memory
with a small increase in update time.


\noindent\textbf{Qualitative analysis.}
\cref{fig:visualization} traces the evidence used to
complete selected wrist-token positions.
In (a)-(c), the yellow box marks the target region
in the reference wrist image.
The orange box in the external view locates the
tool-centered crop around the gripper and nearby object.
The enlarged crop exposes finer interaction details
and shows projected candidates along the corresponding ray.
High-attention candidates project near task-relevant
object surfaces, providing local interaction cues
for refining the selected token.
In (d), multiple virtual wrist rays are visualized
within the tool-frame box (cyan).
Their attention peaks concentrate near the visible
object boundary, illustrating how the learned readout
selects local object structure from head-camera RGB alone.

\vspace{-1mm}
\subsection{Limitation}
\label{sec:limitation}
\vspace{-1mm}
\method relies on local interaction evidence available
in the retained external or head view.
When the tool-centered crop extends beyond the source image,
padded regions provide no visual evidence for completion.
We report the fraction of each crop covered by the source image
in \cref{tab:crop_coverage}.
The lower crop coverage on RoboTwin~2.0 reduces the visual evidence available for wrist-feature completion, which may partly explain the smaller performance gains compared to LIBERO and real-world experiments.
Improvements on RoboCasa under similarly low coverage
further suggest that partial evidence can still benefit joint policy learning.


\begin{table}[t]
\centering
\caption{\textbf{Training cost on LIBERO with $\pi_{0.5}$.}
Mean update time (s) and peak per-GPU memory (GiB) with batch size 64 per GPU.}
\vspace{-2mm}
\label{tab:training_cost}
\footnotesize
\setlength{\tabcolsep}{1.0pt}
\renewcommand{\arraystretch}{1.0}
\begin{tabular*}{\linewidth}{@{\extracolsep{\fill}}lccc@{}}
\toprule
Metric & FT & \method (w/o $\mathcal L_{\mathrm{align}}$)
& \cellcolor{blue!5}\method \\
\midrule
Time/update
& $6.85$s
& $\mathbf{6.30}$s
& \cellcolor{blue!5}$7.30$s \\
Peak/GPU (GiB)
& 35.15 & \textbf{20.18}
& \cellcolor{blue!5}23.29 \\
\bottomrule
\end{tabular*}
\vspace{-2mm}
\end{table}

\begin{table}[t]
\centering
\vspace{-1mm}
\caption{\textbf{Average crop image coverage (\%).}
Percentage of crop area covered by the source image.
Pairs indicate left/right wrists.}
\vspace{-2mm}
\label{tab:crop_coverage}
\footnotesize
\setlength{\tabcolsep}{1.5pt}
\renewcommand{\arraystretch}{1.04}
\begin{tabular*}{\linewidth}{@{\extracolsep{\fill}}cccc@{}}
\toprule
LIBERO & RoboTwin~2.0 & Real-World & RoboCasa  \\
\midrule
97.50 & 52.32 / 40.97 & 93.78 / 89.38 & 44.46 / 47.76 \\
\bottomrule
\end{tabular*}
\vspace{-6.5mm}
\end{table}

\vspace{-2.5mm}
\section{Conclusion and Future Work}
\vspace{-0.75mm}

\method completes missing wrist features for frozen VLAs
using tool-centered crops and geometry-guided readout.
Simulation and real robot experiments show effective
adaptation with small trainable modules while preserving
the recipient's full-view capability.
These modules can be reused across camera configurations
and activated mid-episode without further optimization.
The same construction also benefits policy learning
with head-camera RGB alone.

For wrist-feature completion from human videos, off-the-shelf 3D hand-pose estimation may provide hand-centered geometry.
Building on our RoboCasa setup, \method could leverage action retargeting to support VLA training without wrist-camera data, reducing reliance on costly teleoperation.
\section*{LLM Usage Statement}
We used Claude and ChatGPT as assistants throughout the research process, 
including experimental implementation and visualization of results. 
We also used both tools to improve the clarity of the manuscript. 
All AI-generated content was reviewed by the authors.
We retain full responsibility for the research ideas, methodological decisions, scientific claims, and experimental results.
{
    \small
    \bibliographystyle{ieeenat_fullname}
    \bibliography{main}
}

\clearpage
\setcounter{page}{1}
\setcounter{section}{0}
\setcounter{figure}{0}
\setcounter{table}{0}
\setcounter{equation}{0}
\renewcommand{\thesection}{\Alph{section}}
\renewcommand{\thefigure}{S\arabic{figure}}
\renewcommand{\thetable}{S\arabic{table}}
\renewcommand{\theequation}{S\arabic{equation}}
\renewcommand{\thepage}{S\arabic{page}}
\renewcommand{\theHsection}{supp.\Alph{section}}
\renewcommand{\theHsubsection}{supp.\Alph{section}.\arabic{subsection}}
\renewcommand{\theHfigure}{supp.\arabic{figure}}
\renewcommand{\theHtable}{supp.\arabic{table}}
\renewcommand{\theHequation}{supp.\arabic{equation}}
\makeatletter
\setlength{\@fptop}{0pt}
\setlength{\@dblfptop}{0pt}
\makeatother
\maketitlesupplementary
\providecommand{\suppplaceholder}[2]{\fbox{\parbox[c][#1][c]{0.95\linewidth}{\centering\small #2}}}

\noindent
{\setlength{\fboxsep}{7pt}
\colorbox{blue!3}{\parbox{\dimexpr\linewidth-2\fboxsep\relax}{%
\begin{center}\large\bfseries Overview\end{center}
\small
This supplementary material provides additional details on the adapter architecture, geometric construction, and training procedure. 
We further examine sensitivity to calibration errors and present qualitative examples from simulated and real-world tasks. 
For missing-view adaptation, we train only the adapters while keeping the pretrained policy frozen. 
On RoboCasa, we jointly train the adapters and the policy's native trainable components using action supervision.

\vspace{2mm}
\renewcommand{\arraystretch}{1.12}
\begin{tabular*}{\linewidth}{@{\extracolsep{\fill}}lr@{}}
\hyperref[supp:interfaces]{\ref*{supp:interfaces}. Adapter and native interfaces}
 & \pageref*{supp:interfaces} \\
\hyperref[supp:geometry]{\ref*{supp:geometry}. Geometry and image processing}
 & \pageref*{supp:geometry} \\
\hyperref[supp:training]{\ref*{supp:training}. Objectives and optimization}
 & \pageref*{supp:training} \\
\hyperref[supp:evaluation]{\ref*{supp:evaluation}. Evaluation and comparisons}
 & \pageref*{supp:evaluation} \\
\hyperref[supp:cost]{\ref*{supp:cost}. Runtime and training cost}
 & \pageref*{supp:cost} \\
\hyperref[supp:sensitivity]{\ref*{supp:sensitivity}. Calibration-error sensitivity}
 & \pageref*{supp:sensitivity} \\
\hyperref[supp:qualitative]{\ref*{supp:qualitative}. Additional qualitative examples}
 & \pageref*{supp:qualitative} \\
\hyperref[supp:robocasa_support]{\ref*{supp:robocasa_support}. RoboCasa head-only learning}
 & \pageref*{supp:robocasa_support} \\
\hyperref[supp:real_deployment]{\ref*{supp:real_deployment}. Real-world deployment}
 & \pageref*{supp:real_deployment} \\
\end{tabular*}
}}}
\par\vspace{3mm}

\section{Adapter and Native Interfaces}
\label{supp:interfaces}
We call the pretrained VLA receiving completed visual features
the \emph{recipient}. Native processing refers to its existing
preprocessing, feature interfaces, and action computation.
\subsection{Contextual wrist queries}
We form each wrist's query memory from selected native encoder
outputs of its tool-centered external crop. The full external
image retains its native path into the recipient. Each crop
stream is normalized and projected to width 512,
then augmented with a fixed two-dimensional positional encoding
and a learned stream embedding.
For $\pi_{0.5}$, the memory contains SigLIP blocks 5, 12, and 19
and the final visual embedding.
For GR00T N1.7, the memory contains the final merged feature followed by three DeepStack features from visual blocks 5, 11, and 17. 
These streams share a normalization layer and an input projection. For $\pi_{0.5}$, each stream uses a separate input projection.
\cref{supp:architecture} summarizes the native interfaces.
Each decoder block applies pre-normalized query self-attention,
query-to-memory cross-attention, and a feed-forward residual,
with zero attention dropout. In the GR00T LIBERO-Long adapter, learned
queries and stream embeddings start from a normal distribution
with standard deviation 0.02. \method and the capacity-matched
2D baseline share the contextual-module initialization.

\begin{table*}[t]
\centering
\caption{\textbf{Adapter interfaces.} Counts are per wrist and exclude
recipient parameters. Encoder block indices are zero-based.
The GR00T interface applies to LIBERO, SO-101, and RoboCasa.}
\label{supp:architecture}
\small
\setlength{\tabcolsep}{5pt}
\begin{tabular}{lcc}
\toprule
Component & $\pi_{0.5}$ & GR00T N1.7 \\
\midrule
Query tokens and width & $256\times512$ & $64\times512$ \\
Memory streams & $3\times(256\times1152)$, $256\times2048$ & $4\times(64\times2048)$ \\
Grid input, before projection & block 5, $256\times1152$ & block 5, $256\times1024$ \\
Context decoder & \multicolumn{2}{c}{2 blocks, 8 heads, FFN width 2048} \\
Grid and refinement & \multicolumn{2}{c}{$8^3$ cells, 128 channels, two $3^3$ convolutions} \\
Ray candidates & \multicolumn{2}{c}{16 bin centers and one shared learned null vector} \\
Ray attention and FFN & \multicolumn{2}{c}{4 heads, total width 128, FFN width 256} \\
Ray residual projection & \multicolumn{2}{c}{$128\to512$, initialized to zero} \\
Native output & one $256\times2048$ stream & four $64\times2048$ streams \\
Learnable parameters & 13,746,048 & 15,005,056 \\
\bottomrule
\end{tabular}
\end{table*}

\subsection{Grid construction and ray readout}
The grid and query memory use separate normalization and
projection paths. For $\pi_{0.5}$, both paths receive block-5
crop features, projected to widths 128 and 512, respectively.
For GR00T, the grid receives the unmerged $16\times16$ block-5
features with 1,024 channels, while query memory uses the
native $8\times8$ merged and DeepStack streams with 2,048
channels. The grid path applies LayerNorm and a linear
projection to 128 channels before two-dimensional bilinear
sampling. Grid-cell centers are projected into the
processed crop raster. Their sampled features are gated by
source-image support, then combined with position and support
embeddings. A block of two 3D convolutions
with GELU refines the volume through one residual connection.

For each ray intersecting the local volume, we divide the valid interval into 16 equal bins and sample their midpoints. 
Grid anchors are placed at cell centers, and trilinear interpolation follows the same convention.
For lower and upper box corners $\mathbf b^-,\mathbf b^+$,
axis $a\in\{x,y,z\}$, and cell index
$i_a\in\{0,\ldots,n_a-1\}$,
\begin{equation}
 x_{\mathbf i,a}=b_a^-+
 \frac{i_a+\tfrac12}{n_a}(b_a^+-b_a^-),\qquad n_a=8.
 \label{supp:eq:grid_centers}
\end{equation}
Let $[\rho_u^-,\rho_u^+]$ denote the segment of the forward ray inside the local volume after applying the near constraint. We sample candidate locations as
\begin{equation}
 \begin{aligned}
 \rho_{u,p}&=\rho_u^-+
 \frac{p-\tfrac12}{P}(\rho_u^+-\rho_u^-),\quad p=1,\ldots,P,\\
 \mathbf r_{u,p}&=\mathbf o_u+\rho_{u,p}\mathbf d_u,
 \qquad \|\mathbf d_u\|_2=1,\quad P=16.
 \end{aligned}
 \label{supp:eq:bin_centers}
\end{equation}
The normalized volume-sampling coordinate is
$2(\mathbf r-\mathbf b^-)/(\mathbf b^+-\mathbf b^-)-1$,
with elementwise arithmetic. Grid-cell centers therefore map
to $-1+(2i_a+1)/n_a$, rather than the box endpoints.
The support flag records a geometric in-raster test in the
source and crop coordinate systems.
Unsupported anchors retain their position and support
embeddings, allowing volume refinement to use context.

The ray-attention query combines the contextual query with
separate projections of a 12-dimensional tool-pose code
(translation and the flattened rotation matrix of the grid
frame in the benchmark's fixed reference frame)
and a six-dimensional ray code (tool-frame origin and unit
direction). Candidate coordinates are centered and scaled
by the box half-widths, and ray distance is divided by
0.2\,m. 
The normalized position, ray distance, and interpolated support form a five-dimensional input to a two-layer geometry MLP with 128-dimensional hidden and output features and a GELU activation. 
Ray distance is measured along the unit ray from the wrist-camera center.

Ray attention normalizes the query and candidate features before computing attention. 
A feed-forward block followed by a linear projection from 128 to 512 dimensions produces the query residual. 
Each reader uses one learned null vector shared across its queries. For a valid ray, attention selects among the 16 sampled candidates and this null vector. 
We disable geometric refinement when a target token lies in image padding, backprojection is invalid, or its ray does not intersect the local volume. 
In these cases, the null candidate receives unit probability and the geometric update $\Delta_u$ is zero. 
The output projection therefore receives the unchanged contextual query $Q_u$. Source-anchor support is handled separately and does not directly determine this validity gate. 
The final projection of the geometric residual is zero-initialized.

\subsection{Writing native visual features}
For $\pi_{0.5}$, we project the normalized queries to the 2,048-dim native visual embedding. For GR00T, we predict the merged feature and three DeepStack features using a shared output normalization and four separate linear projections,
\begin{equation}
 \widehat Z_m^{(k)}=W_{\mathrm{out}}^{(k)}
 \operatorname{LN}(Q_m+\Delta_m)+b_{\mathrm{out}}^{(k)},
 \quad k=0,1,2,3.
\end{equation}
The completed streams are inserted at their native locations.
The retained views, instruction, and state continue through
the recipient's original processing path.

\section{Geometry and Image Processing}
\label{supp:geometry}
\subsection{Frames and calibration}
We use $\mathbf T_{A\leftarrow B}$ to map coordinates from
frame $B$ to frame $A$. The local volume is expressed in a
tool-relative grid frame $H_m$ associated with wrist $m$.
Robot state determines $\mathbf T_{B\leftarrow H_m}$ through
forward kinematics and a fixed tool transform, or through
the benchmark's current end-effector pose.
The camera-to-tool mounting transform is fixed across
episodes. Geometry uses unnormalized physical state before
native normalization, discretization, or state dropout.

The implementation fixes a reference frame $F$ for each
benchmark and applies the calibrated conversion
$\mathbf T_{F\leftarrow H}=\mathbf T_{F\leftarrow B}
\mathbf T_{B\leftarrow H}$.
LIBERO uses the simulator's world frame for its provided end-effector poses. RoboTwin uses the calibrated world frame for forward kinematics. SO-101 uses the external camera's optical frame, and RoboCasa uses the GR1 kinematic reference frame.
Camera matrices use the same reference, so the
relative projection is unchanged. The 12-dimensional pose
code is formed in $F$, and this coordinate convention is
kept fixed between training and deployment.

Image preprocessing and calibration act in different coordinate
systems. We first map a target token center back through the
recorded crop, resize, and padding transforms, and then apply
calibrated camera backprojection. Source projection is followed
by the source-image preprocessing transform.
This avoids treating a processed token coordinate as a raw
sensor pixel. Pixel centers and image flips are handled by
the corresponding benchmark transform.
Writing $\pi_c$ for calibrated source-camera projection and
$\mathcal A_c$ for its raw-to-processed raster map gives
\begin{equation}
 \begin{aligned}
 \mathbf x_c&=\mathbf R_{c\leftarrow H}\mathbf x_H
                 +\mathbf t_{c\leftarrow H},\\
 u_c(\mathbf x_H)&=\mathcal A_c\bigl(\pi_c(\mathbf x_c)\bigr).
 \end{aligned}
 \label{supp:eq:calibrated_projection}
\end{equation}
The relative transform is
$\mathbf T_{c\leftarrow H}=\mathbf T_{c\leftarrow F}
\mathbf T_{F\leftarrow H}$.
For a valid target-token center $u$ in the processed wrist image, we obtain the unit optical-frame bearing using $\beta_W$ as follows.
\begin{equation}
 \begin{aligned}
 \mathbf o_u&=\mathbf t_{H\leftarrow W},\\
 \mathbf d_u&=\mathbf R_{H\leftarrow W}\,
       \beta_W\bigl(\mathcal A_W^{-1}(u)\bigr).
 \end{aligned}
 \label{supp:eq:calibrated_bearing}
\end{equation}
For a pinhole camera,
$\beta_W(v)=\operatorname{normalize}(K_W^{-1}\bar v)$.
For SO-101, $\pi_c$ includes lens distortion and $\beta_W$
uses its calibrated inverse. 
The image-coordinate transforms account for cropping, resizing, padding, flips, and feature stride. Lens distortion is handled by the calibrated camera model.

\begin{table*}[t]
\centering
\caption{\textbf{Benchmark geometry.} Crop widths refer to source
pixels before native preprocessing. A retained wrist continues
to supply its actual RGB. SO-101 lists the nominal footprint
before spatial augmentation.}
\label{supp:benchmark_geometry}
\small
\setlength{\tabcolsep}{4pt}
\begin{tabular}{lp{.20\textwidth}p{.23\textwidth}p{.32\textwidth}}
\toprule
Setting & Source crop & Tool pose & Query geometry \\
\midrule
LIBERO & $96\times96$ & Current end-effector pose
 & Native wrist intrinsics and a fixed wrist-to-tool transform \\
RoboTwin & $120\times120$ on $320\times240$ head RGB
 & Joint drive-target FK and a fixed TCP
 & Native wrist calibration and terminal-link tool offset \\
SO-101 & $480\times480$ on external RGB
 & Calibrated joints, URDF, and fixed tool transform
 & Wrist intrinsics, hand--eye calibration, and lens distortion \\
RoboCasa & $96\times96$ on provided $256\times256$ head RGB
 & Observed state and end-effector kinematics
 & Explicit virtual wrist frames; head intrinsics reused \\
\bottomrule
\end{tabular}
\end{table*}

\subsection{Source crops and native rasters}
We center a fixed-size source crop at the projection of the
physical tool origin (the end-effector origin $E_m$ on
RoboCasa). When it extends outside the image, the missing
portion is padded. We do not move the crop center to keep
it inside the image. The crop therefore preserves a consistent
relationship between local image coordinates and tool pose.

On LIBERO, the $96\times96$ crop is resized before native preprocessing. GR00T applies the recorded central 95\% image transform, while $\pi_{0.5}$ uses its native image resolution. We track the spatial coordinates of the early features and final visual tokens separately.
On RoboTwin, the crop passes through the native $\pi_{0.5}$
preprocessing. Letterboxing of a native wrist image is also
accounted for when constructing target rays.
Padding in the target image and padding in a language prefix
are distinct masks.
For example, RoboTwin's native $320\times240$ wrist image
becomes $224\times168$ content with 28-pixel bars above
and below. Of the $16\times16$ target-token centers,
192 lie in image content. The geometric gate additionally
requires a ray--box intersection. Conditioning alignment
uses the native prefix-token mask separately, so visual
tokens on letterbox bars can remain valid conditioning
positions even when their geometric update is disabled.
For SO-101, source crops are derived from the observed head
image after its native spatial augmentation. The recorded
letterbox and fractional-crop transform maps the nominal
480-pixel source footprint to the augmented raster; the
implemented 101-pixel window is then resized for Qwen.
The same recorded transform is used by the geometric path
rather than independently resampling the source crop.

\subsection{Physical grid bounds}
The reference tool-frame box has corners
$\mathbf b^-=(-0.06,-0.06,-0.05)$\,m and
$\mathbf b^+=(0.06,0.06,0.15)$\,m,
giving a $12\times12\times20$\,cm volume.
Multiple depth candidates can project to the same source pixel. The action and conditioning losses guide the model in selecting among them.

LIBERO and RoboCasa require ray distance $\rho\ge10^{-6}$\,m.
RoboTwin and SO-101 use optical near depths
$z_{\min}=0.1$\,m and $10^{-6}$\,m, respectively.
Their ray bound is $\rho\ge z_{\min}/d_z^W$, where $d_z^W$
is the unit bearing's optical-axis component.

\subsection{RoboTwin tool convention}
We use the original commanded joint
drive targets for forward kinematics and a fixed 0.12\,m
offset along the terminal link's $x$ axis.
The tool axes are defined by
$x_H=y_{\mathrm{link6}}$, $y_H=z_{\mathrm{link6}}$, and
$z_H=x_{\mathrm{link6}}$.
This fixed transform is used consistently for crop centers,
the local grid, and wrist-ray construction.
The crop size is specified in pixels and does not change
this physical tool transform.

\subsection{SO-101 calibration}
The bimanual SO-101 setup uses one external and two wrist
cameras. Joint calibration, the URDF, and hand--eye calibration
define the camera and tool transforms.
The fixed tool translation in the gripper frame is approximately
$(-7.90,-0.218,-98.13)$\,mm, with rotation approximately
$R_y(\pi)$. We use this calibrated transform rather than an
unmodified gripper origin.

The camera model includes OpenCV's five distortion coefficients.
We project into the original distorted external image and use
distortion-aware wrist backprojection. The RGB images are not
assumed to have been globally undistorted.
Lens distortion is separate from the affine transforms used
for cropping, resizing, and padding.
Calibration intrinsics use the standard OpenCV pixel-center
convention. The geometric implementation uses continuous
pixel-edge coordinates, adding 0.5 to the principal point
when converting conventions. Backprojection is restricted
to the calibrated monotonic branch of the distortion model
and requires a forward round-trip error below 0.05 pixels.
This tolerance checks numerical inversion consistency,
rather than physical calibration accuracy. An invalid
inverse disables its geometric update through the gate
in \cref{supp:interfaces}.
The fixed calibration was selected using 714 static wrist
frames from recorded training episodes, without downstream
policy loss or success rates, and is unchanged at deployment.

\begin{figure*}[t]
\centering
\includegraphics[width=\textwidth]{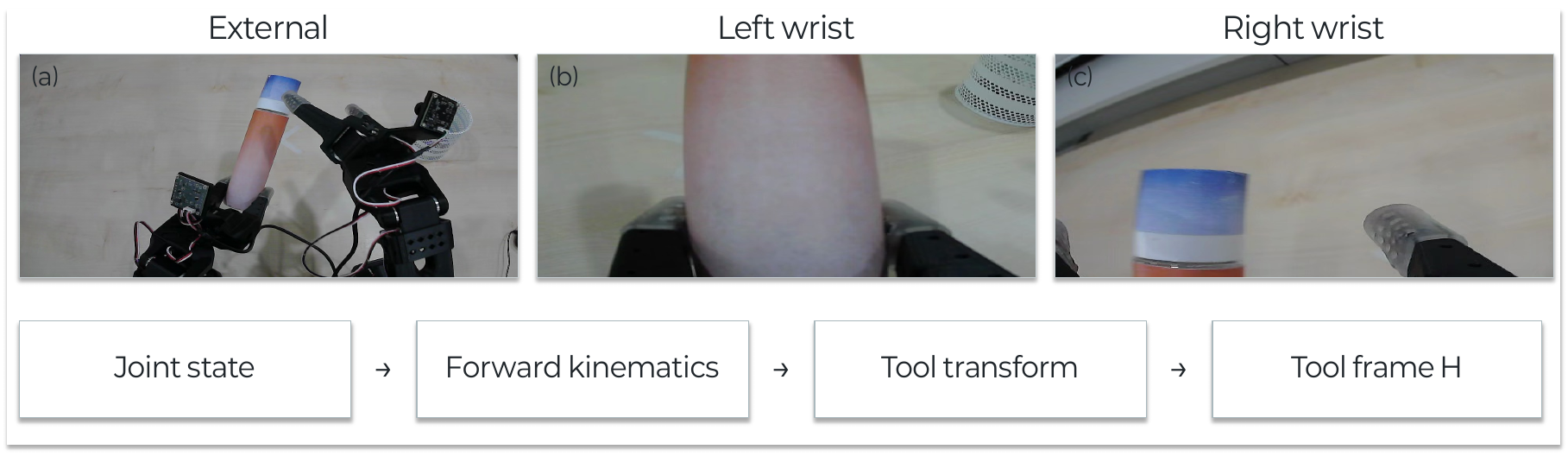}
\caption{\textbf{Real-robot geometry and observations.}
The external camera (a) shows both arms. The left (b) and right (c)
wrist cameras show the interaction from their respective grippers.
Below, forward kinematics gives the gripper pose from the calibrated
joint state. Applying the fixed tool transform gives the pose of
frame $H$ used for crop placement and ray construction.}
\label{supp:real_setup}
\end{figure*}

\subsection{RoboCasa virtual wrists}
RoboCasa supplies head RGB without wrist images.
Each reader uses a virtual wrist frame $V_m$ rigidly attached
to the physical end-effector frame $E_m$. The grid frame is
$H_m=V_m$, with fixed transform
\begin{equation}
 \begin{aligned}
 \mathbf T_{E_m\leftarrow V_m}&=
 \begin{bmatrix}
 R_{E\leftarrow V}&(0,0,-0.06)^\top\\0&1
 \end{bmatrix},\\
 R_{E\leftarrow V}&=\begin{bmatrix}0&0&-1\\-1&0&0\\0&1&0\end{bmatrix}.
 \end{aligned}
 \label{supp:eq:virtual_frame}
\end{equation}
Translation is in meters, and the virtual forward $+z$ axis
follows the physical end effector's $-x$ axis. Thus
$\mathbf T_{F\leftarrow H_m}=\mathbf T_{F\leftarrow E_m}
\mathbf T_{E_m\leftarrow V_m}$ defines both grid placement
and the pose code. Query rays originate at the virtual origin
and use the raw head-camera intrinsic matrix with its
$800\times1280$ raster domain on an $8\times8$ query lattice.
These virtual queries provide tool-relative features for
head-only policy learning.
Source projection separately follows the provided image
transform: crop raw rows $[310,770)$ and columns
$[110,1130)$, resize to $480\times720$, pad 120 rows
above and below, and resize to $256\times256$.
Raw virtual-query intrinsics and processed source-image
coordinates are therefore kept separate.
The $96\times96$ source crop is centered at the projected
physical origin $E_m$, while the offset frame $V_m$ defines
the query rays and grid. Ray refinement also requires finite
positive head-camera depth at this physical origin.
End-effector and head-camera poses come from observed-state
forward kinematics. The two readers are independent.

\subsection{Crop coverage}
We measure the overlap of each nominal source crop with the
supplied source-image raster. This auxiliary statistic
describes the available local image evidence, rather than
object visibility or occlusion. It uses raster boundaries
without thresholding RGB values.
For crop footprint $\mathcal C_{im}$ of wrist $m$ in frame $i$,
and supplied source raster $\mathcal R_i$ in the
same coordinates, we compute
\begin{equation}
 \eta_{im}=\frac{|\mathcal C_{im}\cap\mathcal R_i|}{w_c h_c},
 \qquad
 \bar\eta_m=\frac{1}{n_m}\sum_{i=1}^{n_m}\eta_{im}.
 \label{supp:eq:crop_coverage}
\end{equation}
Here $w_c,h_c$ are crop width and height, $|\cdot|$ denotes
area, and $n_m$ is the number of
included training frames. Padding already present within a
supplied raster remains part of that raster. The RoboCasa
values therefore use the same definition as the main paper.
For LIBERO, suite averaging gives each of four suites equal
weight, whereas frame pooling weights by training-frame counts.
For suite mean $\bar\eta_s$ and admitted frame count $n_s$,
\begin{equation}
 \bar\eta_{\mathrm{suite}}=\frac14\sum_{s=1}^4\bar\eta_s,
 \qquad
 \bar\eta_{\mathrm{pool}}=
 \frac{\sum_{s=1}^4 n_s\bar\eta_s}{\sum_{s=1}^4 n_s}.
 \label{supp:eq:coverage_pooling}
\end{equation}
\cref{supp:training_crop_area} reports both LIBERO aggregates
and the per-wrist values. Coverage measures crop overlap with the supplied image. It does not establish the cause of performance differences across benchmarks.

\begin{table*}[t]
\centering
\caption{\textbf{Coverage of nominal training source crops.}
Mean crop-area fraction (\%) overlapping the supplied source
raster, before backbone preprocessing and spatial augmentation.
Any padding already within that raster is included. Counts
refer to admissible frames per wrist, including inactive arms.
$\dagger$ RoboTwin uses a sampled first-256-row diagnostic.}
\label{supp:training_crop_area}
\small
\setlength{\tabcolsep}{5pt}
\begin{tabular*}{\textwidth}{@{\extracolsep{\fill}}lrrrr@{}}
\toprule
Dataset & Frames per wrist & Crop (px) & Left/single & Right \\
\midrule
LIBERO Spatial, $\pi_{0.5}$ & 52,970 & 96 & 96.59 & --- \\
LIBERO Object, $\pi_{0.5}$ & 66,984 & 96 & 99.62 & --- \\
LIBERO Goal, $\pi_{0.5}$ & 52,042 & 96 & 99.20 & --- \\
LIBERO-Long, $\pi_{0.5}$ & 101,469 & 96 & 94.60 & --- \\
LIBERO equal-suite mean & 273,465 & 96 & 97.50 & --- \\
LIBERO pooled frames & 273,465 & 96 & 97.09 & --- \\
LIBERO-Long, GR00T population & 95,784 & 96 & 95.36 & --- \\
RoboCasa, pooled frames & 5,652,277 & 96 & 44.46 & 47.76 \\
SO-101 handover & 28,750 & 480 & 92.51 & 90.51 \\
SO-101 open lid & 25,003 & 480 & 98.14 & 89.91 \\
SO-101 pick/place & 22,632 & 480 & 90.59 & 87.36 \\
SO-101 pooled frames & 76,385 & 480 & 93.78 & 89.38 \\
\midrule
RoboTwin diagnostic sample$^\dagger$ & 256 & 120 & 52.32 & 40.97 \\
\bottomrule
\end{tabular*}
\end{table*}

We report the GR00T LIBERO-Long training set separately from the four-suite aggregate. Frame counts include each eligible training frame once and follow the action-horizon requirements of the corresponding dataset. SO-101 coverage is measured using the nominal 480-pixel crop footprint. RoboTwin coverage is estimated from the 256 entries used in the diagnostic sample and does not represent an average over the full training dataset.

\section{Objectives and Optimization}
\label{supp:training}
\subsection{Writer initialization}
For missing-view adaptation, we calibrate the writer scale
before optimization using source-crop features only.
For $\pi_{0.5}$, let $S$ be the native source-crop features
and $Y_0$ the unscaled writer output. We initialize
\begin{equation}
 g=\frac{s(S)}{s(Y_0)},\qquad
 W=gW_0,\qquad b=\mu(S)-g\mu(Y_0),
\end{equation}
where $\mu$ is the per-channel mean over examples and tokens,
and $s$ is the RMS after subtracting that mean.
The GR00T LIBERO and SO-101 recipes instead rescale
each writer matrix by its source-to-output RMS ratio and
retain zero writer biases.
These initial statistics use training crops without actual
wrist images, action targets, or rollout outcomes.
The ray-residual output remains initialized to zero.

\subsection{Frozen recipient and teacher}
For missing-view adaptation, only adapter parameters are
optimized. The native action loss trains completed tokens
through the frozen recipient to support action prediction.
Conditioning alignment uses the same recipient with paired
wrist images as a stop-gradient full-view reference,
encouraging compatibility with its native conditioning.
Both losses backpropagate to the adapter through the
unchanged recipient.
The objective is
\begin{equation}
 \mathcal L=\mathcal L_{\mathrm{act}}+
 \lambda\,\mathcal L_{\mathrm{align}}.
\end{equation}
We use $\lambda=1$ with alignment and $\lambda=0$ in the
corresponding ablation. RoboCasa uses action supervision only
because its data do not contain the wrist-image teacher.

\subsection{Valid-token conditioning alignment}
The alignment mask selects valid conditioning tokens,
not unpadded pixels inside a crop. A generated wrist token
remains a valid conditioning position even if its ray has
low source support or uses the null fallback.
For GR00T, write $C=(C_{\mathrm{VL}},C_s)$, with native
encoded robot state $C_s$. We align $C_{\mathrm{VL}}$ after
native visual--language normalization and self-attention.
With binary valid-token mask $p_{bt}$
and conditioning width $D_C$, we use
\begin{equation}
 \mathcal L_{\mathrm{align}}^{\mathrm{GR}}=
 \frac{\sum_{b,t,d}p_{bt}
 (\widehat C_{\mathrm{VL},btd}-
 \operatorname{sg}(C^{\mathrm{full}}_{\mathrm{VL},btd}))^2}
 {D_C\sum_{b,t}p_{bt}}.
 \label{supp:eq:alignment_gr}
\end{equation}
Here $\operatorname{sg}$ denotes stop-gradient. The target
is the recipient's downstream visual--language conditioning.
The GR00T LIBERO recipe uses unpadded, same-task
microbatches. SO-101 groups samples by valid prefix length
and removes left padding before native conditioning
self-attention, which has no padding-mask input.
Squared errors and valid-token counts are then summed
across groups before normalization.

For $\pi_{0.5}$, conditioning comprises the prefix key and
value caches from all 18 layers. With $L$ layers,
$H_{\mathrm{KV}}$ heads, head width $D_{\mathrm{KV}}$, and
$N_p=\sum_{b,t}p_{bt}$, the loss is
\begin{equation}
 \mathcal L_{\mathrm{align}}^{\pi}=
 \frac{\sum_{j,b,t,h,d}p_{bt}
 [(\delta K_{jbthd})^2+(\delta V_{jbthd})^2]}
 {2LH_{\mathrm{KV}}D_{\mathrm{KV}}N_p},
 \label{supp:eq:alignment_pi}
\end{equation}
where $\delta K=\widehat K-\operatorname{sg}(K^{\mathrm{full}})$
and analogously for $\delta V$.
Alignment includes valid prefix positions corresponding to retained visual features, completed wrist features, instructions, and discretized state tokens when present. We exclude prompt padding, masked camera slots, and action tokens. 
The native attention mask prevents prefix dependence on the action sequence. Squared errors are accumulated in FP32.

\subsection{Native action loss}
The action and conditioning masks serve different purposes.
GR00T weights elementwise flow error by the native action
mask over valid prediction times and physical action channels,
and divides by the mask sum plus $10^{-6}$.
For SO-101 length groups, action-error sums and mask sums
are combined before this division.
$\pi_{0.5}$ retains the native mean over its horizon and
32-dimensional padded action representation.

\begin{table*}[t]
\centering
\caption{\textbf{Optimization settings.} The GR00T LIBERO column applies
to all four suites. The first three columns describe missing-view
adaptation. RoboCasa jointly trains two independent adapters
and the native action scope.}
\label{supp:optimization}
\small
\setlength{\tabcolsep}{5pt}
\begin{tabular}{lcccc}
\toprule
Setting & $\pi_{0.5}$ adaptation & GR00T LIBERO & GR00T SO-101 & GR00T RoboCasa \\
\midrule
Updates & 10,000 & 10,000 & 10,000 & 30,000 \\
Global batch & 256 & 640 & 32 & 512 \\
Optimizer & AdamW & AdamW & AdamW & AdamW \\
Peak learning rate & $5\!\times\!10^{-5}$ & $10^{-4}$ & $10^{-4}$ & $10^{-4}$ \\
Warm-up updates & 500 & 500 & 500 & 1,500 \\
Schedule & cosine & cosine & cosine & cosine \\
Final learning rate & $5\!\times\!10^{-6}$ & 0 & 0 & 0 \\
Adam $\beta_1,\beta_2$ & $0.9,0.95$ & $0.9,0.999$ & $0.9,0.999$ & $0.9,0.999$ \\
Adam $\epsilon$ & $10^{-8}$ & $10^{-8}$ & $10^{-8}$ & $10^{-8}$ \\
Weight decay & $10^{-10}$ & $10^{-5}$ & $10^{-5}$ & $10^{-5}$ \\
Gradient clipping & 1 & 1 & 1 & 1 \\
EMA decay & 0.999 & none & none & none \\
Alignment weight & 1 & 1 & 1 & 0 \\
\bottomrule
\end{tabular}
\vspace{-5pt}
\end{table*}

\subsection{Trainable components and numerical precision}
\noindent\textbf{Missing-view adaptation.}
We retain the native action objective and preprocessing. Adapter parameters and optimizer states are stored in FP32, while the frozen policy retains its BF16 computation. 
Gradients are not propagated into the source encoder features or teacher targets. We evaluate the adapter after the final training update and use its exponential moving average for $\pi_{0.5}$.

\noindent\textbf{GR00T LIBERO.}
All four suites use the settings in \cref{supp:optimization},
with four microbatches of 160 examples per update and a
suite-specific recipient and training dataset.
Encoded-state dropout (0.2) regularizes action-model training. 
Geometry is computed from the physical state before dropout.

\noindent\textbf{SO-101.}
Training uses one device, batch 32, and no accumulation.
Native regularization retains processor-state
dropout and flow state-feature dropout, both at 0.2.
Native decay/no-decay parameter groups are retained.

\noindent\textbf{RoboCasa.}
Both methods start from the same GR00T~N1.7 base checkpoint. With \method{}, the two independent adapters and the native trainable policy components are optimized together from the first update. 
We use four devices with 32 examples per device and four gradient accumulation steps, giving a global batch size of 512. The vision and language backbone remains frozen. 
We optimize the native projector, action-related modules, vision-language normalization, and both adapters. The native trainable components contain 1,620,515,968 parameters. 
The two adapters add 30,010,112 parameters, giving a total of 1,650,526,080, excluding fixed positional buffers.

\subsection{Native fine-tuning baselines}
\label{supp:ft_recipe}
FT starts from the same full-view recipient used by the
corresponding missing-view experiment and optimizes the
backbone's native fine-tuning scope with action supervision
only. 
Missing views are excluded from the policy inputs. GR00T omits the corresponding views, while $\pi_{0.5}$ retains masked camera slots.
Left-, right-, and both-wrist loss use separately trained
policies on RoboTwin and SO-101.

For $\pi_{0.5}$, we use the OpenPI training implementation~\cite{intelligence2025pi_05},
including its flow objective, image augmentation,
state/action transforms, normalization, AdamW, gradient
clipping, and EMA.
All 3,353,433,872 native policy parameters are trainable.
Policy parameters, Adam moments, and
EMA weights are stored in FP32, with native BF16 computation.
One model covers all four LIBERO suites, whereas RoboTwin
uses its benchmark-specific recipient and action interface.
We retain the checkpoint's normalization statistics and
state/action representation in each case.

For GR00T~\cite{nvidia2026isaacgroot}, native fine-tuning keeps the vision and language backbone frozen while optimizing the projector and action-related components. 
These include conditioning normalization and self-attention, state and action projections, and the diffusion transformer, for a total of 1,620,515,968 trainable parameters. 
Trainable weights and optimizer states are stored in FP32, while computation uses BF16 where supported. 
LIBERO uses one policy per suite. 
Its FT implementation trains from cached frozen-backbone features
without stochastic image augmentation. SO-101 and RoboCasa
use their recorded native image-processing pipelines.
The SO-101 policies start from the same full-view 20K
checkpoint used by the adapters and receive 10K further updates.
The RoboCasa FT baseline uses head-camera RGB and the same
native action scope and 30K-update budget.

\begin{table*}[t]
\centering
\caption{\textbf{Native fine-tuning settings.} Batch size denotes the number of examples per optimizer update, including gradient accumulation. Trainable components follow the native implementation of each backbone.}
\label{supp:ft_hyperparameters}
\small
\setlength{\tabcolsep}{5pt}
\begin{tabular}{lrrrrrrl}
\toprule
Backbone and benchmark & Updates & Batch & Seed & Peak LR & Final LR & Warm-up & EMA \\
\midrule
$\pi_{0.5}$, LIBERO / RoboTwin & 10,000 & 256 & 2029 & $5\!\times\!10^{-5}$ & $5\!\times\!10^{-6}$ & 500 & 0.999 \\
GR00T, LIBERO & 10,000 & 640 & 0 & $10^{-4}$ & 0 & 500 & none \\
GR00T, SO-101 & 10,000 & 32 & 42 & $10^{-4}$ & 0 & 500 & none \\
GR00T, RoboCasa & 30,000 & 512 & 42 & $10^{-4}$ & 0 & 1,500 & none \\
\bottomrule
\end{tabular}
\vspace{-5pt}
\end{table*}

\Cref{supp:ft_hyperparameters} specifies the actual FT
budgets and schedules. All use cosine decay after warm-up,
AdamW with $\epsilon=10^{-8}$, and gradient clipping at 1.
OpenPI uses $(\beta_1,\beta_2)=(0.9,0.95)$ with weight decay $10^{-10}$. GR00T uses $(0.9,0.999)$ with weight decay $10^{-5}$.
We evaluate the final scheduled checkpoint,
using EMA for $\pi_{0.5}$, without success-rate-based
checkpoint selection.

\subsection{Visual soft-prompt training}
\label{supp:vsp_recipe}
VSP learns 16 context tokens of width 2,048 (32,768
parameters) while freezing the recipient, including
the action expert. The tokens are initialized from the
native embedding of a single space. They are inserted
after the native image slots and before instruction/state
tokens in $\pi_{0.5}$, or immediately after the external
image's vision-end token in GR00T. Native positional and
attention-mask construction includes these new positions.
Training minimizes the native action loss, with gradients through the
frozen recipient to the prompt.

Both backbones are trained for 10,000 updates.
The global batches are 256 for $\pi_{0.5}$ and 640 for
GR00T. We select a common prompt learning rate of $10^{-2}$
using native action loss on a fixed training-derived holdout
after 50-update pilots. Main training starts from the
initial prompt and uses all eligible training examples.
The RoboTwin prompt recipe inherits this learning rate
without another benchmark-specific search.
$\pi_{0.5}$ uses native AdamW, a 500-update warm-up, cosine
decay to $10^{-3}$, and EMA 0.999. GR00T uses AdamW with
$(0.9,0.999)$, zero weight decay, cosine decay from the
first update to zero, and no EMA. 
Prompt parameters and optimizer states are stored in FP32. 
The gradient clipping threshold is 1.
We evaluate the final 10K prompt, using EMA for $\pi_{0.5}$.
Prompts are specific to the missing-view condition and
are bypassed when all views are restored.

\subsection{VLA-adapted multi-view distillation}
\label{supp:mvd_recipe}
Our VLA-adapted MVD baseline applies multi-view-to-single-view
distillation~\cite{acar2023visual} to the native VLA action
interface. It transfers full-view teacher information to a
missing-view student using the same demonstrations.
The teacher remains fixed at the initial full-view policy. 
The student starts shares FT's initialization and trainable scope.
The student receives only retained cameras at training
and inference. Actual wrist RGB is available only to the
training teacher. Neither branch uses a completion adapter
or tool-centered crop.

For shared action noise and flow time, let $v^S,v^T$ be
the student and teacher flow velocities, and $h^S,h^T$
their final action-expert hidden states before action
projection. \mbox{We optimize}
\begin{equation}
 \begin{aligned}
 \mathcal L_{\mathrm{MVD}}={}&\mathcal L_{\mathrm{act}}
 +\lambda_v\,\operatorname{MSE}_{\mathrm{act}}
       (v^S,\operatorname{sg}(v^T))\\
 &+\lambda_h\,\operatorname{MSE}_{\mathrm{time}}
       (h^S,\operatorname{sg}(h^T)).
 \end{aligned}
 \label{supp:eq:mvd_loss}
\end{equation}
Velocity distillation averages errors over seven physical action dimensions on LIBERO with $\pi_{0.5}$, 14 dimensions on RoboTwin, and the dimensions selected by the native action mask for GR00T. 
Hidden-state distillation averages over valid prediction steps and all hidden dimensions. 
Each term is normalized by its number of valid elements. The native action loss retains its original normalization.
Student and teacher use synchronized external inputs and
the same noise/time draw. These action-hidden targets are
distinct from \method's conditioning alignment.

\begin{table}[t]
\centering
\caption{\textbf{MVD optimization settings.} Both distillation weights are 0.1. All models are trained for 10K updates with 500 warm-up.}
\label{supp:mvd_hyperparameters}
\small
\setlength{\tabcolsep}{4pt}
\begin{tabular}{lrrrl}
\toprule
Backbone & Batch & Peak LR & Final LR & EMA \\
\midrule
$\pi_{0.5}$ & 256 & $5\!\times\!10^{-5}$ & $5\!\times\!10^{-6}$ & 0.999 \\
GR00T & 640 & $5\!\times\!10^{-5}$ & 0 & none \\
\bottomrule
\end{tabular}
\end{table}

MVD uses the corresponding FT optimizer and precision
settings, with the selected learning rates in
\cref{supp:mvd_hyperparameters}. Learning rates and distillation weights are selected using
native action loss on a training-derived holdout after
50-update pilots. GR00T shares settings across all four
LIBERO suites and trains one student per suite.
Main training starts from a fresh recipient copy and
uses all eligible training examples. RoboTwin inherits the selected
$\pi_{0.5}$ learning rate and distillation weights.
We evaluate the final student checkpoint.
The teacher is used only during training.
Full-view retention is measured by restoring all cameras
for the same student.
\section{Evaluation and Controlled Comparisons}
\label{supp:evaluation}
\subsection{Camera conditions and trial counts}
LIBERO removes its single wrist view while retaining the external image, instruction, and robot state. 
Each of the Spatial, Object, Goal, and Long suites contains ten tasks, with 50 evaluation episodes per task. 
RoboTwin Easy50 evaluates the loss of the left, right, or both wrist views, using 2,500 episodes per condition. 
RoboCasa GR1 Tabletop contains 18 pick-and-place tasks and six tasks requiring placement followed by fixture closure. 
We evaluate 50 episodes per task, giving 1,200 episodes in total. SO-101 uses three tasks with 20 trials each, giving 60 trials per camera condition. Predefined object placements keep initial conditions comparable across methods. 
The policies run on an NVIDIA DGX Spark, and \cref{supp:real_seeds} shows the physical evaluation positions. We evaluate RoboTwin in five groups of ten tasks, using 50 episodes per task. Together, these groups form one evaluation of 2,500 episodes.

For the bimanual missing-view benchmarks,
\cref{supp:camera_conditions} specifies the retained cameras
and active adapters.
Each missing wrist uses its own external crop. An available wrist image follows the native visual pathway and bypasses its adapter.

\begin{table}[t]
\centering
\caption{\textbf{Bimanual missing-view inputs.} RoboTwin and
SO-101 retain the indicated physical RGB streams.
External crops are derived inputs for active wrist adapters.}
\label{supp:camera_conditions}
\small
\setlength{\tabcolsep}{4pt}
\begin{tabular}{lll}
\toprule
Missing & Retained RGB & Active adapters \\
\midrule
Left & External, right & Left \\
Right & External, left & Right \\
Both & External & Left and right \\
None & External, left, right & None \\
\bottomrule
\end{tabular}
\end{table}

We report the evaluations used in the main paper with the
task sets and trial counts above. Native control
and sampling settings are preserved for each backbone and
benchmark.

\subsection{Native action sampling}
On LIBERO, $\pi_{0.5}$ uses horizon 10 with 10 Euler steps
and executes eight actions before replanning.
GR00T retains horizon 40 with four denoising steps and executes
eight actions before the next observation.
RoboTwin $\pi_{0.5}$ retains horizon 50 and 10 Euler steps.
SO-101 supervises 16 physical action steps in its native
padded horizon-40 interface. RoboCasa supervises eight steps
with 29 active action dimensions in the native 132-dimensional
padded interface and executes eight steps.

\subsection{Baseline definitions}
The unadapted recipient and native FT use the same available
cameras as \method. GR00T omits unavailable views.
$\pi_{0.5}$ retains fixed camera slots with zero input and attention masks.
VSP freezes the recipient and learns visual prompt tokens.
MVD trains a missing-view student under full-view teacher
supervision while retaining native action training.

The capacity-matched 2D baseline retains tool-centered
cropping, contextual queries, early features, the same
12-dimensional tool-pose code, native writers, and
conditioning alignment. It replaces the explicit 3D
volume and ray branch with 2D convolutional refinement and
dense 2D cross-attention.
We project the $16\times16$ early feature map to 128 channels and refine it using two $3\times3$ convolutions and a pointwise feed-forward block. 
The feed-forward block has input and output width 128 and hidden width 2,304. 
After adding fixed 2D positional encodings, four-head attention reads all 256 spatial features and a shared null token. 
Its output is projected to the query width using a zero-initialized projection. This branch uses crop features and tool pose without calibrated rays, 3D coordinates, or projected support. 
It contains 14,988,800 trainable parameters, which differs from the 15,005,056 parameters of the GR00T \method{} adapter by 0.11\%. 
All added parameters contribute to the forward computation. Both models use the same training settings for 10,000 updates and share the initialization of the contextual query module. 
This comparison evaluates 3D geometric refinement against a similarly sized 2D branch under shared cropping, pose conditioning, query construction, and training settings.

\subsection{Task-level ablation results}
\label{supp:task_ablation}
\method achieves 81.6\% success compared with 78.2\% for
the capacity-matched 2D baseline, a gain of 3.4 percentage
points. \Cref{supp:libero_task_results} gives 10 tasks
for these recorded evaluations.
\method has higher success on six tasks, equal success
on three, and lower success on one. The suite averages include
every task and all 50 prescribed episodes per task.

\begin{table*}[t]
\centering
\caption{\textbf{Task-level performance on LIBERO-Long with GR00T N1.7.} Success rates are computed over 50 episodes for each of the ten tasks. Both adapters are evaluated after 10,000 training updates.}
\label{supp:libero_task_results}
\small
\setlength{\tabcolsep}{6pt}
\begin{tabular}{lrrr}
\toprule
Task & Capacity-matched 2D & RayWrist & $\Delta$ (pp) \\
\midrule
Stove and moka pot & 82.0 & \textbf{90.0} & +8.0 \\
Bowl into drawer & 78.0 & \textbf{92.0} & +14.0 \\
Mug into microwave & 82.0 & \textbf{84.0} & +2.0 \\
Two moka pots onto stove & 52.0 & \textbf{60.0} & +8.0 \\
Soup and cream cheese into basket & 86.0 & 86.0 & +0.0 \\
Soup and tomato sauce into basket & \textbf{94.0} & 86.0 & -8.0 \\
Cream cheese and butter into basket & 86.0 & \textbf{88.0} & +2.0 \\
Two mugs onto their plates & 68.0 & 68.0 & +0.0 \\
Mug and pudding arrangement & 58.0 & \textbf{66.0} & +8.0 \\
Book into rear caddy compartment & 96.0 & 96.0 & +0.0 \\
\midrule
Mean & 78.2 & \textbf{81.6} & +3.4 \\
\bottomrule
\end{tabular}
\end{table*}

\subsection{Success-rate aggregation}
For a fixed evaluation, let $y_{ti}$ denote binary success
on trial $i$ of task $t$, and let $n_t$ be the number of
prescribed trials. The suite success rate is
\begin{equation}
 S=\frac{100}{T}\sum_{t=1}^{T}
       \frac{1}{n_t}\sum_{i=1}^{n_t}y_{ti}.
 \label{supp:eq:task_success}
\end{equation}
All prescribed trials contribute to their task's score.
The benchmarks use the same number of trials per task,
so this task average also equals the success fraction
over all trials.

\subsection{Reuse and camera restoration}
Bottom-up reuse combines independently trained left- and right-wrist adapters when both wrist views are missing. 
Top-down reuse activates one adapter from a model trained with both wrist views missing while retaining the other wrist image. Neither requires further training. 
All RoboTwin reuse experiments use the same frozen full-view policy, $120\times120$ source crops, and fixed tool-frame convention. 
Bottom-up reuse preserves the weights of each independently trained adapter. 
For $\pi_{0.5}$, top-down reuse activates 13,746,048 adapter parameters from a model trained with 27,492,096 adapter parameters. 
Completed features are processed together by the frozen policy. 
When a wrist image becomes available, its original visual pathway is used and its adapter is bypassed. 
With identical inputs and sampling conditions, this restores the original policy computation.

\subsection{Mid-episode camera loss}
The missing set can vary over time. In the illustrated
examples, $\mathcal M_t$ is empty before $t_{\mathrm{loss}}$
and includes the failed wrist afterward. Selected branches
share the full-view prefix and replan at the specified cutoff.
These examples illustrate behavior rather than estimating
a population success rate from selected trajectories.

\section{Runtime and Training-Cost Measurements}
\label{supp:cost}
\subsection{Action-chunk latency}
We measure one observation-to-action-chunk request with batch
one on one RTX PRO 6000 Blackwell Max-Q GPU.
After 20 warm-up calls, we report the median of 100 synchronized
calls cycling through three saved observations.
Timing includes CPU preprocessing, crop and geometry, online
encoding, completion, native sampling, and host action decoding.
It excludes loading, compilation, file decoding, networking,
and simulation. This is chunk latency, not latency per action.
The baseline uses the same recipient with wrist input absent
and completion disabled. Native horizons and samplers are retained.

\subsection{Synchronized optimizer-update cost}
We measure training cost on LIBERO with $\pi_{0.5}$ using four RTX PRO 6000 Blackwell Max-Q GPUs and fully sharded data parallelism. The global batch size is 256, with 64 examples per GPU and no gradient accumulation. After five warm-up updates, we average the duration of 30 synchronized optimizer updates while cycling through three prepared batches. The measurement includes online augmentation, visual encoding, adapter computation, the teacher when enabled, backpropagation, AdamW, and EMA updates. It excludes CPU decoding, crop preparation, tokenization, initialization, compilation, and checkpoint writing.

We report the maximum memory allocated by JAX on any GPU during initialization, warm-up, and measurement. This excludes unused memory reserved by the runtime. For FT, trainable weights, optimizer states, and EMA weights are stored in FP32. \method{} uses a BF16 frozen policy with FP32 adapter weights, optimizer states, and EMA weights. The comparison therefore reflects the training precision and parameter settings used by each method.

\begin{table}[t]
\centering
\caption{\textbf{Task-level mount sensitivity.} Success rates are computed over 50 episodes with matched initial states for each task and condition. All ten tasks and seven calibration conditions are included. Task names are shortened for readability.}
\label{supp:sensitivity_tasks}
\footnotesize
\setlength{\tabcolsep}{4pt}
\resizebox{\columnwidth}{!}{
\begin{tabular}{lrrrrrrr}
\toprule
\multirow{2}{*}{Task} & \multirow{2}{*}{Nominal} & \multicolumn{3}{c}{Translation (mm)} & \multicolumn{3}{c}{Rotation (degrees)} \\
\cmidrule(lr){3-5}\cmidrule(lr){6-8}
 & & 5 & 15 & 30 & 1 & 5 & 15 \\
\midrule
Stove and moka pot & 90.0 & 88.0 & 94.0 & 66.0 & 94.0 & 86.0 & 82.0 \\
Bowl into drawer & 92.0 & 90.0 & 86.0 & 28.0 & 98.0 & 98.0 & 90.0 \\
Mug into microwave & 84.0 & 82.0 & 88.0 & 80.0 & 76.0 & 84.0 & 74.0 \\
Two moka pots onto stove & 60.0 & 62.0 & 58.0 & 36.0 & 56.0 & 40.0 & 8.0 \\
Soup and cream cheese into basket & 86.0 & 92.0 & 76.0 & 16.0 & 90.0 & 90.0 & 70.0 \\
Soup and tomato sauce into basket & 86.0 & 92.0 & 90.0 & 26.0 & 92.0 & 88.0 & 56.0 \\
Cream cheese and butter into basket & 88.0 & 92.0 & 88.0 & 36.0 & 94.0 & 84.0 & 70.0 \\
Two mugs onto their plates & 68.0 & 62.0 & 54.0 & 46.0 & 70.0 & 70.0 & 50.0 \\
Mug and pudding arrangement & 66.0 & 62.0 & 54.0 & 38.0 & 62.0 & 58.0 & 44.0 \\
Book into rear caddy compartment & 96.0 & 94.0 & 96.0 & 92.0 & 94.0 & 98.0 & 86.0 \\
\midrule
Mean & 81.6 & 81.6 & 78.4 & 46.4 & 82.6 & 79.6 & 63.0 \\
\bottomrule
\end{tabular}
}
\end{table}
\begin{figure*}
\centering
\includegraphics[width=0.9\linewidth]{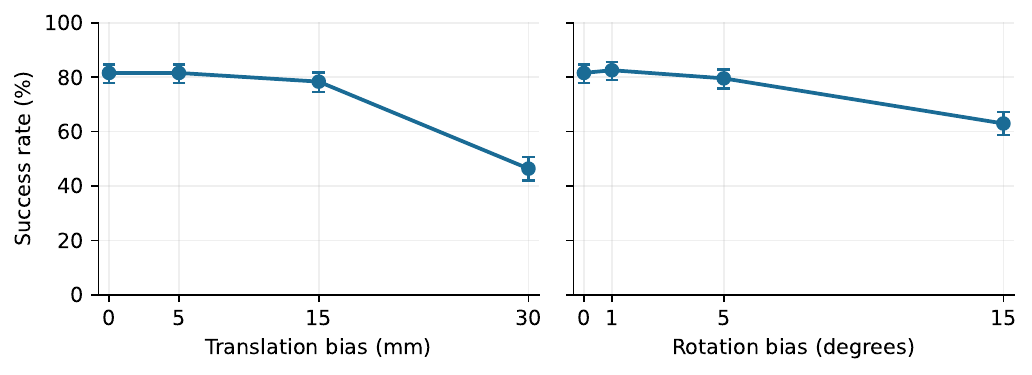}
\caption{\textbf{Sensitivity to persistent wrist-mount bias.}
The panels share the same nominal run. Error bars show
pointwise 95\% Wilson intervals for the 500 outcomes in
each condition.
Lines connect the tested magnitudes as a visual guide.}
\label{supp:sensitivity_curve}
\end{figure*}

\section{Sensitivity to Mount Calibration Error}
\label{supp:sensitivity}
\subsection{Fixed wrist-mount biases}
We evaluate closed-loop sensitivity to fixed translation and rotation biases in the wrist-mount transform $\mathbf T_{H\leftarrow W}$ on LIBERO-Long with GR00T N1.7. We use one checkpoint trained for 10,000 updates with nominal calibration. 
The seven conditions comprise nominal calibration, translation biases of 5, 15, and 30\,mm, and rotation biases of $1^\circ$, $5^\circ$, and $15^\circ$. 
All perturbations use the fixed tool-frame direction $a=(1,1,1)^\top/\sqrt{3}$. Each condition evaluates the same ten tasks with 50 episodes per task and matched initial states. 
Source-camera calibration, intrinsics, preprocessing, and action sampling remain fixed. These experiments measure how errors in the target-ray geometry affect policy execution. 
Source crops and grid projections are computed from the current observed state, so subsequent states and images may differ across conditions.

Let $R$ and $t$ denote the rotation and translation of the nominal wrist-mount transform $\mathbf T_{H\leftarrow W}$. We define the translation and rotation perturbations as
\begin{equation}
 \begin{aligned}
 \mathbf T^{\mathrm{trans}}_{H\leftarrow W}
 &=\begin{bmatrix}R&t+\delta a\\0&1\end{bmatrix},\\
 \mathbf T^{\mathrm{rot}}_{H\leftarrow W}
 &=\begin{bmatrix}\exp(\alpha[a]_\times)R&t\\0&1\end{bmatrix}.
 \end{aligned}
 \label{supp:eq:mount_bias}
\end{equation}
Here $\delta$ is the translation magnitude in meters,
$\alpha=\pi\phi/180$ for a
reported angle $\phi$ in degrees, and
$[a]_\times v=a\times v$. 
Translation and rotation biases are evaluated separately. 
The rotational perturbation leaves the translation vector $t$ unchanged.
The bias is constant over an episode, and all 500
prescribed cases contribute to each result.

\begin{table}[t]
\centering
\caption{\textbf{Mount-calibration sensitivity on LIBERO-Long.} All conditions use one fixed checkpoint and 500 episodes with matched initial states. $\Delta$ denotes the change in success rate relative to nominal calibration.}
\label{supp:sensitivity_results}
\small
\setlength{\tabcolsep}{4pt}
\begin{tabular}{lccc}
\toprule
Mount bias & Success / 500 & SR (\%) & $\Delta$ (pp) \\
\midrule
Nominal & 408 & 81.6 & +0.0 \\
Translation, 5\,mm & 408 & 81.6 & +0.0 \\
Translation, 15\,mm & 392 & 78.4 & -3.2 \\
Translation, 30\,mm & 232 & 46.4 & -35.2 \\
Rotation, $1^\circ$ & 413 & 82.6 & +1.0 \\
Rotation, $5^\circ$ & 398 & 79.6 & -2.0 \\
Rotation, $15^\circ$ & 315 & 63.0 & -18.6 \\
\bottomrule
\end{tabular}
\end{table}

\subsection{Success rates under calibration bias}
\Cref{supp:sensitivity_curve} shows the closed-loop success
rates under wrist-mount calibration errors. For the tested
translation biases up to 15\,mm and rotation biases up to
$5^\circ$, aggregate success remained within 3.2 percentage
points of the nominal rate of 81.6\%. At 30\,mm translation
and $15^\circ$ rotation, success dropped to 46.4\% and
63.0\%, respectively, with declines across all ten tasks
(\cref{supp:sensitivity_tasks}). This stress test quantifies the drop in closed-loop success when large calibration offsets are deliberately introduced into the wrist-mount transform.

\clearpage
\onecolumn
\section{Additional Qualitative Examples}
\label{supp:qualitative}
\subsection{Actual policy rollouts in the tool frame}
In the LIBERO book-placement rollout (\cref{supp:rollout_one}), the
tool-centered crop and ray attention update at policy queries, while the
external image follows each control step. At step 184, the panels show
the crop and attention from the latest query at step 176.

\begin{figure*}[t]
\centering
\includegraphics[width=\textwidth,height=0.90\textheight,keepaspectratio]{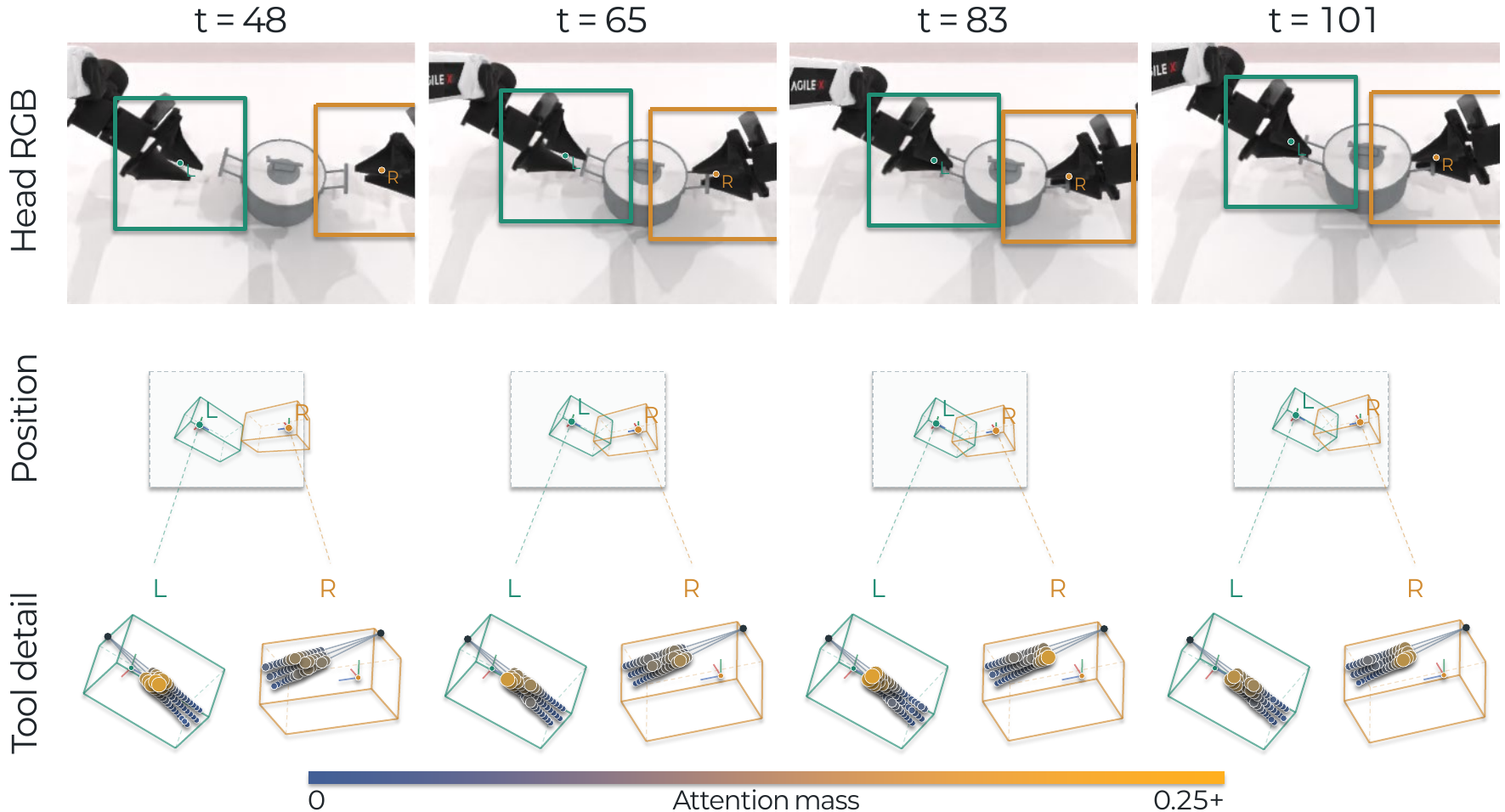}
\caption{
\textbf{Bimanual tool-relative crops and ray attention.} 
A RoboTwin pot-lifting sequence with both wrist cameras missing. Columns show control steps 48, 65, 83, and 101. Teal and orange identify the left and right arms, respectively. 
The top row shows the head-camera image and tool-centered crops. The middle row shows the projected tool-frame boxes, and the bottom row shows their local geometry and ray candidates. Candidate colors follow the attention scale below the panels.
}
\label{supp:rollout_embodiments}
\end{figure*}

\begin{figure*}[p]
\centering
\includegraphics[width=\textwidth,height=.255\textheight,keepaspectratio]{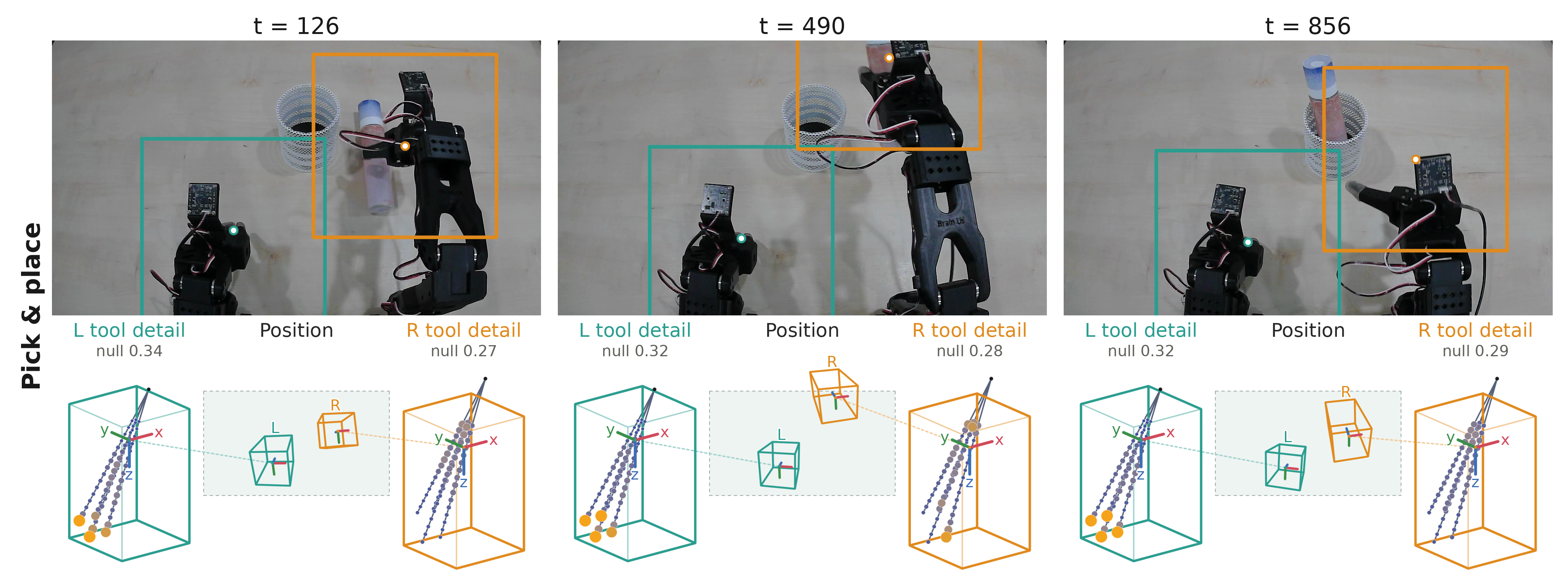}\par
\smallskip
\includegraphics[width=\textwidth,height=.255\textheight,keepaspectratio]{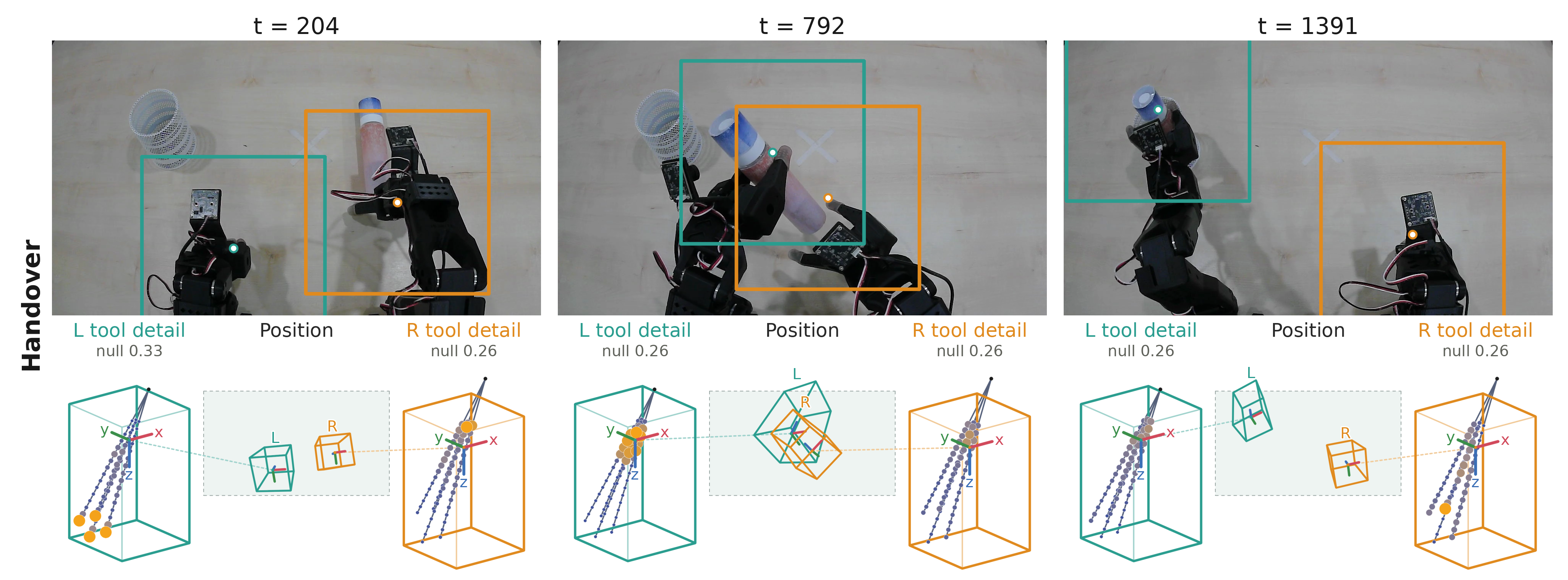}\par
\smallskip
\includegraphics[width=\textwidth,height=.255\textheight,keepaspectratio]{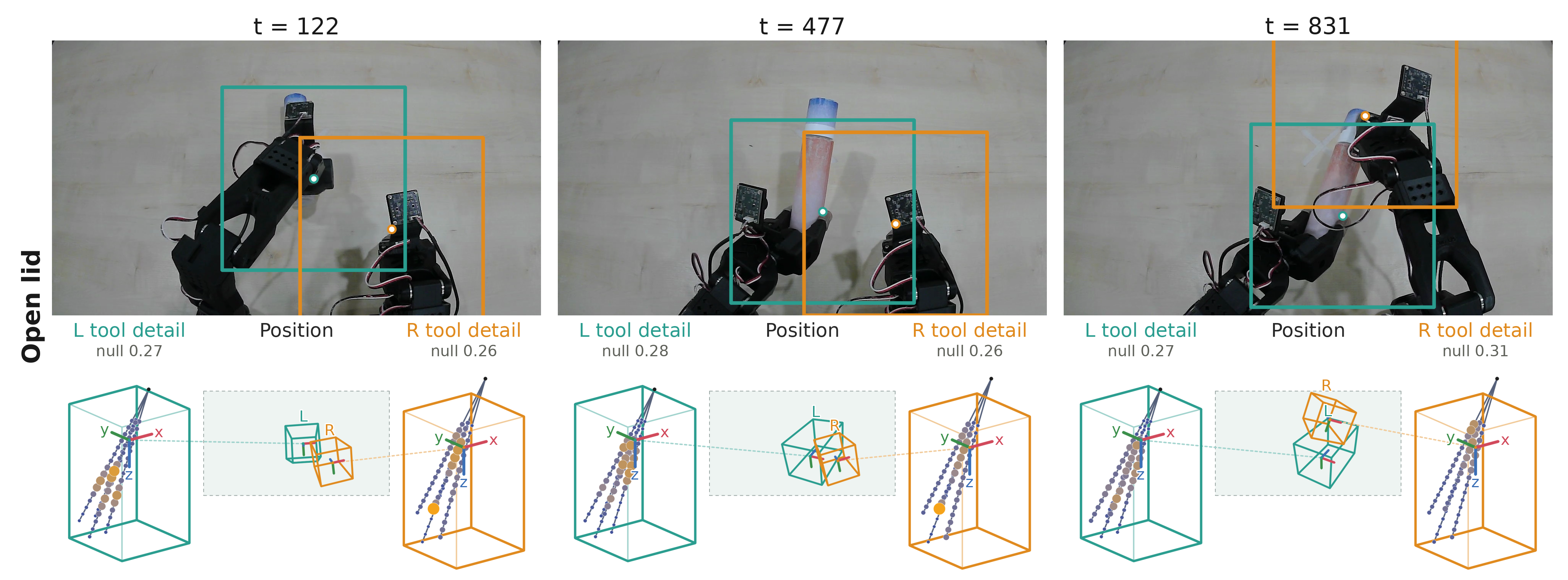}\par
\smallskip
\includegraphics[width=\textwidth]{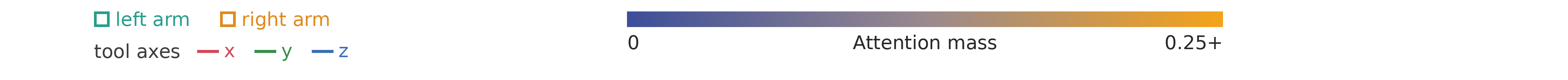}
\caption{\textbf{Real-robot bimanual manipulation with ray attention.}
From top to bottom, the rows show successful SO-101 rollouts for pick-and-place,
handover, and lid opening with both wrist cameras missing. The columns
show policy queries at 13\%, 50\%, and 87\% of each episode. The frame index
$t$ counts 30\,Hz head-camera frames from the first query.
In the head-camera image, squares outline the $480\times480$-pixel source crops
and dots mark the projected tool center points (TCPs). Teal denotes the left
arm and orange the right. \emph{Position} shows each $12\times12\times20$\,cm
tool-frame box projected through the calibrated lens model. The dashed rectangle
marks the image boundary. \emph{Tool detail} shows the same box in a fixed
upright view of the tool frame, with the $x$, $y$, and $z$ axes and a black dot
at the wrist-camera center. Each point represents a candidate depth along a
ray (16 samples per ray). For the central $2\times2$ query patch, color shows
absolute attention weights averaged across four heads in FP32. Mean null mass
is averaged over all 64 queries, including those with invalid rays.
For visualization, we recompute attention after each rollout by running the
deployed reader on the recorded head-camera frame and logged joint state at
each policy query. All three rows share the same legend.}
\label{supp:manipulation_sequences}
\end{figure*}

For RoboTwin, we record the first two evaluation cases for each of three tasks involving bottle lifting, pot lifting, and block handover. The gallery presents all six recordings.
\Cref{supp:rollout_embodiments,supp:manipulation_sequences} show how the tool-centered crops follow the arms when both wrist cameras are missing. 
The RoboTwin example in \cref{supp:rollout_embodiments} shows a pot-lifting sequence with the corresponding tool-frame geometry and ray attention. 
For the SO-101 examples in \cref{supp:manipulation_sequences}, we visualize attention at three policy queries during pick-and-place, handover, and lid opening. 
We recompute attention after each rollout by applying the deployed reader to the recorded head-camera image and joint state.

\begin{center}
\centering
\includegraphics[width=\textwidth]{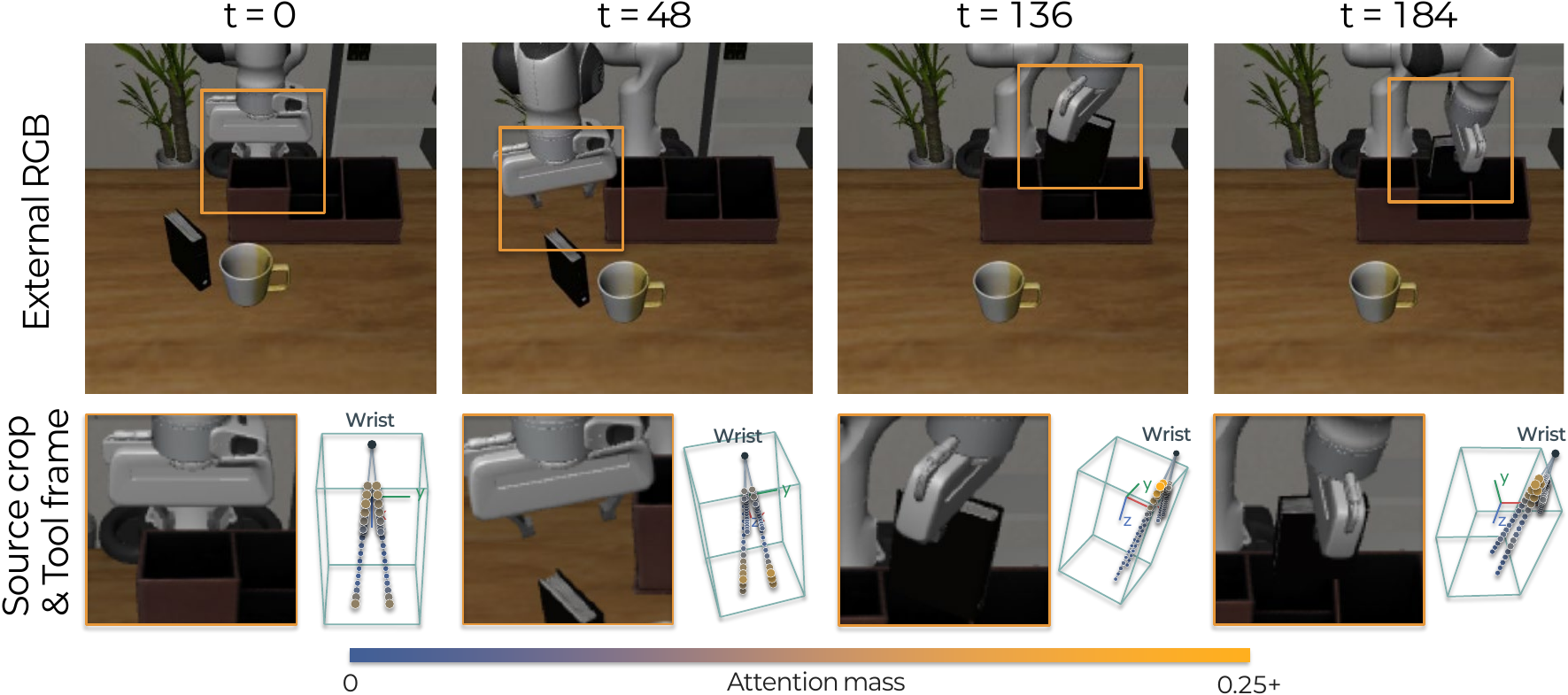}
\captionof{figure}{\textbf{Tool-frame evidence during a policy rollout.} 
The sequence shows a LIBERO-Long book-placement rollout with the wrist camera missing. Panels are labeled by control step. At step 184, the crop and attention correspond to the latest policy query at step 176. 
Colors indicate absolute attention weights for the central $2$$\times$$2$ query patch. Points represent candidate locations along the query rays.}
\label{supp:rollout_one}
\end{center}
\twocolumn

\begin{figure*}[t]
\centering
\includegraphics[width=\textwidth,height=0.90\textheight,keepaspectratio]{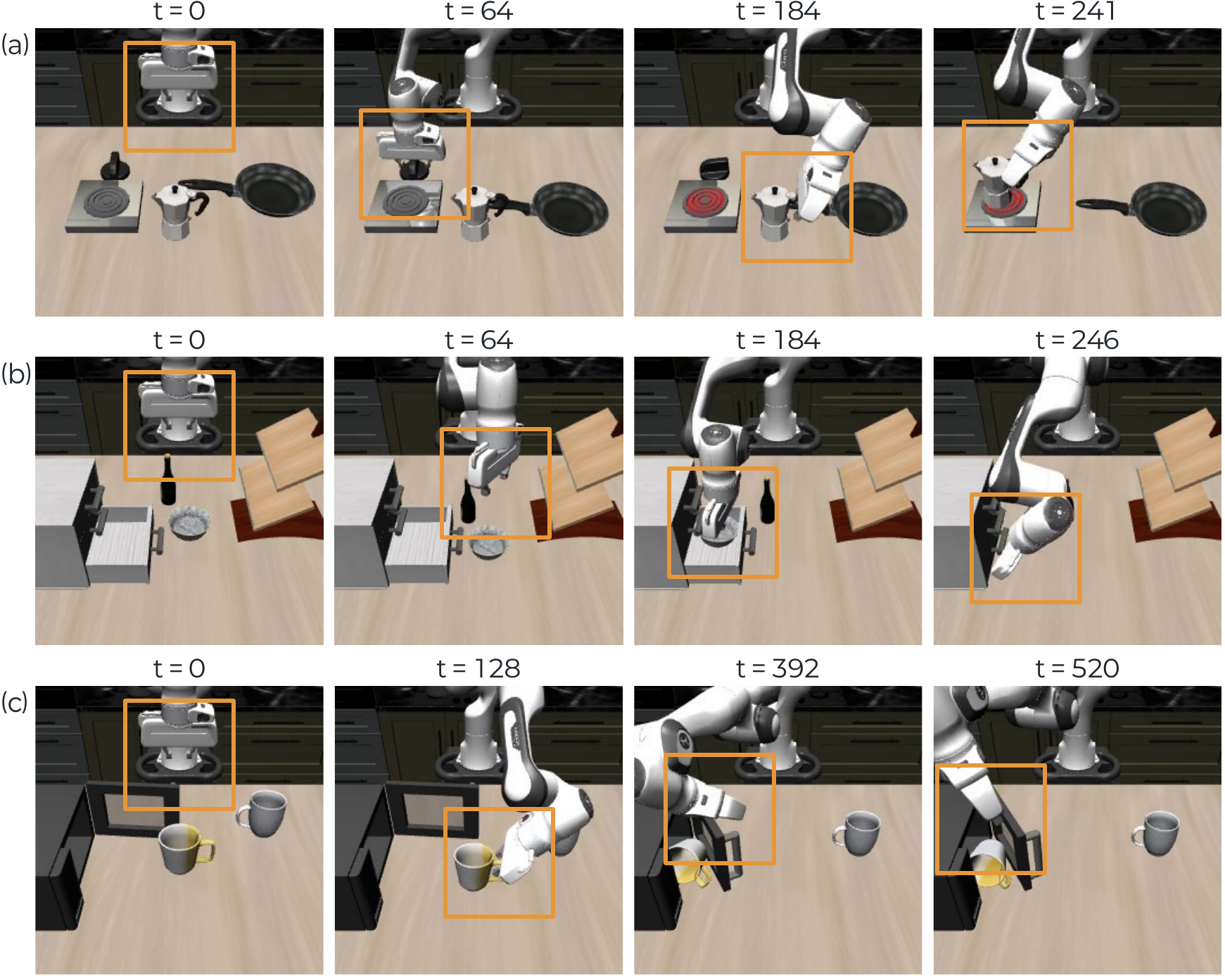}
\caption{
\textbf{Additional local interactions.} 
The rows show recorded LIBERO-Long rollouts with nominal calibration and the wrist camera missing. Row (a) shows successful stove activation and moka-pot placement. Row (b) shows successful bowl placement followed by drawer closure. Row (c) shows a failed mug-placement and microwave-closure episode. Each row follows one episode, and the labels indicate control steps. Orange rectangles mark the source-crop regions in the external image.
}
\label{supp:rollout_more}
\end{figure*}

\begin{figure*}[t]
\centering
\includegraphics[width=\textwidth,height=0.90\textheight,keepaspectratio]{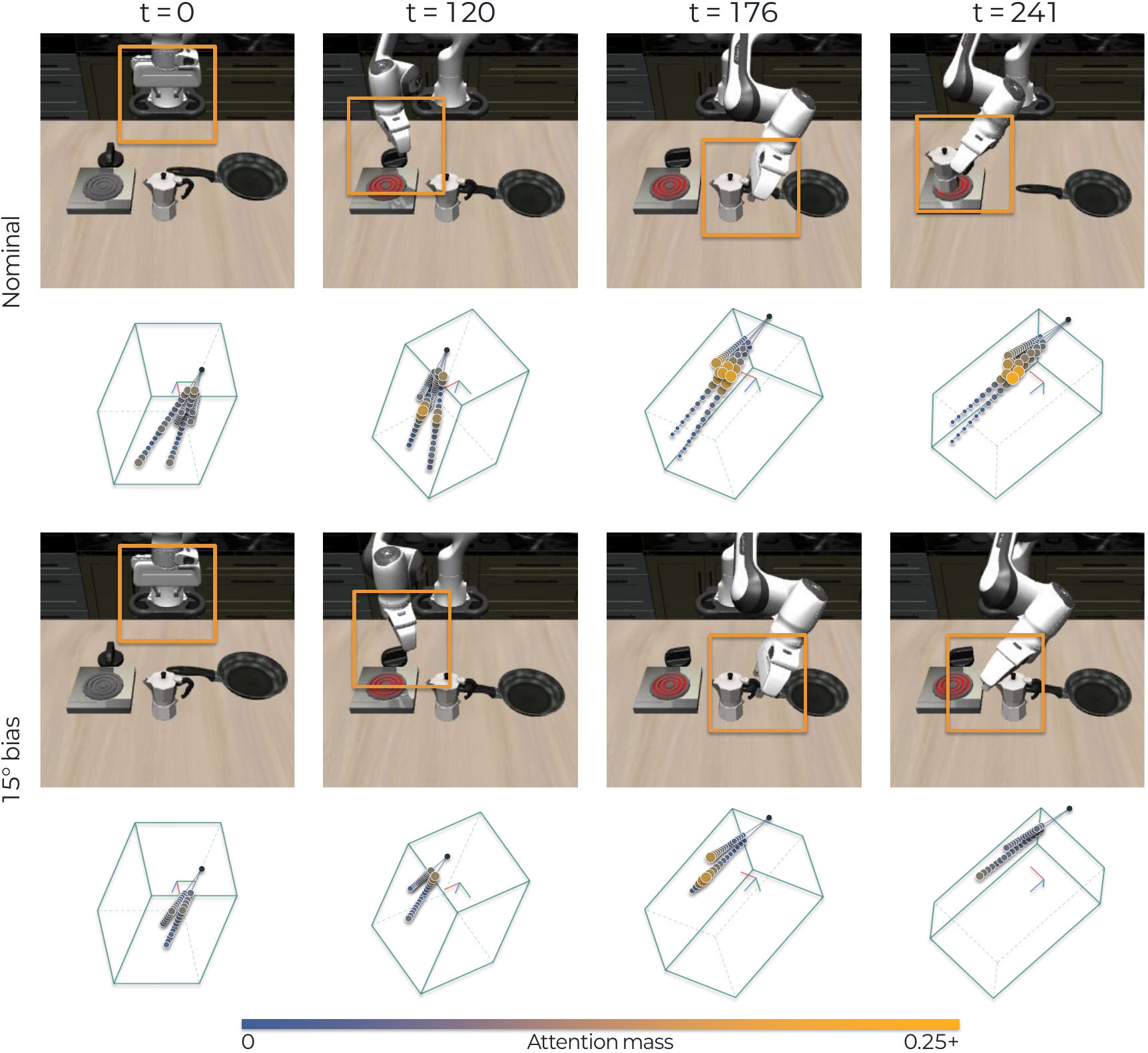}
\caption{\textbf{Calibration stress and failure examples.} The stove and moka-pot rollouts use nominal calibration and a persistent $15^\circ$ wrist-mount rotation bias. They start from matched states and images but may subsequently diverge. The nominal rollout succeeds, while the biased rollout fails. Columns show common control steps up to the end of the shorter trajectory. The final displayed frame may precede termination of the longer trajectory. Colors indicate absolute attention weights averaged across four heads for the central $2\times2$ query patch, using the same scale for both rollouts.}
\label{supp:rollout_failure}
\end{figure*}

\clearpage
\clearpage
\onecolumn
\subsection{Attention colors and null evidence}
For the LIBERO and SO-101 visualizations, we compute the mean null probability 
over all $N=64$ target queries, including geometrically invalid queries. 
Let $\mathcal U_{\rm ray}$ denote the set of valid queries. The mean null probability is
\begin{equation}
 \bar a_{\varnothing}
 =1-\frac{|\mathcal U_{\rm ray}|}{N}
  +\frac1N\sum_{u\in\mathcal U_{\rm ray}}a_{u,\varnothing}.
 \label{supp:eq:null_mass}
\end{equation}
Here $a_{u,\varnothing}$ is the unscaled four-head mean null
probability. Invalid queries contribute unit null mass.

The LIBERO visualizations use an absolute attention scale shared across tasks and frames, with colors saturating at a probability of 0.25. 
In relative displays, candidate probabilities are normalized by the largest non-null probability on each ray. 
A displayed value of one therefore indicates the largest candidate weight on that ray. Each figure caption specifies the normalization used. 
These weights describe attention over candidate locations and do not represent measured depth. 
Reference wrist images, object poses, and additional simulator views are used only for visualization.

\subsection{Video and frame organization}
\begin{figure*}[p]
\centering
\vspace*{7mm}
\includegraphics[width=\textwidth,height=0.90\textheight,keepaspectratio]{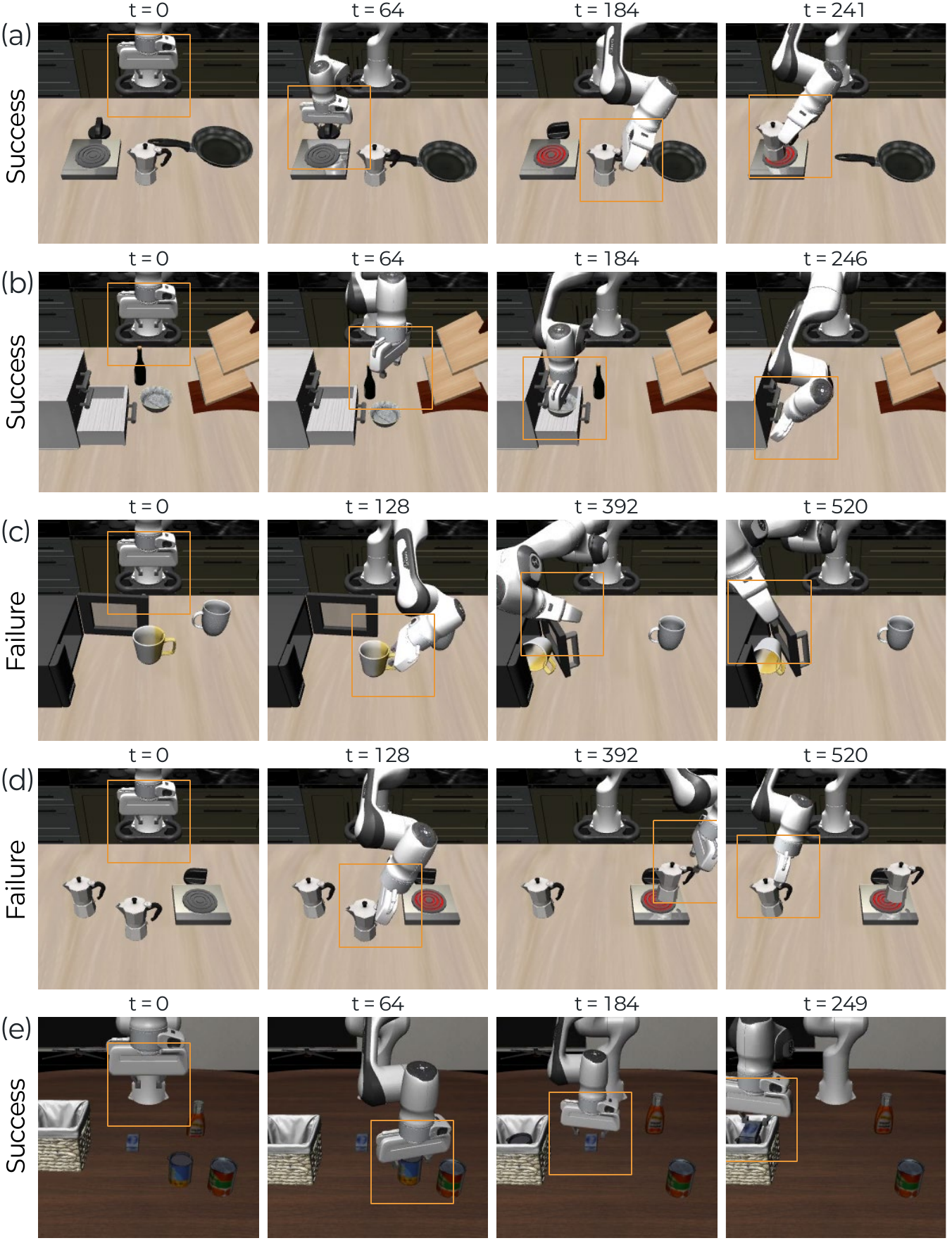}
\caption{\textbf{LIBERO-Long rollouts with nominal calibration (1/2).} Each row shows one recorded episode with the wrist camera missing. Orange-bordered images show the source crops. The labels indicate control steps.}
\label{supp:gallery_nominal_a}
\end{figure*}

\begin{figure*}[p]
\centering
\vspace*{7mm}
\includegraphics[width=\textwidth,height=0.90\textheight,keepaspectratio]{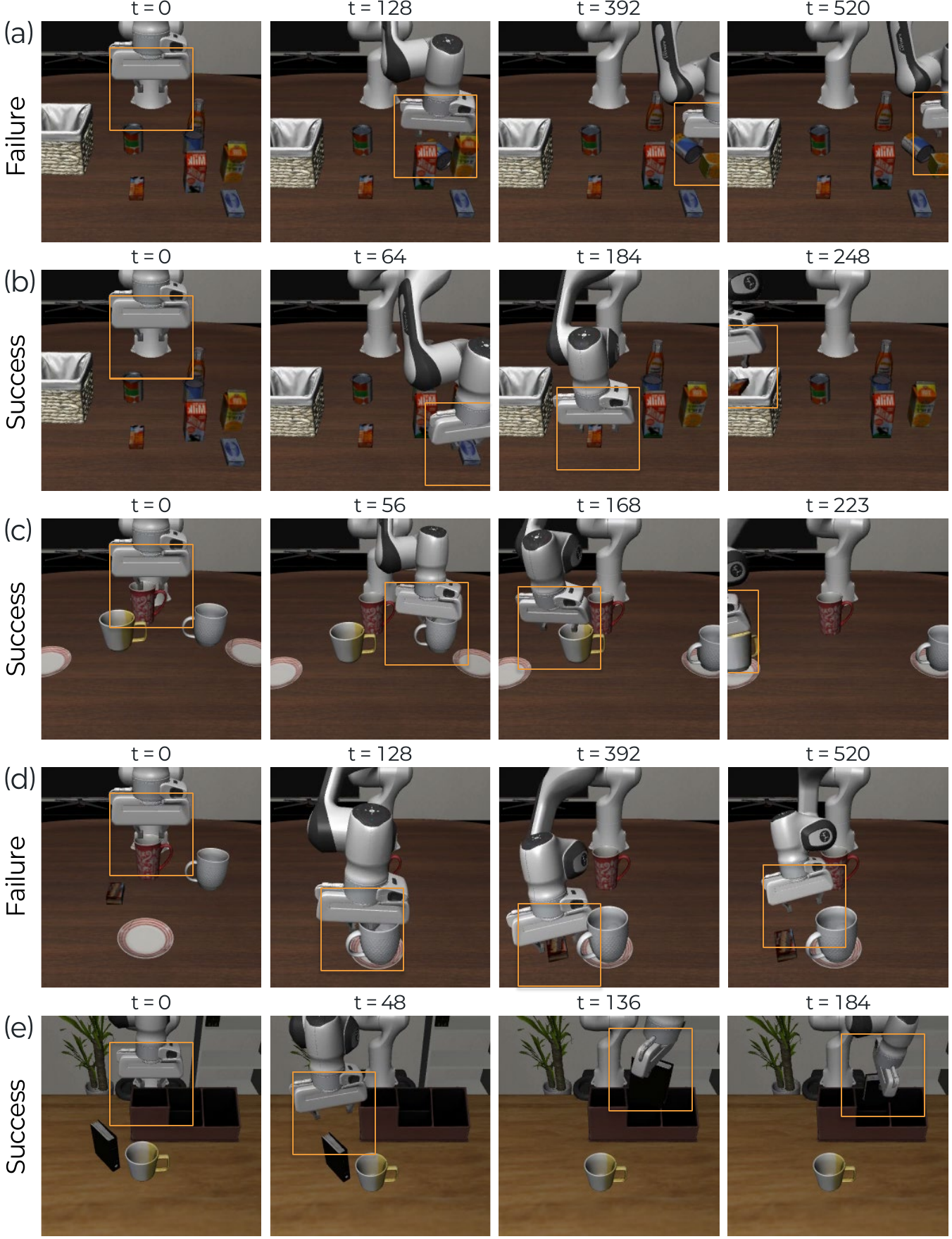}
\caption{\textbf{LIBERO-Long rollouts with nominal calibration (2/2).} Each row shows one recorded episode with the wrist camera missing. Orange-bordered images show the source crops. The labels indicate control steps.}
\label{supp:gallery_nominal_b}
\end{figure*}

\begin{figure*}[p]
\centering
\vspace*{7mm}
\includegraphics[width=\textwidth,height=0.90\textheight,keepaspectratio]{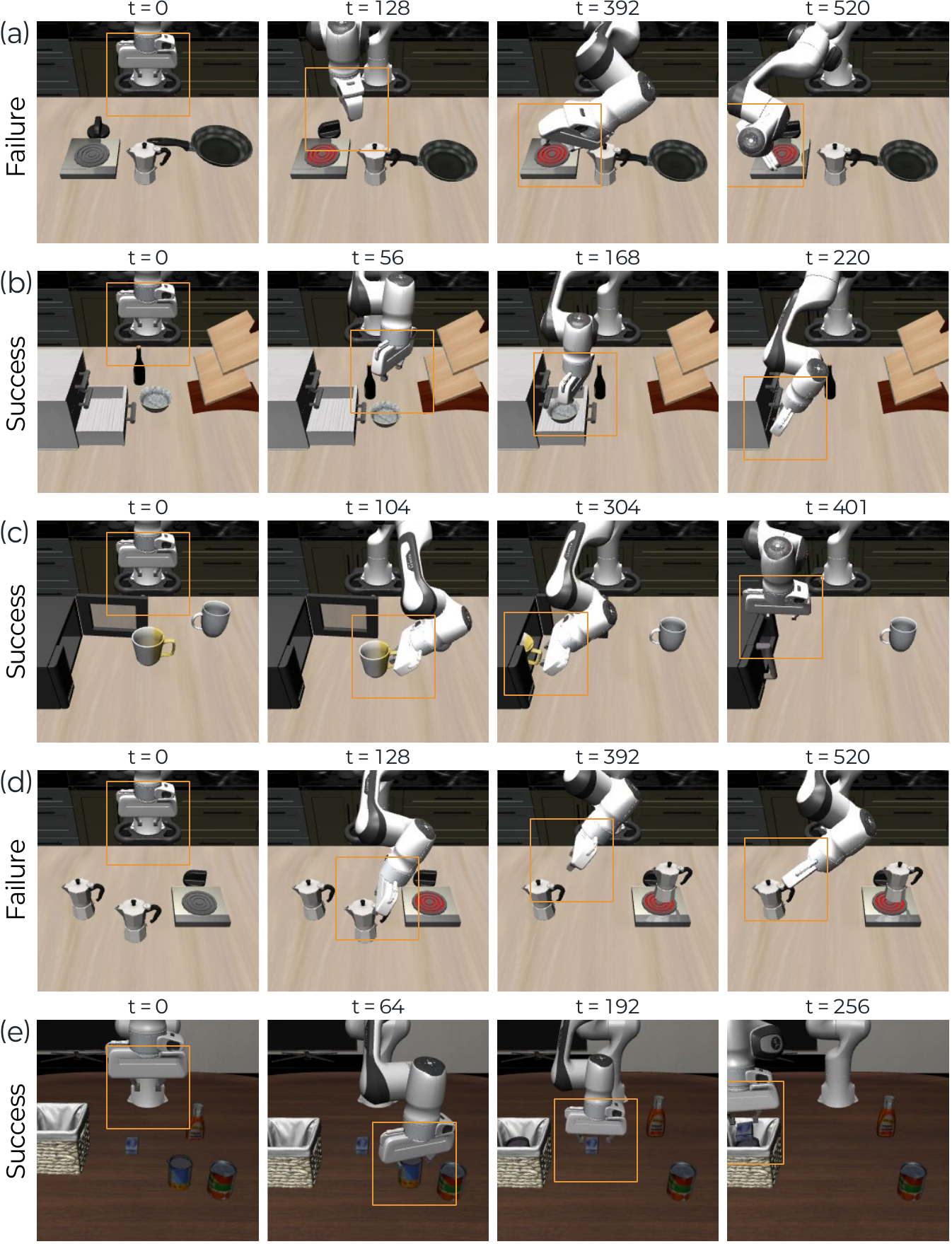}
\caption{\textbf{LIBERO-Long rollouts with a persistent $15^\circ$ wrist-mount rotation bias (1/2).} Each row shows a recorded episode under biased calibration for a task also shown in the nominal gallery. The labels indicate control steps along the corresponding trajectory.}
\label{supp:gallery_bias_a}
\end{figure*}

\begin{figure*}[p]
\centering
\vspace*{7mm}
\includegraphics[width=\textwidth,height=0.90\textheight,keepaspectratio]{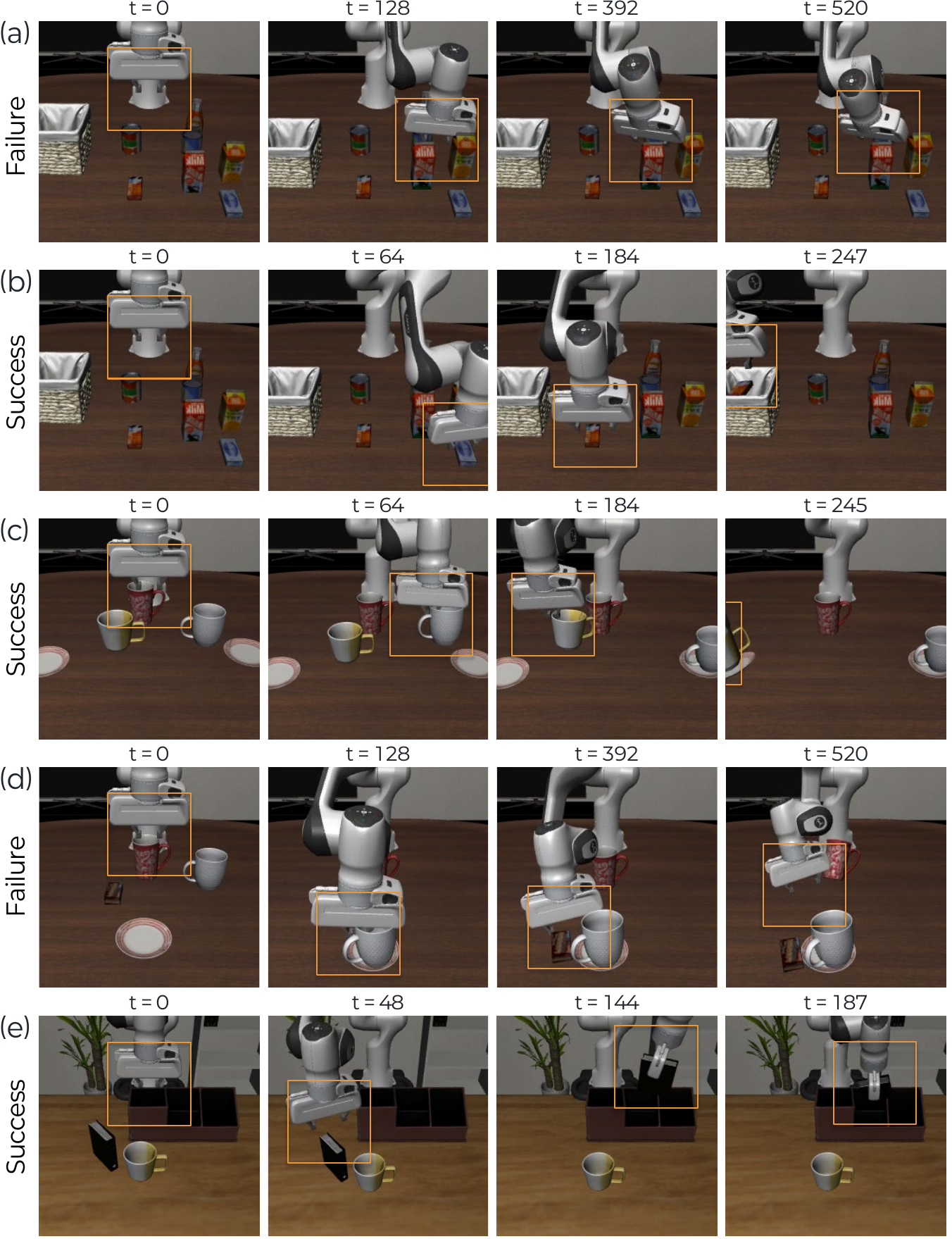}
\caption{\textbf{LIBERO-Long rollouts with a persistent $15^\circ$ wrist-mount rotation bias (2/2).} Each row shows a recorded episode under biased calibration for a task also shown in the nominal gallery. The labels indicate control steps along the corresponding trajectory.}
\label{supp:gallery_bias_b}
\end{figure*}

\begin{figure*}[p]
\centering
\vspace*{7mm}
\includegraphics[width=\textwidth,height=0.90\textheight,keepaspectratio]{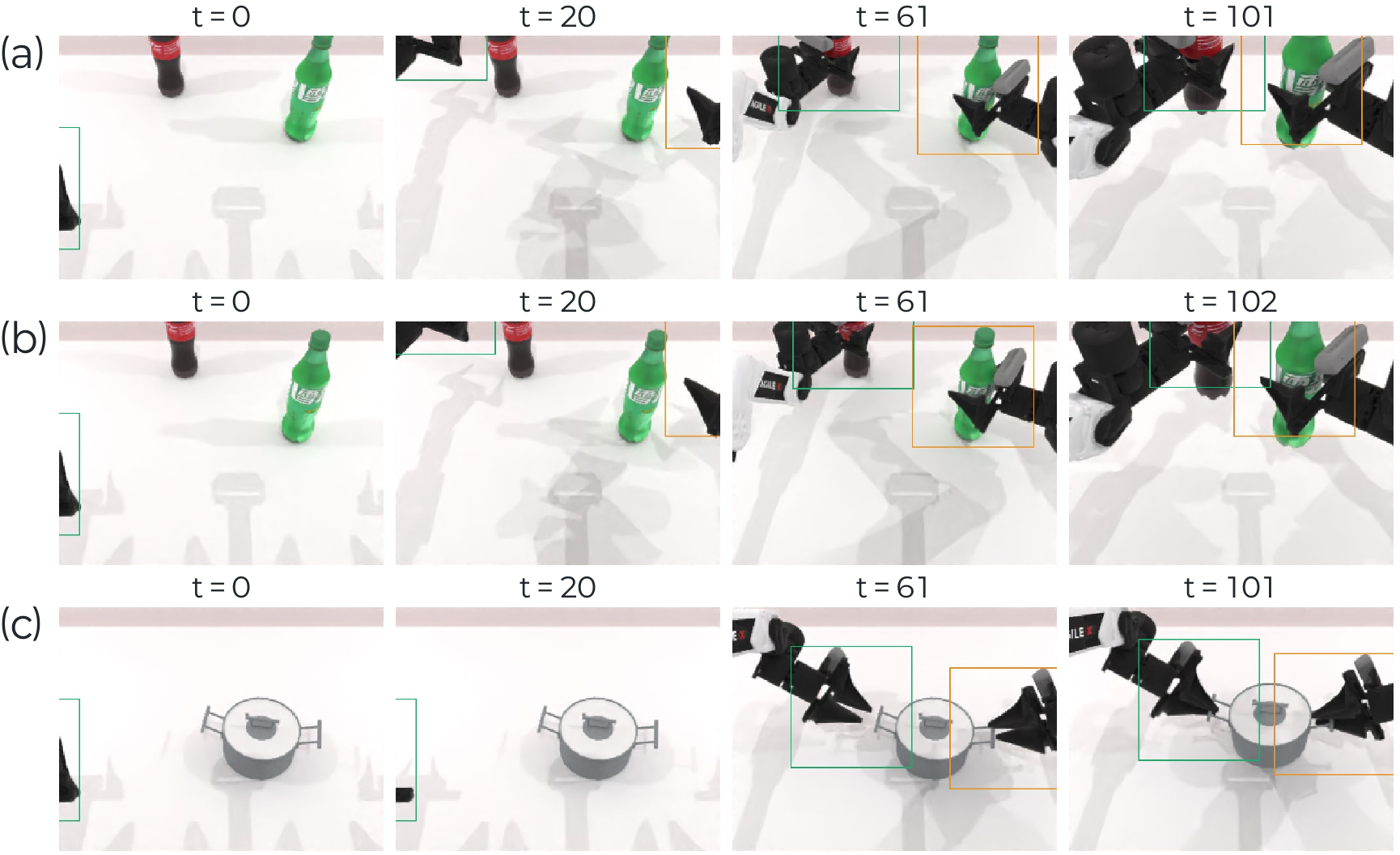}
\caption{\textbf{Recorded RoboTwin bimanual rollouts with both wrist cameras missing.} Teal and orange rectangles mark the left and right source-crop regions in the head-camera image. Rows (a) and (b) show successful bottle-lifting episodes, and row (c) shows a successful pot-lifting episode. Columns follow each episode at the labeled control steps.}
\label{supp:gallery_bimanual_a}
\end{figure*}

\begin{figure*}[p]
\centering
\vspace*{7mm}
\includegraphics[width=\textwidth,height=0.84\textheight,keepaspectratio]{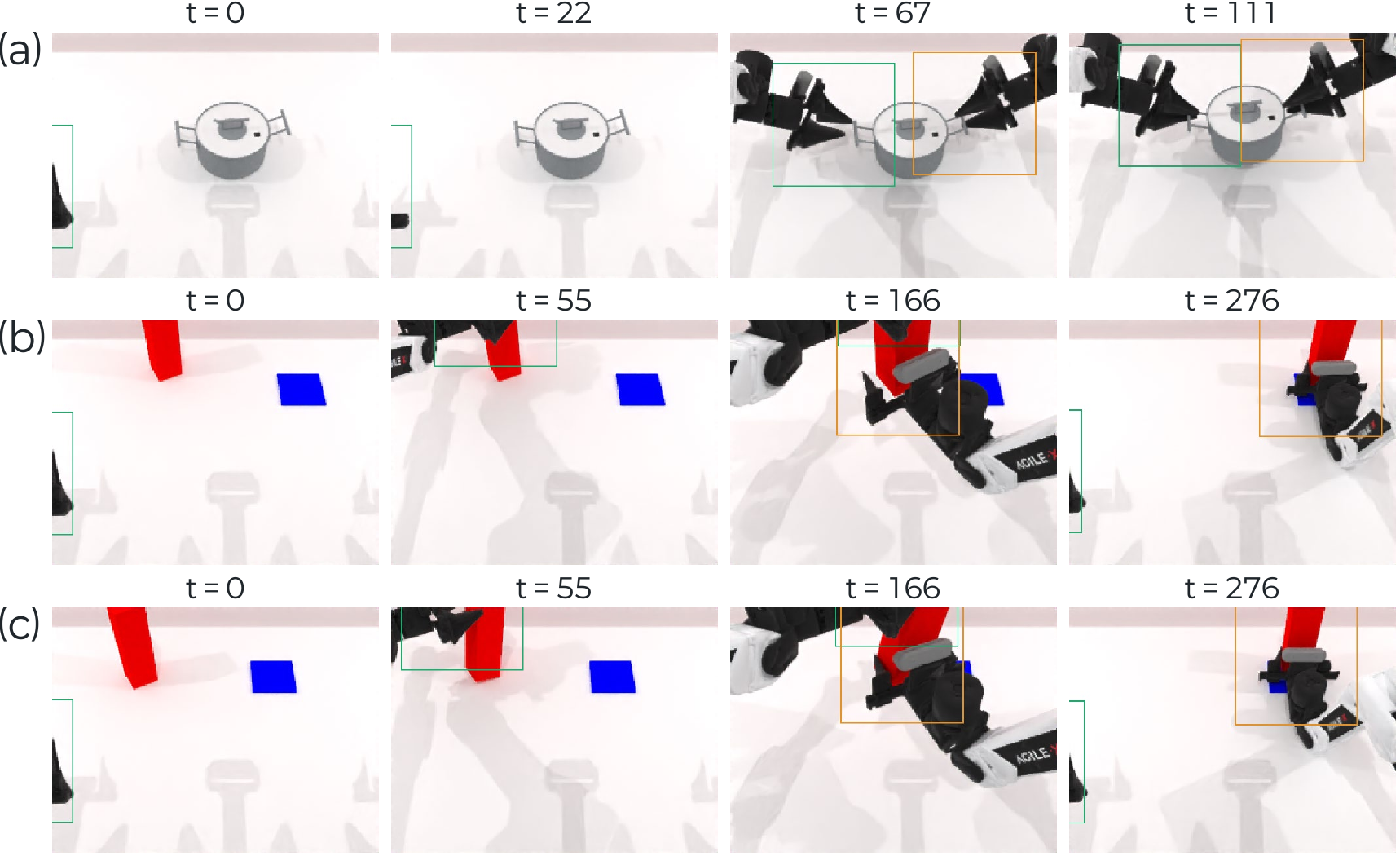}
\caption{\textbf{Recorded RoboTwin bimanual rollouts with both wrist cameras missing.} Teal and orange rectangles mark the left and right source-crop regions in the head-camera image. Row (a) shows a successful pot-lifting episode. Rows (b) and (c) show successful block-handover episodes. Columns follow each episode at the labeled control steps.}
\label{supp:gallery_bimanual_b}
\end{figure*}

\Crefrange{supp:gallery_nominal_a}{supp:gallery_bimanual_b} present 26 simulation episodes, comprising ten LIBERO task pairs under nominal calibration and a $15^\circ$ wrist-mount rotation bias, together with six RoboTwin rollouts. 
Both successful and failed episodes are included. LIBERO panels are labeled by control step. Each row follows an individual rollout at the labeled control steps. Corresponding nominal and biased rollouts may progress at different rates.

\clearpage

\subsection{Token-wise ray readout and null allocation}
\label{supp:token_null}
\Cref{supp:token_null_readout} shows ray readouts at several target-token locations within one LIBERO mug observation. 
All panels use the same source image and tool pose, allowing direct comparison of attention across query locations. 
Letters on the reference wrist image identify the target queries. 
Projected markers show the corresponding candidate sampling locations in the source crop.

The object-adjacent queries E, G, and H assign only 0.8\%,
0.6\%, and 1.7\% probability to null, respectively. The valid
peripheral queries B and C allocate 32.8\% and 30.4\% to null,
with candidate weights distributed more diffusely along their
rays. These panels illustrate concentrated candidate selection
near the interaction and increased null allocation at the
displayed peripheral positions. The values are individual
query probabilities, rather than the all-query average in
\cref{supp:eq:null_mass}.

For valid queries, the learned null token competes with the
16 geometric candidates. 
The ray for query A does not intersect the volume. 
The validity gate (\cref{supp:interfaces}) therefore assigns unit null probability and disables the geometric update at this position.

\begin{center}
\includegraphics[width=\textwidth,height=0.90\textheight,keepaspectratio]{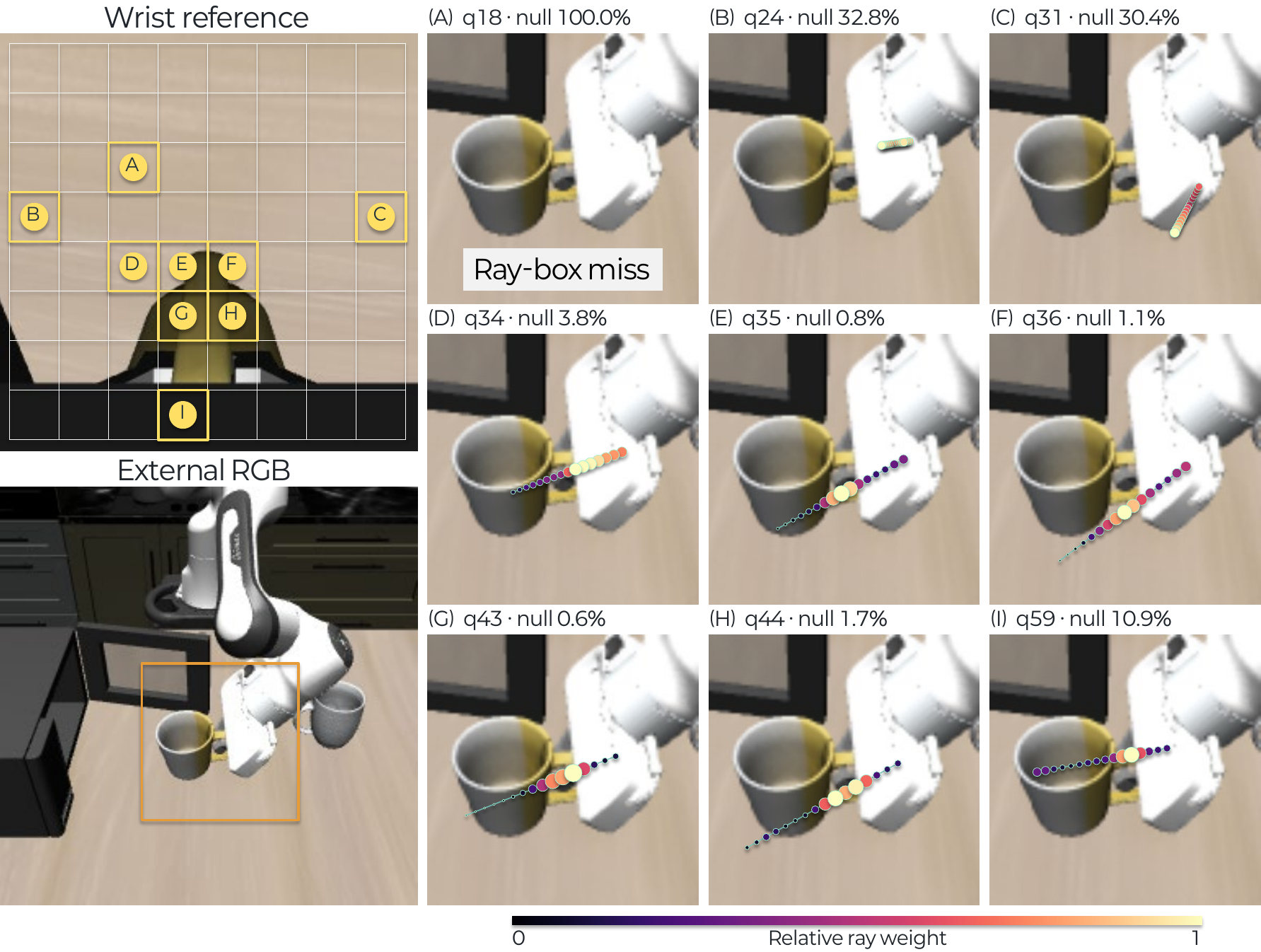}
\captionof{figure}{\textbf{Token-wise ray readout within a single observation.} The reference wrist image marks nine target locations from A through I, with corresponding ray readouts shown in the labeled panels. All panels use the same mug observation and checkpoint. Marker colors indicate candidate weights normalized by the largest non-null weight on each ray. Marker areas reflect the original absolute probabilities. Gray bars and percentages indicate the null probability for each query. For visualization, we recompute attention in FP32 from the observation at step 128 of a rollout generated by \method{}.}
\label{supp:token_null_readout}
\end{center}

\clearpage

\clearpage
\clearpage
\clearpage
\clearpage
\clearpage

\clearpage

\section{Head-Camera-Only Policy Learning on RoboCasa}
\label{supp:robocasa_support}
\subsection{Task-level performance analysis}
We evaluate joint policy learning from head-camera RGB on RoboCasa using two independently parameterized virtual-wrist adapters. 
To examine the overall improvement reported in the main paper, we analyze performance on the 18 pick-and-place tasks and six tasks requiring placement followed by fixture closure. 
\Cref{supp:robocasa_task_table} report all 24 tasks, with 50 evaluation episodes per task and method.

Native FT succeeds in 394 of 1,200 episodes (32.83\%), while FT+\method{} succeeds in 453 episodes (37.75\%), improving the overall success rate by 4.92 percentage points. 
Of the net increase of 59 successful episodes, 53 come from the six tasks requiring fixture closure after placement. 
Success on these tasks increases from 22 of 300 episodes (7.33\%) to 75 episodes (25.00\%). 
On the 18 pick-and-place tasks, success changes from 372 of 900 episodes (41.33\%) to 378 episodes (42.00\%). 
The overall improvement is therefore concentrated in tasks that include fixture closure. These results measure complete-task success and do not isolate the closure stage.

\begin{center}
\captionof{table}{\textbf{RoboCasa task-level results for the main-paper evaluations.} All 24 tasks are included, with 50 evaluation episodes per task and method. Task labels identify the object or source and the destination. A dagger marks tasks requiring fixture closure after placement.}
\vspace{2mm}
\label{supp:robocasa_task_table}
\small
\setlength{\tabcolsep}{9pt}
\renewcommand{\arraystretch}{1.10}
\begin{tabular}{lrrrr}
\toprule
& \multicolumn{2}{c}{Native FT} & \multicolumn{2}{c}{FT+RayWrist} \\
Task & Successes & SR (\%) & Successes & SR (\%) \\
\midrule
Bottle $\rightarrow$ Cabinet$^\dagger$ & 10/50 & 20.0 & 4/50 & 8.0 \\
Potato $\rightarrow$ Microwave$^\dagger$ & 1/50 & 2.0 & 5/50 & 10.0 \\
Cutting board $\rightarrow$ Pan & 35/50 & 70.0 & 34/50 & 68.0 \\
Placemat $\rightarrow$ Bowl & 14/50 & 28.0 & 20/50 & 40.0 \\
Plate $\rightarrow$ Cardboard box & 21/50 & 42.0 & 17/50 & 34.0 \\
Tray $\rightarrow$ Plate & 27/50 & 54.0 & 30/50 & 60.0 \\
Can $\rightarrow$ Drawer$^\dagger$ & 1/50 & 2.0 & 39/50 & 78.0 \\
Wine $\rightarrow$ Cabinet$^\dagger$ & 2/50 & 4.0 & 9/50 & 18.0 \\
Cutting board $\rightarrow$ Pot & 28/50 & 56.0 & 31/50 & 62.0 \\
Placemat $\rightarrow$ Plate & 19/50 & 38.0 & 21/50 & 42.0 \\
Plate $\rightarrow$ Pan & 18/50 & 36.0 & 14/50 & 28.0 \\
Tray $\rightarrow$ Pot & 32/50 & 64.0 & 27/50 & 54.0 \\
Cup $\rightarrow$ Drawer$^\dagger$ & 0/50 & 0.0 & 14/50 & 28.0 \\
Cutting board $\rightarrow$ Basket & 24/50 & 48.0 & 33/50 & 66.0 \\
Cutting board $\rightarrow$ Tiered basket & 15/50 & 30.0 & 12/50 & 24.0 \\
Placemat $\rightarrow$ Tiered shelf & 9/50 & 18.0 & 7/50 & 14.0 \\
Plate $\rightarrow$ Plate & 32/50 & 64.0 & 27/50 & 54.0 \\
Tray $\rightarrow$ Tiered basket & 17/50 & 34.0 & 16/50 & 32.0 \\
Milk $\rightarrow$ Microwave$^\dagger$ & 8/50 & 16.0 & 4/50 & 8.0 \\
Cutting board $\rightarrow$ Cardboard box & 12/50 & 24.0 & 11/50 & 22.0 \\
Placemat $\rightarrow$ Basket & 25/50 & 50.0 & 23/50 & 46.0 \\
Plate $\rightarrow$ Bowl & 9/50 & 18.0 & 18/50 & 36.0 \\
Tray $\rightarrow$ Cardboard box & 23/50 & 46.0 & 29/50 & 58.0 \\
Tray $\rightarrow$ Tiered shelf & 12/50 & 24.0 & 8/50 & 16.0 \\
\midrule
All tasks & 394/1,200 & 32.83 & 453/1,200 & 37.75 \\
\bottomrule
\end{tabular}
\end{center}

\clearpage
\begin{center}
\includegraphics[width=\textwidth,height=0.83\textheight,keepaspectratio]{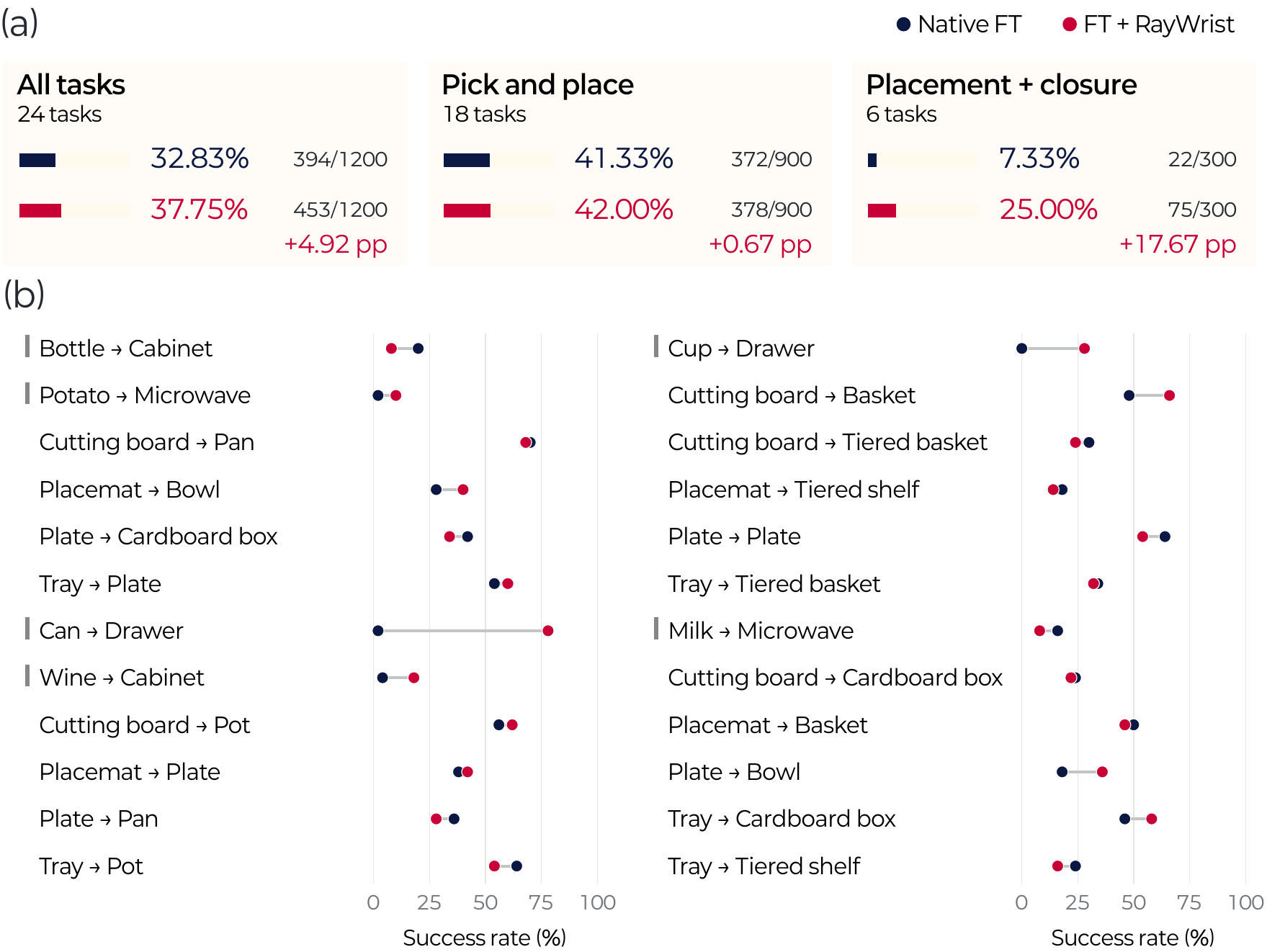}
\captionof{figure}{\textbf{RoboCasa results by task and task family.} Panel (a) reports success rates and counts for all tasks, pick-and-place tasks, and tasks requiring placement followed by fixture closure. Panel (b) reports all 24 tasks in benchmark order, with 50 evaluation episodes per task and method. Colors distinguish native FT from FT+\method{} according to the legend. Exact tasks requiring fixture closure are in \cref{supp:robocasa_task_table}.}
\end{center}

\clearpage
\subsection{Tool-relative construction from head observations}
\Cref{supp:robocasa_virtual_figure} illustrates how the source
crop and virtual wrist move with the observed end-effector
pose. The crop is centered at the physical tool origin $E_m$;
the offset virtual frame $V_m=H_m$ defines the query rays and
grid through the fixed transform in
\cref{supp:eq:virtual_frame}. Both readers use the same head
image, while its full-image native path is retained. The
displayed training observations make these coordinate roles
visible without requiring wrist-camera images.
\begin{center}
\includegraphics[width=\textwidth,height=0.68\textheight,keepaspectratio]{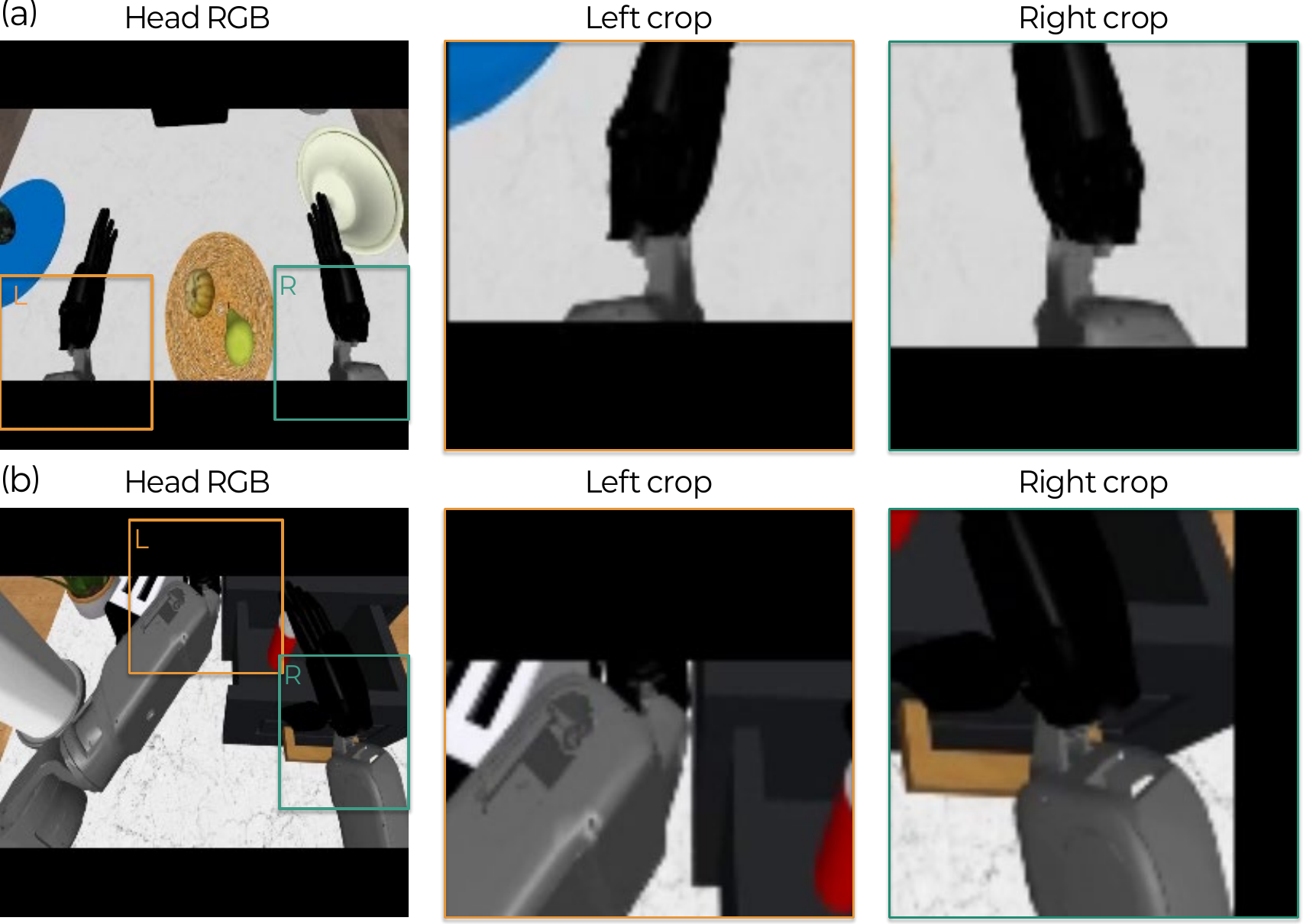}
\captionof{figure}{\textbf{Tool-centered crops from RoboCasa head observations.} Panels (a) and (b) show two observations. Each panel contains the head-camera image and enlarged crops for the left and right tools. Orange and teal boxes indicate the left and right crop regions, respectively. Each crop covers a $96\times96$ region of the supplied $256\times256$ head image. The crops provide local observations for the two virtual-wrist adapters without requiring wrist-camera images.}
\label{supp:robocasa_virtual_figure}
\end{center}

\onecolumn
\section{Real-World Deployment}
\label{supp:real_deployment}
\subsection{Deployment setup}
We evaluated the bimanual SO-101 on a shared tabletop with one external
camera and a camera on each wrist (\cref{supp:deployment_setup}).
The external image was available in every evaluation condition. When a
wrist camera was missing, its adapter used a crop from that external
image centered on the corresponding tool. \Cref{supp:real_setup} shows
the three camera views, and \cref{supp:manipulation_sequences} shows
the crops during execution.
To exclude daylight from the workspace, we kept all blinds closed and
conducted both demonstration collection and evaluation only between
two hours after sunset and two hours before sunrise.

The public SO-101 URDF defines the arm kinematics. The STL files of
Knight et al.~\cite{knight_soarms} specify the nominal
camera mounts in \cref{supp:deployment_setup}(c). Optical-center offsets,
print tolerances, and joint zero offsets affect the assembled rig.
We calibrated it using a ChArUco board with
ArUco markers~\cite{garrido2014aruco} and OpenCV's board
detection routines~\cite{opencv_charuco}. We first estimated
intrinsics and lens distortion for each camera. With the board fixed
to the table, we then used synchronized captures to fit camera
extrinsics and per-joint zero offsets jointly.

\vspace{3mm}
\noindent\begin{minipage}{\textwidth}
\centering
\captionsetup{type=figure}
\begin{subfigure}[t]{0.38\textwidth}
    \includegraphics[width=\linewidth]{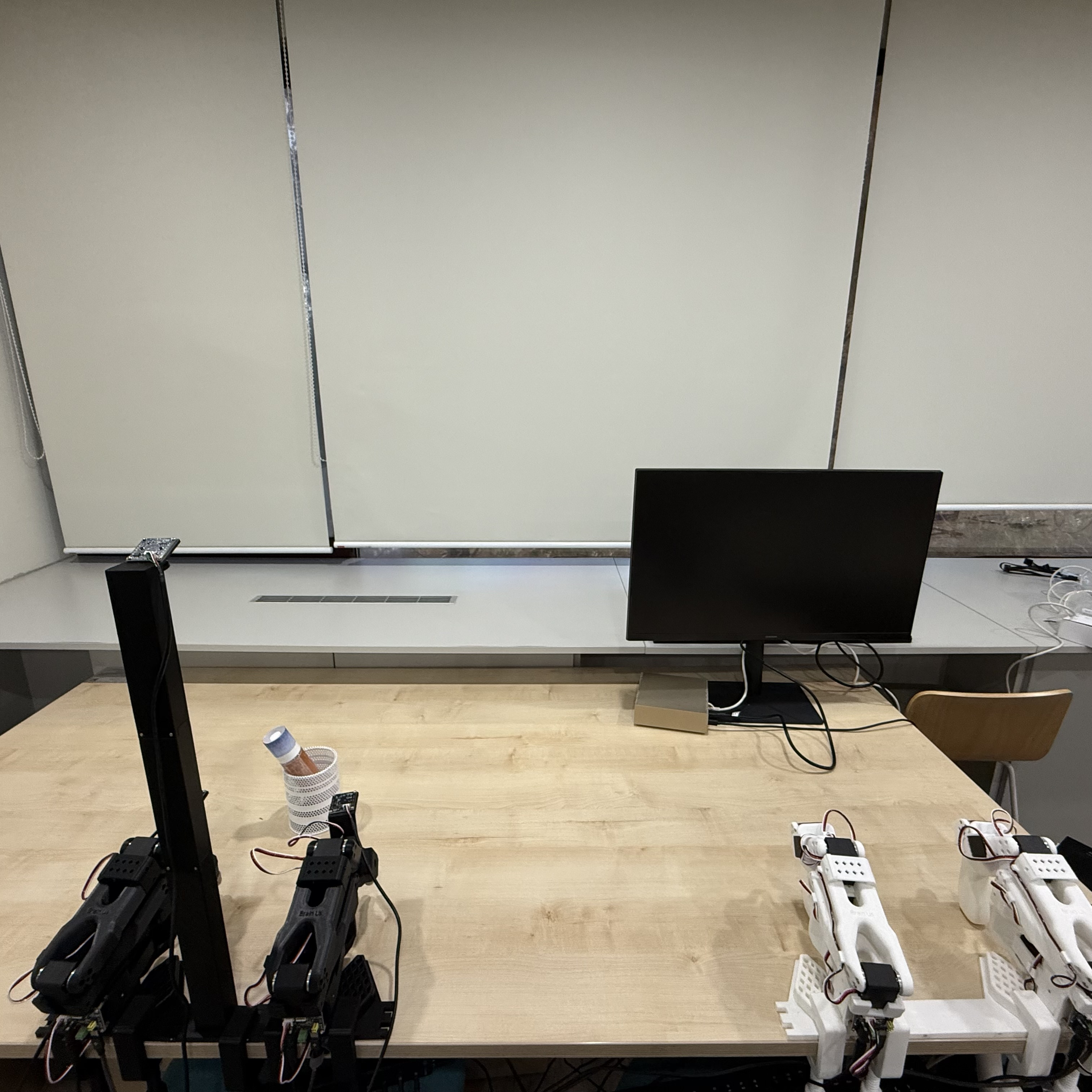}
    \caption{Leader and follower arms}
\end{subfigure}\hspace{0.035\textwidth}%
\begin{subfigure}[t]{0.38\textwidth}
    \includegraphics[width=\linewidth]{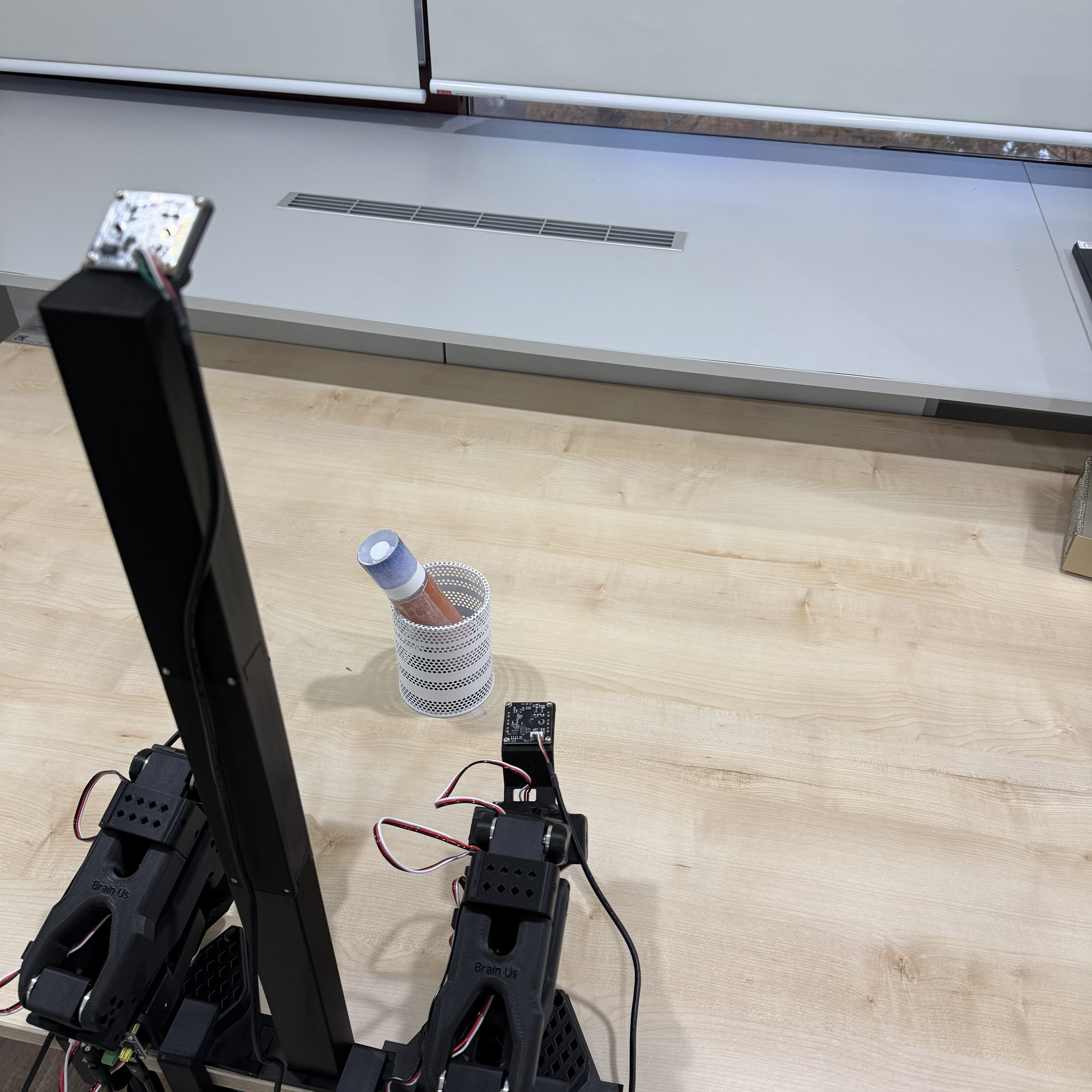}
    \caption{Manipulation workspace}
\end{subfigure}\par\vspace{1.5mm}
\begin{subfigure}[t]{0.38\textwidth}
    \includegraphics[width=\linewidth]{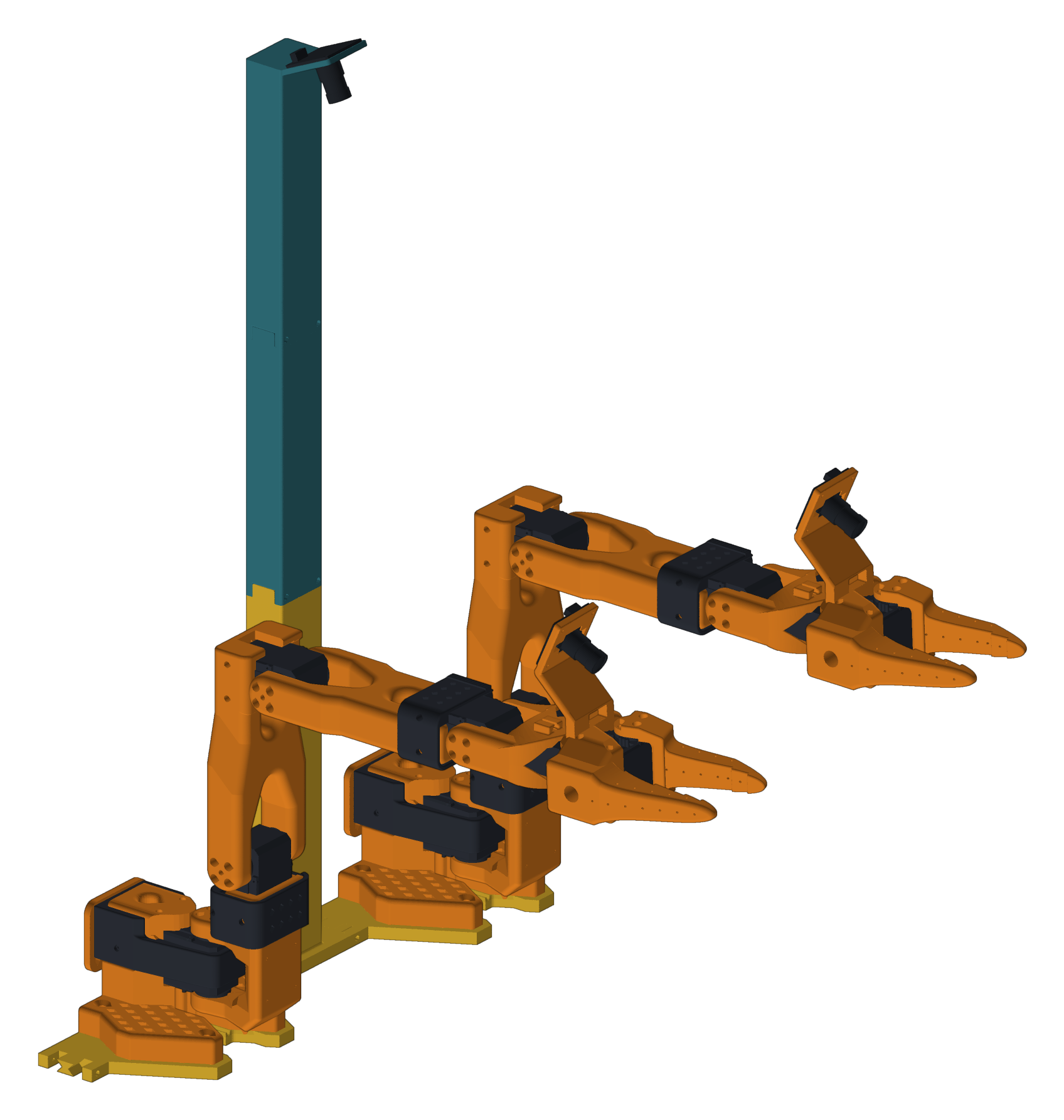}
    \caption{Nominal camera mounts}
\end{subfigure}\hspace{0.035\textwidth}%
\begin{subfigure}[t]{0.38\textwidth}
    \includegraphics[width=\linewidth]{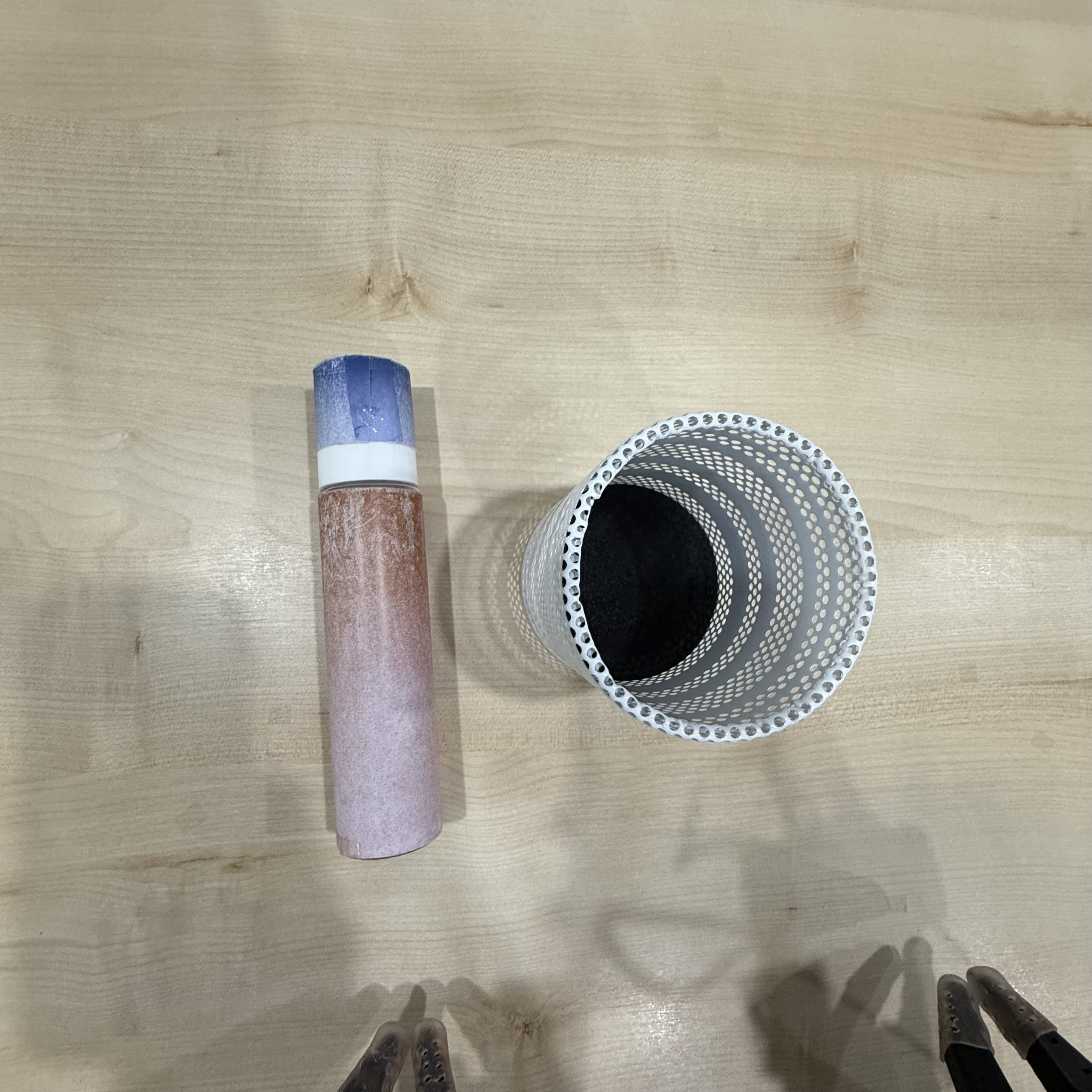}
    \caption{Capped bottle and steel cylinder}
\end{subfigure}
\captionsetup{width=.795\textwidth}\caption{\textbf{Real-world deployment setup.}
(a) Installation of the SO-101 leader and follower arms.
(b) The tabletop workspace where the follower arms perform the tasks.
(c) The overhead and wrist camera mounts, rendered from the SO-101
STL files of Knight et al.~\protect\cite{knight_soarms}.
(d) The capped bottle and cylinder used in the tasks.}
\label{supp:deployment_setup}
\end{minipage}

\clearpage
\subsection{Evaluation positions and success criteria}
For both \emph{Pick and Place} and \emph{Hand Over and Place}, we ran two
trials at each of the ten positions shown in \cref{supp:real_seeds},
for a total of 20 trials per task. For \emph{Open the Lid}, we ran all
20 trials at the anchor position.
For handover, the placement goal lay on the opposite side of the
workspace from the initial object position, as indicated by the
color-matched goal circles in \cref{supp:real_seeds}.

A human evaluator scored each trial as a success or failure based on
both the final bottle position or lid state and the actions taken to
reach it. The policy received the following instructions verbatim.

\begin{itemize}
\item \emph{Pick and Place.} \textquotedblleft Pick up the bottle and put it in the white container\textquotedblright.
Success required the arm nearest the bottle at the start to pick it up
and place it in the white container.
\item \emph{Hand Over and Place.} \textquotedblleft Pick up the bottle, hand it over to the other arm, and put it in the white container\textquotedblright.
The nearer arm had to pick up the bottle and pass it to the other arm.
The receiving arm had to place it in the white container, with no drop
between pickup and placement.
\item \emph{Open the Lid.} \textquotedblleft Open the lid of the bottle\textquotedblright.
The trial succeeded if the robot opened the bottle lid.
\end{itemize}

\vspace{3mm}
\noindent\begin{minipage}{\textwidth}
    \centering
    \captionsetup{type=figure}

    \begin{subfigure}{\linewidth}
        \centering
        \includegraphics[width=\linewidth,height=.29\textheight,keepaspectratio]{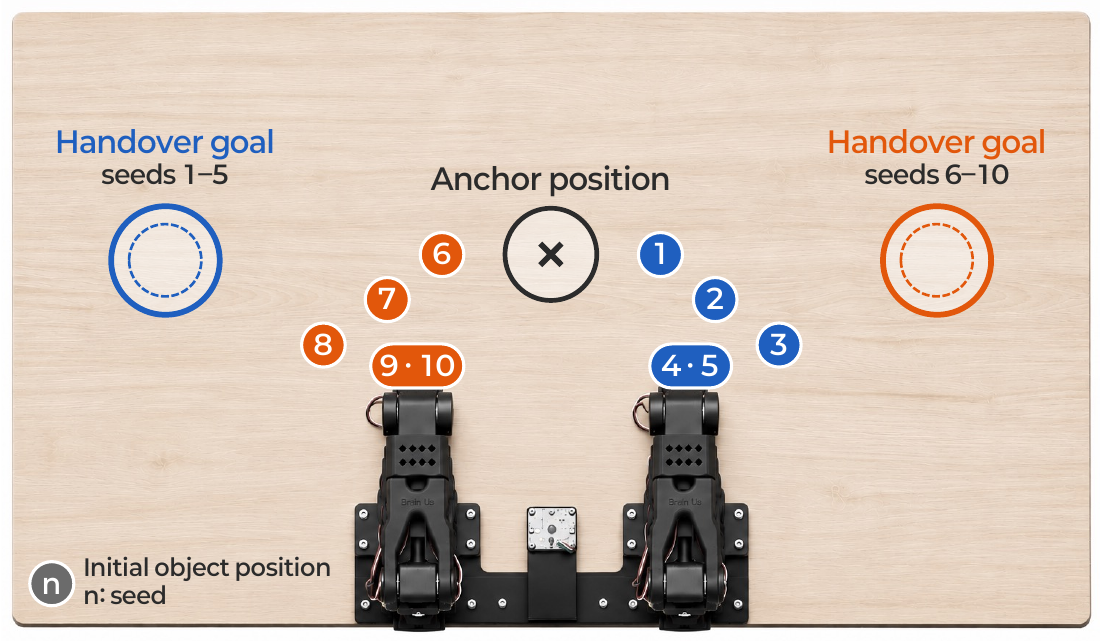}
        \caption{Initial object positions and handover goals}
    \end{subfigure}

    \medskip

    \begin{subfigure}{\linewidth}
        \centering
        \includegraphics[width=\linewidth,height=.33\textheight,keepaspectratio]{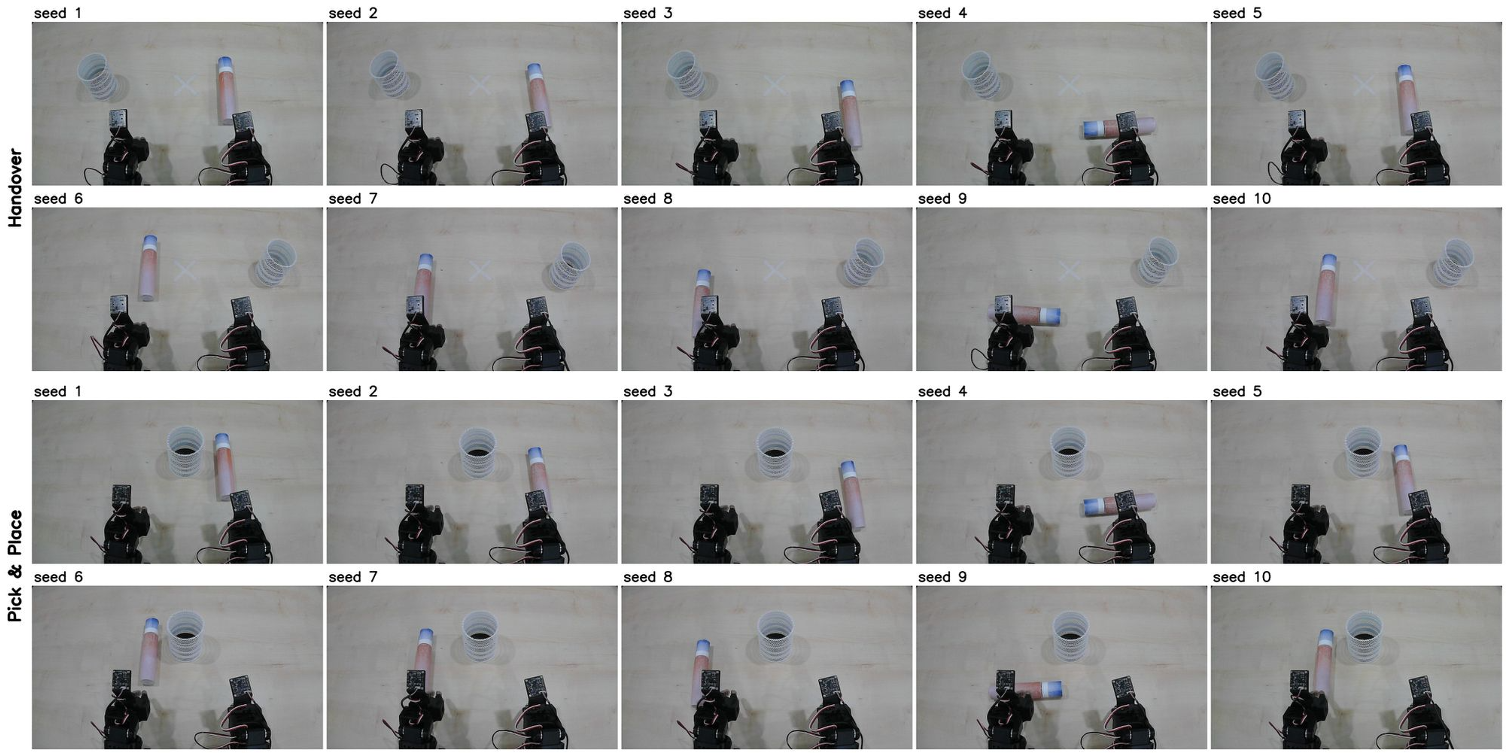}
        \caption{Starting configurations by task and position}
    \end{subfigure}

    \caption{\textbf{Real-world evaluation positions.}
    (a) The cross marks the anchor between the arms. Numbered markers
    identify the starting configurations. The blue and orange circles
    mark the handover goals for seeds 1--5 and 6--10, respectively.
    (b) The images show the corresponding configurations for handover
    (upper two rows) and pick-and-place (lower two rows).}
    \label{supp:real_seeds}
\end{minipage}

\end{document}